\documentclass{article} 
\usepackage{iclr2027_conference,times}

\usepackage{amsmath,amsfonts,bm}

\def\eqref#1{equation~\ref{#1}}

\def\1{\bm{1}}

\DeclareMathAlphabet{\mathsfit}{\encodingdefault}{\sfdefault}{m}{sl}
\SetMathAlphabet{\mathsfit}{bold}{\encodingdefault}{\sfdefault}{bx}{n}

\usepackage{hyperref}
\usepackage{url}
\usepackage{graphicx} 
\usepackage{booktabs} 
\usepackage{algorithm}
\usepackage{algpseudocode}
\usepackage{wrapfig}
\usepackage{amsthm}
\usepackage{threeparttable}
\usepackage[american]{babel}
\usepackage{microtype}
\usepackage{amssymb}

\renewcommand{\geq}{\geqslant}
\renewcommand{\leq}{\leqslant}

\hypersetup{hypertexnames=false} 
\pdfsuppresswarningpagegroup=1 \usepackage{marginnote}

\title{Physics-Aligned Finite Maps:
Recasting Physics-Constrained Generation as Next-State Prediction}

\author{Yibo Lyu, Kun Zhan\thanks{Corresponding Author. Email: kzhan@lzu.edu.cn}\\
School of Artificial Intelligence, Lanzhou University}

\RequirePackage[normalem]{ulem} 
\RequirePackage{color}\definecolor{RED}{rgb}{1,0,0}\definecolor{BLUE}{rgb}{0,0,1} 
\providecommand{\DIFaddbegin}{} 
\providecommand{\DIFaddend}{} 
\RequirePackage{listings} 
\RequirePackage{color} 
\lstdefinelanguage{DIFcode}{ 
  moredelim=[il][\color{red}\sout]{\%DIF\ <\ }, 
  moredelim=[il][\color{blue}\uline]{\%DIF\ >\ } 
} 
\lstdefinestyle{DIFverbatimstyle}{ 
	language=DIFcode, 
	basicstyle=\ttfamily, 
	columns=fullflexible, 
	keepspaces=true 
} 
\lstnewenvironment{DIFverbatim}{\lstset{style=DIFverbatimstyle}}{} 
\lstnewenvironment{DIFverbatim*}{\lstset{style=DIFverbatimstyle,showspaces=true}}{} 
\normalmarginpar

\iclrfinalcopy 
\begin{document}

\maketitle
\begin{abstract}
Physics-constrained generative modeling aims to generate realistic physical fields that are both distributionally accurate and physically consistent, with applications to inverse problems, conditional generation, and scientific simulation. Yet these two requirements can impose competing objectives: existing methods typically balance generative and physical losses
during training or correct samples at inference, leading to trade-offs among fidelity, consistency, and computational cost. We introduce \emph{Physics-Aligned Finite Maps} (PAFM), which instead factorizes target construction into distributional progression in free coordinates and physics-based completion. At every step, the sample is advanced toward the data distribution in free physical coordinates, while known physics completes this state into a feasible full field. The two objectives are therefore compatible at each teacher next-state, which serves as both the endpoint of the current transition and the starting point of the next. Physics-constrained generation is thus recast as a sequence of finite next-state predictions with sample-wise compatible teacher targets. We instantiate the prior-to-data sequence with a coarse-to-fine heat bridge, and further distill offline physical completion into a lightweight transition recovery network to suppress rollout drift without physical solves between learned transitions. Across three benchmarks, PAFM achieves low physical residuals, competitive distributional fidelity, and millisecond-scale inference, providing an effective framework for physics-constrained scientific generation.
\end{abstract}

\section{Introduction}\label{sec:introduction}
Many scientific problems require a distribution of plausible physical fields rather than a single deterministic solution~\citep{kerrigan2024functional}. Such uncertainty can arise from unknown inputs, uncertain coefficients, or limited measurements, making generative modeling a natural tool for inverse inference, conditional generation, and uncertainty quantification. Earlier scientific machine-learning methods such as physics-informed neural networks and neural operators mainly learn individual solutions or input-solution mappings \citep{raissi2019physics,li2021fno,lu2021deeponet,li2024pino}, whereas recent diffusion and flow-based models extend this setting to distributions over coupled physical fields \citep{huang2024diffusionpde,lienen2024zeroturbulence,long2025acmfd}. Thus, a successful physical generator must achieve both distributional fidelity and sample-wise physical consistency.

Existing methods typically introduce physics either during training or during sampling. Training-time approaches, such as
physics-informed diffusion and PBFM
\citep{bastek2025pidm,baldan2026pbfm}, introduce physical objectives into generative learning while preserving efficient sampling. However, these objectives are commonly evaluated on predicted clean fields, which may differ from the actual generated
samples. Obtaining more accurate terminal-state estimates can require multiple sampling steps during training, increasing computational cost. Sampling-time approaches, including DiffusionPDE, PCFM, and D-Flow
\citep{huang2024diffusionpde,utkarsh2025pcfm,benhamu2024dflow},
instead enforce physics through guidance, correction, or
optimization, introducing additional inference overhead.
Reconciling physical consistency, distributional fidelity, and computational efficiency therefore remains challenging.

We address this challenge from the training-time perspective.
Our central insight is to formulate generation as a sequence of finite predictions of complete, coupled physical fields. By assigning a physically aligned full-field target to every transition, physical constraints can be imposed directly on each next-state prediction without generating the final sample during training. To realize this principle, we construct a
heat-dissipative bridge that guides the prior distribution toward the data distribution through prescribed finite transitions, progressively restoring spatial structure.
Physical consistency thus becomes an integral part of generative transport at every finite step, instead of a constraint imposed only on the final output.

Specifically, PAFM separates free physical variables from dependent quantities determined by known physical relations. We construct the heat bridge in free coordinates and complete each intermediate state into a physically aligned full field, providing paired teacher targets for finite-transition learning.
We then train BASE to predict the finite full-state updates executed during sampling, aligning transition matching with physical supervision on each predicted next state.

However, finite predictions can deviate from physical
constraints, and these errors may accumulate during rollout.
To address this, we freeze BASE and train a lightweight
transition recovery distillation (TRD) module using
physical completion supervision on its predicted states.
For explicitly dependent quantities, TRD preserves the
proposed free variables while restoring their physical
coupling. Each recovered full state is then fed into the
next BASE transition, allowing subsequent generation
to benefit from physical recovery.
After prior initialization, sampling requires only
learned forward passes, without inter-step physical
solves, residual evaluations, or gradient-based corrections.

Together, finite-transition learning and physical recovery address complementary sources of error. 
Finer transitions can mitigate conditional averaging and its
associated distributional errors (Appendices~\ref{app:probability_transport} and~\ref{app:cag}), 
but additional transitions also introduce opportunities for accumulated prediction errors. TRD reduces the resulting physical inconsistency before each subsequent update. PAFM thus combines physically aligned finite transport with lightweight learned recovery, enabling efficient generation of complete coupled fields without online physical completion.


\noindent\textbf{Our contributions are threefold.}
\textbf{(I)} We introduce a physics-aligned finite-transport formulation that treats generation as successive predictions of complete, coupled physical fields. By incorporating physical relations into the construction of each finite transition target,
PAFM enables direct next-state physical supervision without running the generative process to its final state during training, while maintaining prior-to-data distributional transport.
\textbf{(II)} We realize this formulation through a heat-dissipative bridge, deployment-aligned finite maps (BASE), and lightweight transition recovery distillation (TRD). Together, they enable
efficient generation with learned physical recovery and without online physical solves. We further characterize the constraint averaging gap (CAG) in deterministic transition regression and its dependence on transition length.
\textbf{(III)} We validate PAFM on Kolmogorov Flow, Dynamic Stall, and Darcy Flow, covering linear, local nonlinear, and globally coupled constraints, with controlled ablations of the teacher path, coarse-to-fine bridge, recovery, initialization, and
computational cost.

\section{Related Work}\label{sec:related}
\textbf{Joint priors and physical representations}. DiffusionPDE models coefficients and solutions jointly, then guides reconstruction with observations
and PDE residuals when either field is only partly known \citep{huang2024diffusionpde}. CoCoGen
similarly combines a score-based field prior with residual-guided sampling for forward and inverse
problems \citep{jacobsen2025cocogen}. These joint priors capture uncertainty over coupled variables and can be adapted to new conditioning queries, with physical information evaluated during each guided sample.

FunDiff takes a representational route: its function autoencoder uses a streamfunction to make
decoded velocities divergence-free, while general PDE relations are encouraged by soft residual losses before latent diffusion is trained \citep{wang2026fundiff}. PAFM assigns
physical completion a different role: a prescribed map constructs each teacher endpoint as the full-field target of a finite update, while a task-specific closure supplies offline correction labels for BASE proposals.

\textbf{Where physical constraints are evaluated}. Training-time methods differ in the state on which they measure physics \citep{tauberschmidt2026pcft}. PIDM evaluates a PDE
residual on either the predicted clean mean or an accelerated DDIM sample estimate; the former can
suffer a Jensen gap under nonlinear constraints, while the latter adds training computation
\citep{bastek2025pidm}. PBFM unrolls its learned flow during training to evaluate a terminal-state
residual and resolves conflicts between that gradient and velocity matching \citep{baldan2026pbfm}.
PIDDM applies a residual directly to the output of a distilled one-step student
\citep{zhang2026piddm}. These methods improve where and how a residual is imposed while their
targets remain tied to a diffusion or flow construction. PAFM changes the paired target itself:
every adjacent finite update targets a physically completed field, and the residual is evaluated on
the field BASE actually proposes.

Inference-time control preserves an existing generator but evaluates the control objective for each
new sample \citep{cheng2025eci,christopher2024projected}. PCFM corrects the trajectory of a pretrained flow and can enforce selected nonlinear
equality constraints at its final output to numerical tolerance \citep{utkarsh2025pcfm}. D-Flow
optimizes the source noise of a frozen flow by differentiating through generation to satisfy a
user-specified objective \citep{benhamu2024dflow}; it does not carry PCFM's hard-constraint guarantee. PAFM computes physical completion during training and distills corrections to BASE proposals. Its learned rollout calls neither a physical solver nor a residual-gradient correction,
though its generated fields are only approximately consistent.

\textbf{Finite transitions and structured paths}. Directly learned finite transitions are well established \citep{boffi2025selfdistillation,geng2025meanflow}. Consistency Models and Flow Map Matching
learn endpoint or two-time maps, Shortcut Models condition their jumps on step size, and Inductive
Moment Matching targets the marginals of few-step samplers
\citep{song2023consistency,boffi2025fmm,frans2025shortcut,zhou2025imm}. A physics-informed consistency model has also applied PDE residuals to single-step and refined two-step generated fields \citep{chang2026picm}. 

Inverse heat dissipation and blurring diffusion use smoothing as a structured corruption to be reversed during generation \citep{rissanen2023inverseheat,hoogeboom2023blurring}. Here, heat instead orders the scales of the data contribution along the bridge before physical completion; it is not the
governing PDE. The physical completion map supplies a full field satisfying the selected relations up to its numerical tolerance at each node. Thus the bridge specifies which distributional transition to learn, while completion specifies a physically consistent destination for that transition.

\section{Preliminaries}\label{sec:preliminaries}
\DIFaddbegin
\subsection{Physical Fields and Constraints}
\label{sec:physical_fields}

A physical sample $x\in\mathcal X\subseteq\mathbb R^n$ denotes
the complete state to be generated, containing all coupled physical
quantities after spatial discretization. The condition $c$ specifies known information such as operating parameters, geometry, forcing, or boundary conditions. We seek to model the conditional distribution
$p_{\mathrm{data}}(x\mid c)$ while respecting the selected physical relations.

We express the physical relations that each generated field $x$ must satisfy under condition $c$ in residual form:
\begin{equation}
    R_c(x)=0.
    \label{eq:feasible_set}
\end{equation}
Here, $R_c(x)$ collects the residuals of these equations, which may include algebraic constitutive laws, conservation constraints, or discretized PDEs. At a regular feasible state, if the Jacobian of $R_c$ has rank $r$, the feasible set has $n-r$ local degrees of freedom. This motivates choosing generating variables from which the complete physical state can be reconstructed using known physical relations.

\subsection{Free Coordinates and Physical Completion}
\label{sec:free_completion}
Let \(x\in\mathcal X\) denote a complete physical state
and \(z\in\mathcal Z\) its free generating coordinates.
We introduce two task-specific operations:
\begin{equation}
    E_c:\mathcal X\rightarrow\mathcal Z,\qquad
    D_c:\mathcal Z\rightarrow\mathcal X.
\label{eq:coordinate_maps}
\end{equation}
where $z=E_c(x)$ denotes the \emph{free coordinates}: the physical quantities used to construct the generative path.
The \emph{free-coordinate extractor} $E_c$ obtains these quantities from a complete state, while the \emph{physical completion map}
$D_c$ constructs a complete state from \(z\) using these relations. Depending on the physical constraints, completion may involve analytical mappings, numerical solvers, projections, or other physics-based operations. Both \(E_c\) and \(D_c\) are prescribed operations, not learned neural networks. When the selected relations determine dependent quantities \(y=\mathcal C_c(z)\), extraction is simply \(E_c(z,y)=z\), and completion assembles \(D_c(z)=(z,\mathcal C_c(z))\).

\noindent\textbf{A simple example.} Consider Newton's second law, $F=ma$, with a known
mass $m>0$. We take $c=m$ as the condition and
$x=(F,a)$ as the complete physical state, where
$F$ and $a$ denote the net force and acceleration,
respectively. Since $R_m(F,a)=F-ma$, choosing force as the generating coordinate gives
\begin{equation}
\quad z=F,\qquad E_m(F,a)=F,\qquad D_m(F)=(F,F/m).\quad
\label{eq:newton_completion}
\end{equation}
For example, a prior-to-data path can be constructed in the force coordinate $F$.
At selected points along this path, $D_m$ supplies
the corresponding acceleration, yielding complete,
physically consistent states $(F,F/m)$.
These completed states then serve as teacher targets
for learning finite predictions of the coupled physical
state.
Alternatively, one could choose $z=a$ and reconstruct
$F=ma$. Thus, the decomposition is not unique.
What matters is that the chosen coordinates determine
the complete coupled state under the specified condition.

In general, we favor (i) physically interpretable dependent quantities, (ii) an extractor available for the training data, and (iii) an accurate, computationally tractable completion. Ideally, $D_c(E_c(x))\approx x$ for training states. For coordinates $z$ along the constructed path,
physical completion should satisfy
\begin{equation}
\|R_c(D_c(z))\|_2\leq\varepsilon_{\mathrm{dec},c},
\label{eq:decoder_simple}
\end{equation}
where $\varepsilon_{\mathrm{dec},c}$ is a small tolerance
for imperfect physical completion.

These requirements do not imply that the free coordinates must form a minimal set of $n-r$ independent variables.
Here, ``free'' refers to the coordinates used to construct
the generative path. For example, projection-based completion may use $E_c(x)=x$ and $D_c(z)=P_c z$, without explicitly separating dependent quantities.
The benchmark-specific constructions and coordinate
requirements are detailed in Appendix~\ref{app:benchmarks}.

Finally, we distinguish physical and network coordinates. The complete physical state is always $x$; its fixed invertible normalization is $s=\mathcal A(x)$. Physical completion and constraint evaluation operate in
the physical space $x$, while the neural generator learns
in the normalized space $s$.
\DIFaddend

\section{Method}\label{sec:method}
\subsection{Overview}\label{sec:method_overview}

\begin{figure}[t]
    \centering
\includegraphics[width=0.95\linewidth]{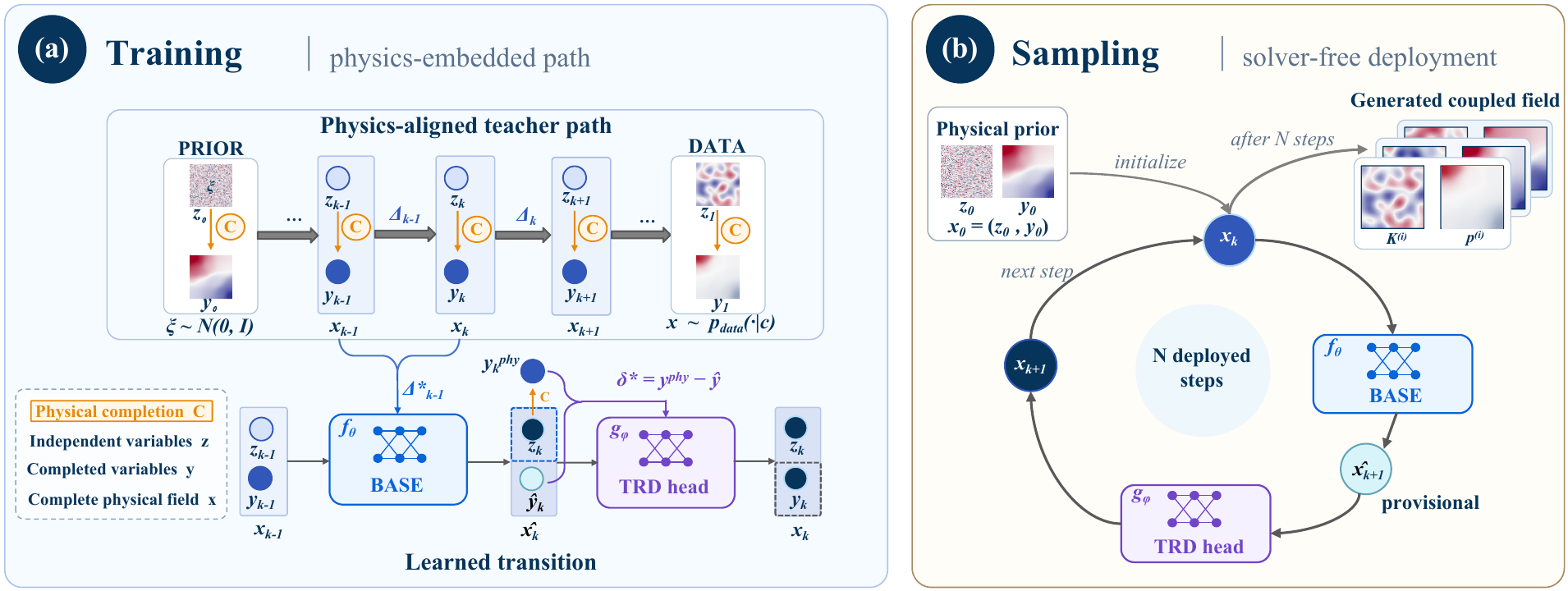}
    \caption{{PAFM overview. (a) Physics-completed teacher states and offline transition/recovery supervision. (b) Learned full-field next-state transitions with lightweight recovery at sampling. For clarity, the fixed normalization
$s=\mathcal A(x)$ used by BASE and TRD is omitted from the illustration.}}
    \label{fig:frame}
\end{figure}

Given the physical constraint and completion maps defined in \S\ref{sec:preliminaries}, PAFM makes physics part of the transport target construction. A prescribed grid $0=t_0<\cdots<t_N=1$ defines $N$ finite transitions. We first construct a prior-to-data path in $z$ and complete each node into a full physical teacher state $x_k$. The BASE network learns the next-state increments between the normalized teacher fields $s_k=\mathcal A(x_k)$. To handle errors that accumulate when the learned map is repeatedly applied, a lightweight TRD network learns offline physical-completion corrections to BASE's own proposals. Figure~\ref{fig:frame} summarizes teacher construction, finite-map learning, and the learned sampler.

\subsection{Physics-aligned teacher sequence}\label{sec:physical_path}

Independently sample $\xi\sim\mathcal N(0,I)$
and $x\sim p_{\mathrm{data}}(\cdot\mid c)$. Their free-coordinate representations define the bridge endpoints:
\begin{equation}
    z_0=\xi,
    \qquad
    z_1=E_c(x).
    \label{eq:endpoints_simple}
\end{equation}

A heat-dissipative bridge connects these endpoints:
\begin{equation}
    z(t)
    =
    (1-t)z_0
    +
    t\exp[-\kappa_c(1-t)L_c]z_1,
    \qquad t\in[0,1],
    \label{eq:heat_path_simple}
\end{equation}
where $L_c\succeq0$ is a discrete diffusion operator and $\kappa_c>0$ controls the smoothing strength. Early in the path, the data contribution contains mainly large-scale structure, while finer details are restored as $t$ approaches one. Heat organizes the order in which data scales enter the path, while $D_c$ supplies their physical coupling.

On the prescribed deployment grid, each transition node is completed to give
\begin{equation}
    x_k=D_c\!\left(z(t_k)\right),
    \qquad
    s_k=\mathcal A(x_k),
    \qquad k=0,\ldots,N.
    \label{eq:teacher_states}
\end{equation}
Every $x_k$ satisfies the completion bound in Eq.~\ref{eq:decoder_simple}. Thus, each adjacent pair $(s_k,s_{k+1})$ defines a full-field transition with a physically consistent destination, including at intermediate stages of generation. 

\subsection{Learning deployment-aligned finite transitions}\label{sec:discrete_flow_maps}
The target increment $\Delta^\star_k=s_{k+1}-s_k$
represents the full state change between two physically completed teacher nodes.
BASE, $f_{\theta}$, then predicts $\Delta_k$ in the complete normalized field:
\begin{align}
s_{k+1}= s_k +\Delta_k^\star\implies
\hat{s}_{k+1}\approx s_k + f_{\theta}(s_k,t_k,c)
\label{eq:increment_target}
\end{align}
 During sampling, the predicted increment is applied
directly as an additive update.
Unlike conventional FM, which learns instantaneous
velocities and relies on numerical integration to obtain finite
updates, PAFM directly learns the displacement between physically
consistent states. This avoids the additional discretization error
introduced by approximating the continuous flow using Euler steps and aligns the learned transitions with the updates executed during sampling.

We match the next teacher state and evaluate the physical residual on the proposed next state $\mathcal A^{-1}(\hat s_{k+1})$:
\begin{align}
    \mathcal L_{\mathrm{BASE}}^{(N)}
    =
    \mathbb E_{c,k}\Big[
        w_k\|f_{\theta}(s_k,t_k,c)-\Delta_k^\star\|_2^2
        +
        \lambda_{\mathrm{phys}}w_k
        \|R_c(\mathcal A^{-1}(\hat s_{k+1}))\|_2^2
    \Big],
    \label{eq:base_objective}
\end{align}

where $k$ is sampled uniformly from $\{0,\ldots,N-1\}$. The interval-dependent weight $w_k=(t_{k+1}-t_k)^{-2}$
normalizes the transition error by the squared step size, making prediction errors across different intervals more comparable.

Physical completion directly constructs the target of each finite transport step, so every $s_{k+1}$ captures both the intended distributional progression and the corresponding physical coupling. Each transition thus predicts a complete physical field, allowing physical constraints to be imposed
directly on the predicted state without costly forward
propagation through the entire generative trajectory during training. At the completed teacher target, the transition error vanishes and the physical residual is bounded by $\varepsilon_{\mathrm{dec},c}$, making transition matching and physical supervision compatible at each step.
This formulation naturally supports different generation budgets $N$, where larger budgets divide the transport into more, shorter transitions that can progressively improve distributional fidelity.

Nevertheless, physically aligned teacher targets do not
guarantee that deterministic regression reproduces the
teacher process at the population level. When a current state admits multiple
possible teacher next states, squared-error regression favors their conditional mean. This averaging can reduce sample variability and, under nonlinear constraints, produce a physically inconsistent prediction even when individual teacher
targets are feasible. We refer to the resulting physical error as the constraint averaging gap (CAG).
Appendix~\ref{app:probability_transport} analyzes the distributional effects of transition averaging, while Appendix~\ref{app:cag} characterizes CAG in terms of transition ambiguity, constraint curvature, and step size.


\subsection{Transition recovery distillation}\label{sec:stable_rollout}
BASE is trained on exact teacher states $s_k$, but during
sampling, each transition takes the prediction from the previous step as input. Small prediction errors can therefore accumulate,
causing subsequent states to deviate from the teacher sequence and violate the physical constraints.
Applying physical completion after every transition would restore the physical coupling, but would also introduce task-specific physical computation during sampling.
Instead, we distill these corrections into a lightweight transition recovery network (TRD).

With BASE frozen, a current state $s_k$ produces a provisional
next state.
We then extract the free coordinates from this provisional
state and apply physical completion to obtain its physically
consistent counterpart:
\begin{equation}
    s_{k+1}^{\mathrm{phys}}
    =
    \mathcal A\!\left(
        D_c\!\left(
            E_c\!\left(
                \mathcal A^{-1}(\hat{s}_{k+1})
            \right)
        \right)
    \right).
    \label{eq:recovery_completion}
\end{equation}
For explicit free/dependent-variable representations, this
operation preserves the free quantities proposed by BASE and
recomputes their physically coupled counterparts. For
projection-based constraints, it instead corrects the
provisional field jointly. Importantly,
$s_{k+1}^{\mathrm{phys}}$ is obtained from BASE's own prediction,
not from the original teacher endpoint $s_{k+1}$.
Recovery therefore corrects the physical coupling of
the proposed state without forcing it back onto the
teacher trajectory.
This focused correction task is easier to learn and
supports a lightweight network with low training
and inference overhead.

The difference between the completed state and the provisional
prediction defines the recovery target:
\begin{equation}
    d_{N,k}^\star
    =
    s_{k+1}^{\mathrm{phys}}-\hat{s}_{k+1}.
    \label{eq:recovery_target_simple}
\end{equation}
We construct these targets offline from frozen BASE predictions
and train a lightweight network $g_{\phi}$ to predict the
required correction:
\begin{equation}
    \mathcal L_{\mathrm{TRD}}^{(N)}
    =
    \mathbb E\left[
        \left\|
        g_{\phi}(s_k,f_\theta,t_k,c)-d_{N,k}^\star
        \right\|_2^2
    \right].
    \label{eq:recovery_loss}
\end{equation}
The inputs $(s_k,f_\theta)$ provide the current state and the
increment proposed by BASE, which together determine the
provisional field $\hat s_{k+1}=s_k+f_\theta$. TRD thus learns
to predict the physical correction for each BASE proposal
without requiring the completion map at inference.

For Kolmogorov Flow and Dynamic Stall, recovery training uses
two rounds. The first learns from BASE-generated rollouts,
while the second refreshes the recovery targets using rollouts
with the first recovery head. BASE remains frozen throughout,
allowing TRD to adapt to states visited after learned recovery.
Darcy Flow uses a mixture of teacher-current and rollout-current
states. The task-specific training settings are detailed in
Appendix~\ref{app:trd_details}.

\subsection{Sampling and step budget}
\label{sec:training_sampling}

Starting from the completed prior
\begin{equation}
    s_0=\mathcal A\!\left(D_c(\xi)\right),
    \qquad \xi\sim\mathcal N(0,I),
    \label{eq:sampling_initial_state}
\end{equation}
the sampler alternates a learned finite transition and a learned recovery:
\begin{equation}
\begin{aligned}
    \hat{s}_{k+1}&=s_k + f_{\theta}(s_k,t_k,c),\\
    s_{k+1}&=\hat s_{k+1}
        +g_{\phi}(s_k,f_{\theta},t_k,c),
        \qquad k=0,\ldots,N-1,\\
    \widehat x&=\mathcal A^{-1}(s_N).
\end{aligned}
    \label{eq:corrected_transition}
\end{equation}
Each recovered state becomes the input to the next BASE transition, following the same prescribed grid used for teacher construction. A budget of $N$ steps uses $N$ BASE evaluations and $N$ lightweight TRD evaluations, with physical completion replaced by the learned recovery during rollout. BASE-only sampling omits the recovery term.


The completed-prior construction in Eq.~\ref{eq:sampling_initial_state} is performed once before rollout. Appendix~\ref{app:prior_ablation} evaluates the same frozen checkpoints from physics-free Gaussian initializations, and Appendix~\ref{app:prior_cost} reports completed-prior construction costs separately.




\section{Experiments and Results}\label{sec:experiments}
\subsection{Experimental setup}\label{sec:experimental_design}

\textbf{Benchmarks}. We evaluate PAFM on three benchmarks spanning linear, local nonlinear, and globally coupled constraints. 
The Kolmogorov Flow and Dynamic Stall datasets
are taken from the PBFM release
\citep{baldan2026pbfm}, 
while the Darcy Flow dataset originates from PIDM \citep{bastek2025pidm,bastek2024pidmdata}.

Kolmogorov Flow is conditioned on a scalar Reynolds number and requires a two-channel velocity field to satisfy the linear incompressibility constraint. Dynamic Stall is conditioned on four operating parameters, the free-stream Mach number, mean angle of attack, pitching amplitude, and reduced frequency, and jointly generates six fields linked by the ideal-gas and wall-shear relations. Darcy Flow is unconditional and couples permeability and pressure through a global elliptic PDE. Their prescribed physical completion maps use a Fourier-Leray projection, pointwise evaluation of known relations, and a numerical elliptic solve, respectively. Task definitions and preprocessing are given in Appendix~\ref{app:benchmarks}.

\textbf{Evaluation protocol}.  Kolmogorov Flow is evaluated on 16 unseen Reynolds numbers, with 128 generated samples per condition. Dynamic Stall uses 16 unseen operating conditions and the same number of samples per condition. Darcy Flow contains $10{,}000$ training pairs and $1{,}000$ reference pairs on a $64\times64$ grid; we generate $1{,}024$ samples for evaluation.

Physical consistency is measured by the task-specific residual error (RE). Distributional metrics include one-dimensional Wasserstein distance (WD), histogram Jensen--Shannon divergence (JS), and, for conditional tasks, the MSE of the mean and standard-deviation fields (MMSE and SMSE). Dynamic Stall reports Ideal, Wall, and their sum, Total. In Darcy Flow, we report distributional metrics for pressure $p$, permeability $K$, and $\log K$; permeability must remain positive and is modeled in log-space. Valid denotes the fraction of finite generated samples satisfying $K>0$. Selection uses only training-split conditions or validation entries; the formal test data are reserved for evaluation. 

\textbf{Compared methods and sampling budgets}. PBFM \citep{baldan2026pbfm} is the primary physics-constrained
baseline, while FM-OT provides an unconstrained distributional
reference \citep{lipman2023fm,tong2024otcfm}. 
FM-OT is retrained with the same backbone and training budget as PAFM, while PBFM uses the officially released EMA checkpoints. Both are re-evaluated using our common evaluation pipeline.
The task-specific comparisons additionally include DiffusionPDE, D-Flow, PCFM, ECI, PIDM-ME, and CoCoGen, with complete comparisons reported in Appendix~\ref{app:full_main_results}, where each method appears only on benchmarks for which its native constraint mechanism is directly applicable. Kolmogorov Flow is evaluated at 20 BASE evaluations; Dynamic Stall and Darcy Flow are evaluated at $N\in\{1,5,10,20\}$.
For PAFM, base NFE counts BASE evaluations; each configuration also makes $N$ lightweight TRD calls. For optimization-based or multistage samplers, the table notes distinguish the base budget from actual network, gradient, and correction calls. Fixed high-budget references are listed separately.

\textbf{Timing and implementation}. Inference time (IT) measures the deployed learned generator itself: it starts from an initialized network state and includes all rollout operations, including TRD when used. Importantly, physical initialization is an evaluation convention, not a deployment requirement. As shown in Appendix~\ref{app:prior_ablation}, the same frozen BASE+TRD checkpoints can generate directly from physics-free Gaussian initialization, without invoking the physical completion map. We treat completed-prior construction as an optional initialization cost rather than part of the sampler, and report it separately in Appendix~\ref{app:prior_cost} for completeness. Training costs are reported in Appendix~\ref{sec:computational_cost}. Wall-clock measurements reported in tables are obtained on the same server, using the median over five repetitions after warm-up. Architectures, optimization, and recovery settings are detailed in Appendix~\ref{app:implementation}.

\subsection{Results on Physical-Field Benchmarks}\label{sec:results}
\subsubsection{Kolmogorov Flow}\label{sec:exp_kolmogorov}
For this Reynolds-number-conditioned velocity benchmark, Fourier projection constructs divergence-free teacher fields. The constraint is linear, so averaging feasible transitions preserves feasibility; the endpoint residual mainly reflects learned transition and rollout error. Table~\ref{tab:kolmogorov_results} reports physical, distributional, conditional-statistics, and timing metrics at $N=20$.

\begin{table*}[!t]
\centering
\caption{
Kolmogorov Flow results on 16 unseen Reynolds numbers with 128 generated samples per condition. PAFM w/o TRD is the BASE finite transition map.
Metrics are reported with the scaling factors shown in the row labels. Lower is better; best and second-best are bold and underlined.
}
\label{tab:kolmogorov_results}

\begingroup
\scriptsize
\setlength{\tabcolsep}{2.6pt}
\renewcommand{\arraystretch}{0.98}

\begin{tabular*}{\textwidth}{
@{\extracolsep{\fill}}
lccccccc
@{}
}
\toprule
&
\multicolumn{5}{c}{Baselines}
&
\multicolumn{2}{c}{Ours}
\\
\cmidrule(lr){2-6}
\cmidrule(lr){7-8}

Metric
& FM-OT
& DiffusionPDE
& D-Flow
& PCFM
& PBFM
& \shortstack{w/o\\TRD}
& PAFM
\\
\midrule

NFE
& 20 & 20 & 20 & 20 & 20 & 20 & 20
\\

RE $\cdot 10^{1}$
& 3.4132
& 0.3843
& 93.499
& $\mathbf{6.13{\times}10^{-10}}$
& 1.2393
& 1.1292
& \underline{0.1741}
\\

WD $\cdot 10^{1}$
& 1.1093
& 1.0867
& 1.5063
& 6.1016
& 1.3786
& \textbf{1.0629}
& \underline{1.0642}
\\

JS $\cdot 10^{2}$
& 6.7225
& 6.7947
& 7.0641
& 12.617
& 6.9945
& \textbf{6.6869}
& \underline{6.6876}
\\

MMSE $\cdot 10^{4}$
& 2.541
& 3.110
& \textbf{2.105}
& 9.333
& 4.867
& 2.418
& \underline{2.407}
\\

SMSE $\cdot 10^{4}$
& 3.041
& \textbf{1.431}
& 10.385
& 234.012
& 4.250
& \underline{2.139}
& 2.170
\\

IT [ms/sample]
& \textbf{21.97}
& 2623.68
& 5973.78
& 233.04
& 22.24
& \underline{22.22}
& 22.32
\\

\bottomrule
\end{tabular*}

\endgroup
\vspace{-5pt}
\end{table*}

\begin{wrapfigure}{r}{0.45\textwidth}
    \vspace{-13pt}
    \centering
    \includegraphics[width=0.95\linewidth]{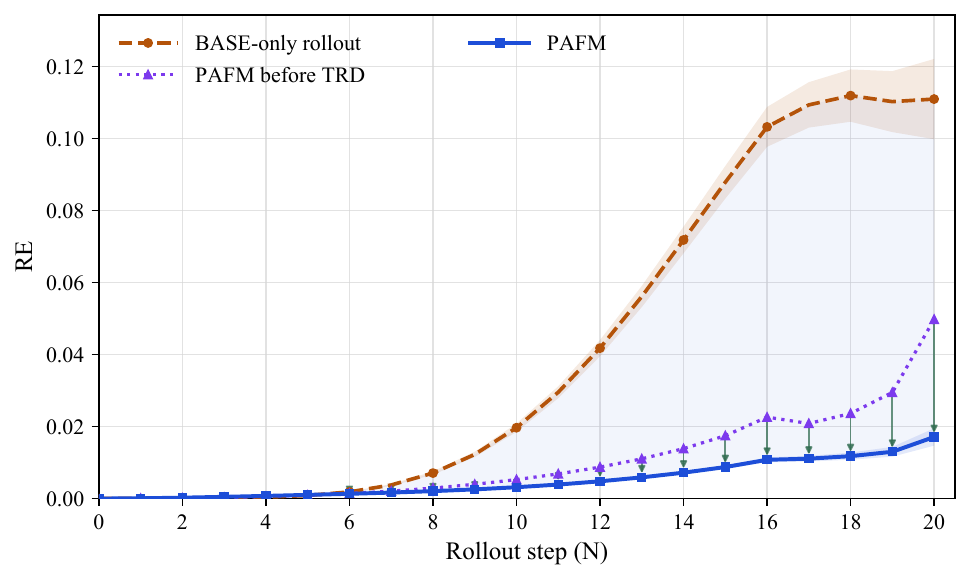}
    \vspace{-10pt}
    \caption{Kolmogorov stepwise residual at $N=20$.
BASE-only follows an independent uncorrected rollout.
PAFM before TRD shows the BASE-predicted next state
from each recovered PAFM state, while PAFM shows
the corresponding state after TRD. Shading indicates 95\% confidence intervals.}
    \vspace{-35pt}
    \label{fig:kolmogorov_rollout}
\end{wrapfigure}

Without TRD, PAFM already improves PBFM's residual ($0.1129$ versus $0.1239$) while retaining FM-OT-level distributional quality. TRD reduces the endpoint residual to $0.0174$ and suppresses stepwise divergence error (Figure~\ref{fig:kolmogorov_rollout}) with negligible latency. Only PCFM attains a lower residual, using online projection at substantially higher inference cost.

\subsubsection{Dynamic Stall}\label{sec:exp_dynamic}
Dynamic Stall is our main conditional benchmark. Given four operating parameters, the model jointly generates six high-dimensional, strongly coupled physical fields subject to two nonlinear constraints. The underlying flow also contains highly nonlinear phenomena such as moving shock waves, making this a demanding test of whether PAFM can reproduce the conditional field distribution while maintaining physical consistency across all predicted quantities.

\begin{table}[t]
\centering
\caption{Dynamic Stall: physical residual (Total), distributional error, and runtime across budgets. Lower is better. Residuals, WD/JS, and SMSE use the scaling factors $10^6$, $10^4$, and $10^5$, respectively. Full results, including Ideal, Wall, and MMSE, are in Appendix~\ref{app:full_main_results}.}
\label{tab:dynamic_nfe}
\small
\setlength{\tabcolsep}{5pt}
\renewcommand{\arraystretch}{1.02}
\begin{tabular*}{\textwidth}{@{\extracolsep{\fill}}clrrrrr@{}}
\toprule
NFE & Method & Total & WD & JS & SMSE & IT (ms) \\
\midrule
1 & PBFM & 46.1802 & 22.4446 & 33.7547 & 6.6768 & 0.4332 \\
   & PAFM & 0.6780 & 9.4064 & 28.0477 & 7.2840 & 0.4644 \\
  \midrule
5 & PBFM & 0.3985 & 7.4753 & 5.0228 & 1.3030 & 1.5144 \\
  & PAFM & 0.0100 & 6.2387 & 8.9274 & 7.2737 & 1.7051 \\
  \midrule
10 & PBFM & 0.3035 & 7.0796 & 4.2106 & 0.9682 & 2.8436 \\
   & PAFM & 0.0138 & 5.9905 & 5.3922 & 2.7233 & 3.3636 \\
\midrule
20 & FM-OT & 5.5982 & 6.8774 & 5.1800 & 1.3318 & 4.7030 \\
   & D-Flow & 1.9796 & 8.0409 & 5.0270 & 1.4256 & 13288.3153 \\
   & PCFM & 0.0002 & 9.0410 & 9.0251 & 7.6688 & 61.6236 \\
   & PBFM & 0.3376 & 7.0618 & 3.9945 & 0.8781 & 5.7570 \\
   & PAFM & 0.0075 & 5.5943 & 3.8970 & 1.4513 & 6.2478 \\
\bottomrule
\end{tabular*}
\end{table}

\begin{figure}[t]
\centering
\vspace{-5pt}

\begin{minipage}[t]{0.63\linewidth}
    \vspace{0pt}
    \centering
    \includegraphics[width=0.98\linewidth]{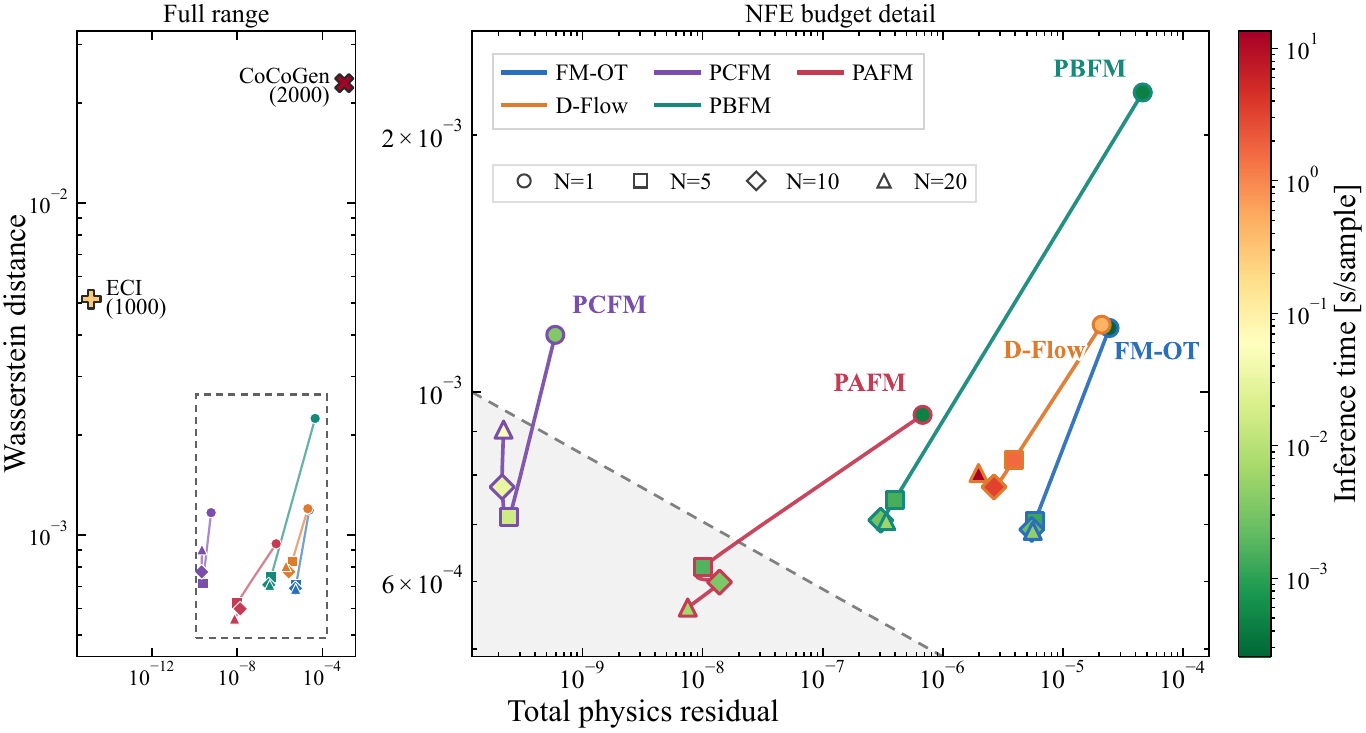}
    \caption{Dynamic Stall trade-offs across budgets.
    Left: full range; right: budget detail.
    Shapes indicate base budgets and fill colors
    indicate inference time.}
    \label{fig:dynamic_stall_tradeoff}
\end{minipage}%
\hfill
\begin{minipage}[t]{0.35\linewidth}
    \vspace{0pt}
    \centering
    \includegraphics[
        pagebox=cropbox,
        width=0.98\linewidth
    ]{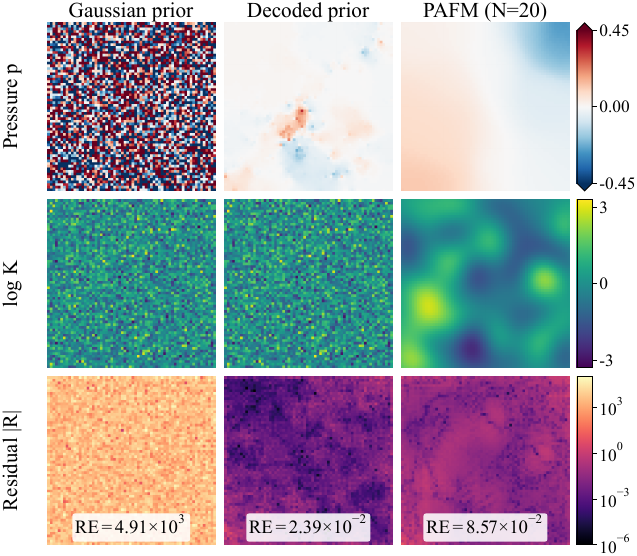}
    \caption{Darcy initialization and generation
    from a Gaussian reference to the physically
    completed prior and the final PAFM sample.}
    \label{fig:darcy_prior_generation}
\end{minipage}

\vspace{-10pt}
\end{figure}


At every shared budget, PAFM improves on PBFM in both Total residual and WD (Table~\ref{tab:dynamic_nfe}). At $N=20$, those gains are $97.8\%$ and $20.8\%$, respectively; PBFM retains the better SMSE, indicating less accurate conditional spread for PAFM. Figure~\ref{fig:dynamic_stall_tradeoff} shows that PCFM attains a lower residual with online corrections, whereas PAFM has lower WD at every shared budget and needs about one tenth of PCFM's inference time at $N=20$. One-step PAFM has lower WD than one-step PBFM but underestimates conditional variability. More transitions improve ensemble metrics, while residuals need not decrease monotonically. The full metrics and correction-call accounting appear in Appendix~\ref{app:full_main_results}.

\subsubsection{Darcy Flow}\label{sec:exp_darcy}
Darcy Flow is our most demanding test of global physical coupling.
Permeability $K$ and pressure $p$ are linked by a coefficient-dependent elliptic PDE, so a local change in $K$ can influence $p$ across the entire domain. Each teacher
next-state must therefore preserve a nonlocal sample-wise coefficient--solution relation, making both transition prediction and rollout recovery substantially more
challenging than under local algebraic constraints.


Under fixed forcing, boundary conditions, and pressure gauge, all stochastic variation is carried by $a=\log K$, while $p$ is determined by the generated permeability. 
Darcy therefore directly tests whether PAFM can learn this global completion well enough to avoid online elliptic solves.
Figure~\ref{fig:darcy_prior_generation} illustrates the resulting initialization and generation process.


\begin{table}[t]
\centering
\caption{Darcy Flow: residual, marginal Wasserstein distances, validity, and runtime. All errors are lower-is-better. The full multi-budget comparison and JS metrics are in Appendix~\ref{app:full_main_results}.}
\label{tab:darcy_results}
\small
\setlength{\tabcolsep}{5pt}
\renewcommand{\arraystretch}{1.02}
\begin{tabular*}{\textwidth}{@{\extracolsep{\fill}}clrrrrr@{}}
\toprule
NFE & Method & RE & $\mathrm{WD}_p$ & $\mathrm{WD}_K$ & Valid & IT (ms) \\
\midrule
 1 & PAFM & 0.0301 & 0.006710 & 0.797580 & 1.0000 & 0.2847 \\
\midrule
 5 & PAFM & 0.0306 & 0.005009 & 0.410762 & 1.0000 & 1.4020 \\
\midrule
 10  & PAFM & 0.0320 & 0.003218 & 0.240570 & 1.0000 & 2.7983 \\
\midrule
20 & FM-OT & 3.7771 & 0.000671 & 0.076421 & 0.9990 & 3.3712 \\
   & D-Flow & 1.6144 & 0.002400 & 0.185848 & 0.9990 & 4752.133 \\
   & DiffusionPDE & 5.3063 & 0.006656 & 0.034896 & 0.9102 & 165.5825 \\
   & PBFM & 0.8427 & 0.014997 & 0.529766 & 0.9971 & 3.3783 \\
   & PAFM & 0.0399 & 0.002474 & 0.131098 & 1.0000 & 5.6011 \\
\bottomrule
\end{tabular*}
\end{table}



Table~\ref{tab:darcy_results} and Figure~\ref{fig:darcy_tradeoff} summarize the Darcy results across deployment budgets; complete metrics are reported in Appendix~\ref{app:full_main_results}, with teacher-completion ablations in Appendix~\ref{app:darcy_no_decoder}.
At $N=20$, PAFM reaches RE $0.0399$ and
$\mathrm{WD}_K=0.1311$ in $5.60$ ms/sample, improving both over PBFM (RE $0.8427$, $\mathrm{WD}_K=0.5298$). FM-OT attains lower
$\mathrm{WD}_K=0.0764$ but much larger RE $3.7771$, while D-Flow is weaker in both and requires $4752$ ms/sample. Across budgets, all PAFM points remain valid with RE $<10^{-1}$, while larger budgets improve the pressure--permeability distribution (Figure~\ref{fig:darcy_tradeoff}).

\begin{figure}[htbp]
    \centering
    \vspace{-2pt}
    \includegraphics[width=0.85\linewidth]{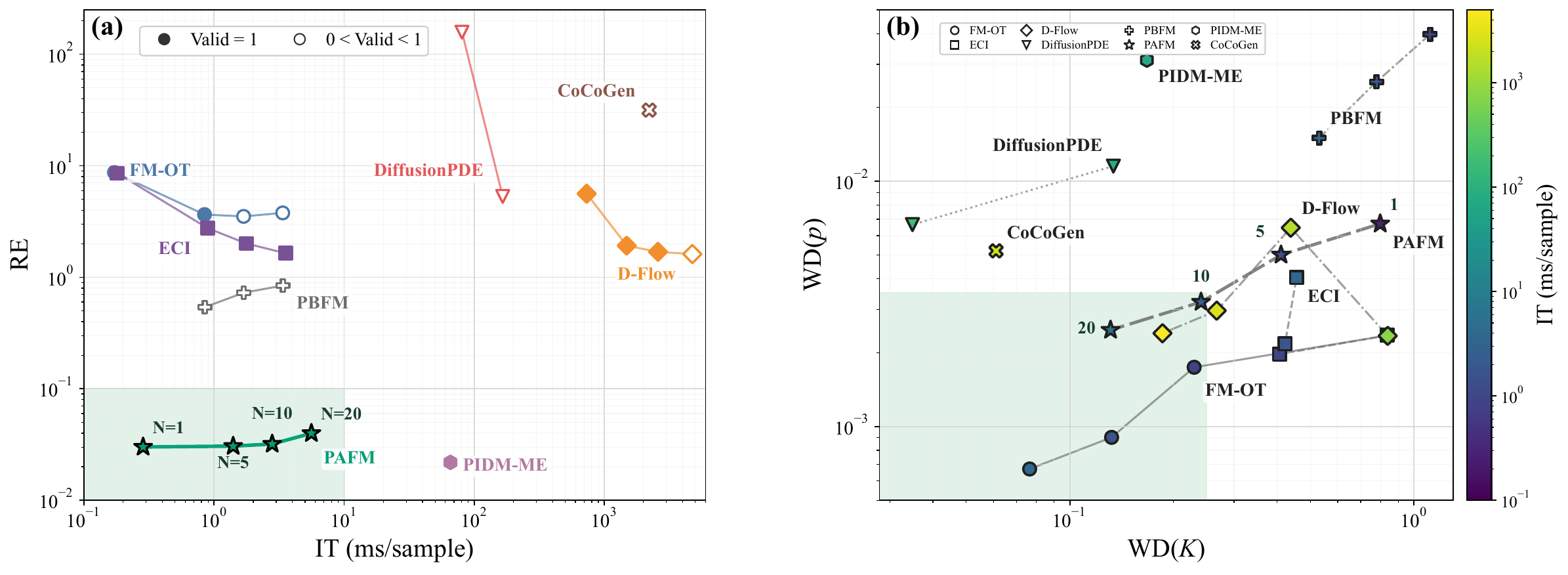}
    \vspace{-2pt}
    \caption{Darcy trade-offs across budgets: (a) residual versus inference time, with marker fill indicating validity; (b) pressure versus permeability WD, with color indicating inference time.}
    \vspace{-10pt}
    \label{fig:darcy_tradeoff}
\end{figure}

\subsubsection{Teacher-Path and Recovery Analysis}
\label{sec:exp_mechanisms}


\textbf{Effect of the heat bridge}.
BASE-only Heat--Linear comparisons isolate the effect of
the teacher path. In a 5,000-update Kolmogorov pilot,
Heat reduces WD by $24.4\%$ and MMSE by $66.3\%$.
After longer training, it retains lower physical residual,
SMSE, and spectral errors despite similar WD and JS
(Appendix~\ref{app:kol_spectral}).
Heat also improves WD, JS, and MMSE on Dynamic Stall
(Appendix~\ref{app:dynamic_heat_linear}).
These results support coarse-to-fine target construction
as a useful way to organize finite-transition learning.

\textbf{Transition budget and diversity}.
We evaluate sample diversity using variance ratio
(VR, ideal 1) and pointwise 5--95\% interval coverage
(nominal 90\%). On Dynamic Stall, increasing $N$
from 1 to 20 improves VR from 0.0137 to 0.6716
and coverage from $34.04\%$ to $83.92\%$.
At $N=20$, Darcy permeability achieves VR 0.6054
and coverage $84.74\%$, compared with 0.2537 and
$77.88\%$ for PBFM.
These results complement the marginal metrics and are
consistent with the transition-averaging analysis in
Appendix~\ref{app:probability_transport}.
Full cross-method results are given
in Appendix~\ref{app:diversity}.

\textbf{Intermediate versus terminal recovery}.
Using the same frozen Dynamic Stall BASE, we compare
intermediate and terminal-only recovery.
Applying identical exact terminal completion gives
both trajectories residuals near $8.35\times10^{-16}$,
yet PAFM retains $1.0\%$ lower WD and $7.0\%$ lower JS.
The result supports the role of recovered coupled fields
as inputs to subsequent BASE transitions, allowing physical
recovery to influence the remaining transport.
The complete comparison, including learned terminal recovery,
is reported in Appendix~\ref{app:terminal_completion}.


\subsubsection{Deployment and Computational Cost}
\label{sec:exp_deployment}


\textbf{Solver-free initialization}.
The same frozen checkpoints can generate directly
from Gaussian free coordinates without physical
completion (Appendix~\ref{app:prior_ablation}).
Kolmogorov and Dynamic Stall retain similar metrics.
For Darcy, this removes the 11.503 ms/sample initial
pressure solve while increasing $\mathrm{WD}_K$
from 0.1311 to 0.2011.
Initialization costs are reported separately in
Appendix~\ref{app:prior_cost}.

\textbf{Training cost}.
At $N=20$, BASE training takes only $0.0558$--$0.474$
s/update across all our benchmarks, including teacher
completion, with less than $3$ GiB peak GPU memory,
making training feasible on a single NVIDIA RTX 4090.
By directly supervising physically aligned finite
next-state predictions, PAFM avoids additional sampling
steps for refining terminal-state estimates and the
associated training overhead.
Offline TRD target construction takes at most
about $1.5$ min.
The per-task breakdown is provided in
Appendix~\ref{sec:computational_cost}.

\section{Limitations and Conclusion}
\paragraph{Limitations.}
PAFM relies on sufficiently accurate and computationally
affordable physical completion to construct training targets. Since finite transitions and physical recovery are learned approximations, exact physical feasibility is not guaranteed during sampling.
Moreover, each deployment step budget requires a separately trained model, limiting flexibility in sampling length.

\paragraph{Conclusion.}
PAFM reformulates physics-constrained generation as a sequence of physically aligned predictions of complete, coupled fields.
By incorporating physical relations into every finite transition target, it enables direct physical supervision without generating terminal samples during training. Combined with lightweight learned recovery, PAFM achieves strong physical consistency and competitive distributional fidelity across linear, local nonlinear, and globally coupled constraints, with millisecond-scale inference and no inter-step physical solves.

\subsection*{AI use statement}
Generative AI tools 
were used to find and summarize related literature and to draft, edit, and format portions of the manuscript and its LaTeX source. We did not use generative AI to implement the method, design or tune experiments, generate or process data, formulate mathematical claims or proofs, or interpret numerical results. The authors reviewed and revised all AI-assisted text, checked references against the cited works, and checked scientific statements against the method and experimental records. We take responsibility for the final content of this work, including text, claims, and artifacts produced with the aid of generative AI.

\subsection*{Ethics statement}
This work studies physical-field generation using numerical simulations and previously released PDE and CFD benchmark datasets; it does not involve human participants or personal data. Generated fields are approximations and can retain nonzero physical residuals. They should therefore be checked with an appropriate physical solver before use in safety-critical engineering decisions. We report physical consistency together with distributional accuracy and inference cost to make these limitations visible.

\subsection*{Reproducibility statement}
\S\ref{sec:method} defines the teacher construction, BASE and TRD objectives, and sampling procedure. \S\ref{sec:experimental_design} specifies the evaluation protocol; Appendix~\ref{app:benchmarks} documents dataset provenance, preprocessing, splits, constraints, and metrics for all three benchmarks. Appendix~\ref{app:implementation} gives transition grids, architectures, optimization settings, and recovery configurations. Assumptions and proofs are provided in Appendices~\ref{app:probability_transport} and~\ref{app:cag}, and complete multi-budget results are reported in Appendix~\ref{app:full_main_results}.

\bibliography{iclr2027_conference}
\bibliographystyle{iclr2027_conference}
\clearpage
\appendix

\section{Probabilistic Formulation and Transport Error Bounds}
\label{app:probability_transport}
This section formulates PAFM as a discrete probabilistic transport
model and characterizes its distributional and physical errors.
Appendix~\ref{app:cag} then analyzes the constraint averaging gap
arising from its deterministic transition objective.

\subsection{Physically completed probability paths}
\label{app:decoded_probability_path}

Fix a condition \(c\). We work in normalized state coordinates and write
\[
    D=\mathcal A\circ D_c,
\qquad
E=E_c\circ\mathcal A^{-1},
\qquad
R=R_c\circ\mathcal A^{-1}.
\]
where \(\mathcal A\) is the fixed affine normalization.
Thus, \(D\) applies the fixed physical
completion map in normalized coordinates, \(E\) extracts task-defined generating coordinates, and \(R\) evaluates the physical residual.

Let \(p_{\mathrm{data}}\) denote the normalized data distribution and define
\[
    q_0=\mathcal N(0,I),
    \qquad
    q_1=E_{\#}p_{\mathrm{data}}.
\]
Here \(\#\) denotes pushforward of a probability measure.
The source--target coupling \(\pi\) has marginals \(q_0\) and \(q_1\).
For \((Z_0,Z_1)\sim\pi\), PAFM constructs
\begin{equation}
    Z_t=(1-t)Z_0+t e^{-\kappa(1-t)L}Z_1,
    \qquad
    S_t=D(Z_t).
    \label{eq:prob_decoded_path}
\end{equation}
On the deployment grid \(0=t_0<\cdots<t_N=1\), write
\(S_k=S_{t_k}\), \(h_k=t_{k+1}-t_k\), and
\(\mu_k=\operatorname{Law}
(S_k)\).
The bridge endpoints and the physical completion bound give
\begin{equation}
    \mu_0=D_{\#}q_0,
    \qquad
    \mu_N=D_{\#}q_1,
    \qquad
    \|R(S_k)\|_2\leq\varepsilon_{\mathrm{dec},c}
    \quad\text{almost surely}.
    \label{eq:prob_teacher_marginals}
\end{equation}
These statements do not require an ambient-space density or a global smooth-manifold parameterization.

The terminal teacher distribution contains physically re-completed data.
Consequently,
\begin{equation}
    W_2(\mu_N,p_{\mathrm{data}})
    \leq \eta_{\mathrm{data}},
    \qquad
    \eta_{\mathrm{data}}^2
    =
    \mathbb E_{Y\sim p_{\mathrm{data}}}
    \|D(E(Y))-Y\|_2^2.
    \label{eq:prob_decoder_bias}
\end{equation}
The bound follows by coupling each data state with its re-completed counterpart. It separates re-completion bias from learning error.

\subsection{Conditional transitions and finite-increment learning}\label{app:conditional_transitions}
The teacher path induces a conditional transition kernel
\[
    K_k(s,B)
    =
    \mathbb P(S_{k+1}\in B\mid S_k=s).
\]
By the law of total probability,
\begin{equation}
\mu_{k+1}(B)
=
\int_{\mathcal S} K_k(s,B)\,{\rm d}\mu_k(s).
\end{equation}
Thus, successively sampling these exact kernels from \(\mu_0\) recovers all teacher marginals.
This statement does not require the original paired path to be Markov;
it concerns its one-time distributions.

PAFM represents each teacher transition by a deterministic finite map.
For a given current state \(s\), however, the teacher process may admit multiple possible next states. We therefore define their conditional mean
and covariance as
\[
    m_k(s)=\mathbb E[S_{k+1}\mid S_k=s],
    \qquad
    \Sigma_k(s)=\operatorname{Cov}(S_{k+1}\mid S_k=s).
\]
Under squared transition loss, any deterministic next-state predictor
\(B_k\) satisfies
\begin{equation}
\begin{aligned}
    \mathbb E[\|B_k(S_k)-S_{k+1}\|_2^2]
    &=
    \mathbb E[\|B_k(S_k)-m_k(S_k)\|_2^2]+V_k,\\
    V_k
    &:=
    \mathbb E [\operatorname{tr} \Sigma_k(S_k)].
\end{aligned}
\label{eq:prob_regression_decomposition}
\end{equation}
Here \(V_k\) is the expected conditional variance of the teacher transition.
Equivalently,
\begin{equation}
    V_k
    =
    \mathbb E
    \bigl\|
        S_{k+1}-m_k(S_k)
    \bigr\|_2^2,
\end{equation}
so it measures how much the possible next states remain dispersed even after
the current state \(S_k\) is known. It is therefore an intrinsic ambiguity of the deterministic transition problem rather than an approximation error of the network.

Because \(V_k\) is independent of \(B_k\), the unrestricted Bayes-optimal
deterministic prediction is
\[
    B_k^\star(s)=m_k(s).
\]
PAFM parameterizes the same transition through a finite increment,
\[
    B_k(s)=s+f_{\theta}(s,t_k,c),
\]
and hence the corresponding optimal increment is
\begin{equation}
    f_{\theta}^\star(s,t_k,c)=m_k(s)-s.
\end{equation}
Thus, squared finite-transition regression drives the model toward the conditional mean transition, while any nonzero \(V_k\) represents transition variability that a deterministic map cannot reproduce. Positive step-dependent weighting only rescales this transition-only objective and does not change its conditional optimum.

Even when this conditional mean is learned exactly, replacing the
stochastic teacher transition by a deterministic mean map generally does
not preserve the next-state distribution. By the law of total covariance,
\begin{equation}
    \operatorname{Cov}(S_{k+1})
    =
    \operatorname{Cov}(m_k(S_k))
    +
    \mathbb E[\Sigma_k(S_k)].
    \label{eq:prob_total_covariance}
\end{equation}
The deterministic Bayes predictor \(B_k^\star(S_k)=m_k(S_k)\) retains only
the first term. Hence, whenever \(V_k>0\), it discards nonzero conditional variation and cannot exactly reproduce the teacher next-state marginal in
general. This is a distributional consequence of finite-transition averaging; whether the averaged prediction also violates the physical
constraint depends on the geometry of that constraint and is analyzed in Appendix~\ref{app:cag}.

\subsection{Distributional and physical error bounds}
\label{app:discrete_transport_guarantees}

Let \(T_k\) be the complete deployed transition, including the recovery
head when enabled:
\[
    \widehat S_{k+1}=T_k(\widehat S_k),
    \qquad
    \widehat\mu_k=\operatorname{Law}(\widehat S_k).
\]
Set
\[
    e_k=W_2(\widehat\mu_k,\mu_k),
    \qquad
    \beta_k=\|T_k-m_k\|_{L^2(\mu_k)}.
\]
The term \(\beta_k\) includes approximation error and any departure from the conditional mean caused by physical supervision or recovery.

\paragraph{Proposition (finite-budget transport error).}
Assume finite second moments and that \(T_k\) is
\(\ell_k\)-Lipschitz on the relevant states. Then
\begin{equation}
    e_{k+1}^2
    \leq
    (\ell_ke_k+\beta_k)^2+V_k.
    \label{eq:prob_error_recursion}
\end{equation}
Consequently, with
\[
    \omega_k=\prod_{j=k+1}^{N-1}\ell_j,
    \qquad
    \omega_{\mathrm{init}}=\prod_{j=0}^{N-1}\ell_j,
\]
and empty products equal to one,
\begin{equation}
\begin{aligned}
    W_2(\widehat\mu_N,p_{\mathrm{data}})
    \leq\;&
    \sum_{k=0}^{N-1}\omega_k\beta_k
    +
    \left(
        \omega_{\mathrm{init}}^2e_0^2
        +
        \sum_{k=0}^{N-1}\omega_k^2V_k
    \right)^{1/2}
    +
    \eta_{\mathrm{data}}.
\end{aligned}
    \label{eq:prob_terminal_bound}
\end{equation}

\paragraph{Proof.}
Couple \(\widehat S\sim\widehat\mu_k\) and \(S\sim\mu_k\)
optimally. Given \(S\), draw \(Y\sim K_k(S,\cdot)\)
independently of \(\widehat S\).
Then \(Y\sim\mu_{k+1}\), and conditional centering yields
\[
\begin{aligned}
    \mathbb E\|T_k(\widehat S)-Y\|_2^2
    &=
    \mathbb E\|T_k(\widehat S)-m_k(S)\|_2^2+V_k\\
    &\leq(\ell_ke_k+\beta_k)^2+V_k.
\end{aligned}
\]
This proves Eq.~\ref{eq:prob_error_recursion}.
Unrolling the recursion using
\[
    \sqrt{(u+v)^2+w^2}
    \leq \sqrt{u^2+w^2}+v,
    \qquad u,v,w\geq0,
\]
and then applying Eq.~\ref{eq:prob_decoder_bias}
gives Eq.~\ref{eq:prob_terminal_bound}.
\hfill\(\square\)

The bound distinguishes prior mismatch, conditional ambiguity,
map error and its rollout amplification, and endpoint re-completion
error. In particular, if uniformly over a sequence of trained grids
\[
    \ell_k\leq1+Lh_k,
    \qquad
    V_k\leq M^2h_k^2,
\]
then
\begin{equation}
    W_2(\widehat\mu_N,p_{\mathrm{data}})
    \leq
    e^L\left(
        e_0+\sum_k\beta_k+M\sqrt{h_{\max}}
    \right)
    +\eta_{\mathrm{data}},
    \qquad
    h_{\max}=\max_kh_k.
    \label{eq:prob_grid_consistency}
\end{equation}
Thus, stable deployment-aligned maps are consistent with the
re-completed target when \(h_{\max}\to0\), \(e_0\to0\), and
\(\sum_k\beta_k\to0\).
These are additional assumptions, not consequences of increasing
the sampling budget of a fixed checkpoint.

\paragraph{Physical-closure recovery.}
Define \(P=D\circ E\).
For a provisional sampling state \(\bar S\), write the recovered
output as
\[
    \widehat S=P(\bar S)+\varepsilon,
    \qquad
    \rho=
    \left(\mathbb E\|\varepsilon\|_2^2\right)^{1/2}.
\]
Assume the extracted variables are in the domain of $D_c$.
If \(R\) is \(L_R\)-Lipschitz, then
\begin{equation}
    \left(
        \mathbb E\|R(\widehat S)\|_2^2
    \right)^{1/2}
    \leq
    \varepsilon_{\mathrm{dec},c}+L_R\rho.
    \label{eq:prob_recovery_residual}
\end{equation}
If \(D\) is also \(L_D\)-Lipschitz and
\(\bar q=\operatorname{Law}(E(\bar S))\), then
\begin{equation}
    W_2(\operatorname{Law}(\widehat S),p_{\mathrm{data}})
    \leq
    \rho+L_DW_2(\bar q,q_1)+\eta_{\mathrm{data}}.
    \label{eq:prob_recovery_distribution}
\end{equation}
Both follow by comparing \(\widehat S\) with \(P(\bar S)\).
They separate recovery accuracy from underlying distribution accuracy:
completion-aligned recovery can control physical error without itself
recovering missing conditional variability.
Here \(\rho\) is evaluated on actual sampling inputs; a small
empirical training loss alone does not establish this quantity.

\section{Constraint Averaging Gap in Finite Transitions}
\label{app:cag}

Appendix~\ref{app:probability_transport} establishes that squared
finite-increment regression selects a conditional mean.
We now characterize when this mean violates the physical constraints,
even though every teacher next state is feasible.
We retain its notation and normalized coordinates.

\subsection{From feasible samples to an averaged prediction}
\label{app:cag_definition}

Fix a step \(k\) and current state \(S_k=s\). Write
\[
    Y=S_{k+1},
    \qquad
    m=m_k(s),
    \qquad
    \delta=Y-m,
    \qquad
    \Sigma=\Sigma_k(s).
\]
Each realized teacher increment \(Y-s\) reaches a state satisfying
\[
    \|R(Y)\|_2\leq\varepsilon_{\mathrm{dec},c}.
\]
Thus, matching an individual teacher increment is compatible with teacher feasibility. However, the network does not observe the hidden endpoint pairing and generally learns an average over its
possible transitions.

We define
\begin{equation}
    \operatorname{CAG}_k(s)=\|R(m_k(s))\|_2.
    \label{eq:cag_definition}
\end{equation}
CAG is the physical residual of the conditional-mean prediction, not the conditional variance itself.
With a numerical completion map, it is interpreted relative to the completion residual floor.

\subsection{Curvature and conditional ambiguity}\label{app:cag_curvature}
\textbf{Proposition (curvature--ambiguity bound)}.
Suppose \(R\) is twice continuously differentiable on a convex region containing the conditional next states and their mean, with
\[
    \|D^2R(y)[u,u]\|_2\leq M_R\|u\|_2^2.
\]
Then
\begin{equation}
    \operatorname{CAG}_k(s)
    \leq
    \varepsilon_{\mathrm{dec},c}
    +
    \frac{M_R}{2}\operatorname{tr}\Sigma_k(s).
    \label{eq:cag_curvature_bound}
\end{equation}

\paragraph{Proof.}
Taylor expansion with integral remainder gives
\[
    R(m+\delta)
    =
    R(m)+J_R(m)\delta
    +
    \int_0^1(1-\tau)
    D^2R(m+\tau\delta)[\delta,\delta]\,{\rm d}\tau.
\]
Taking conditional expectations eliminates the linear term because
\(\mathbb E[\delta\mid s]=0\). Hence
\begin{equation}
\begin{aligned}
    R(m)
    &=
    \mathbb E[R(Y)\mid s]\\
    &\quad-
    \mathbb E\left[
        \int_0^1(1-\tau)
        D^2R(m+\tau\delta)[\delta,\delta]\,{\rm d}\tau
        \,\middle|\,s
    \right].
\end{aligned}
    \label{eq:cag_exact_decomposition}
\end{equation}
The physical completion bound and
\(\mathbb E[\|\delta\|_2^2\mid s]=\operatorname{tr}\Sigma_k(s)\)
prove the claim.
\hfill\(\square\)

With exact physical completion, CAG vanishes if the conditional transition
is unique or if the constraint is affine.
The latter explains why averaging incompressible teacher states can
preserve a linear divergence constraint while still changing the
generated covariance, as shown in
Eq.~\ref{eq:prob_total_covariance}.
For nonlinear relations, ambiguity contributes to physical error
through the curvature of the constraint.

\textbf{Dependence on transition length}. Suppose locally, for an interval of length \(h\),
\[
    S_{t+h}-S_t=hU_t+Q_h,
    \qquad
    \mathbb E[\|Q_h\|_2^2\mid S_t=s]=O(h^4),
\]
with bounded conditional second moment of \(U_t\).
Then
\[
    \operatorname{Cov}(S_{t+h}\mid S_t=s)
    =
    h^2\operatorname{Cov}(U_t\mid S_t=s)+O(h^3),
\]
and therefore
\begin{equation}
    \operatorname{CAG}_{t,h}(s)
    \leq
    \varepsilon_{\mathrm{dec},c}+O(h^2).
    \label{eq:cag_step_size}
\end{equation}
Shorter transitions reduce the displacement over which ambiguity
interacts with constraint curvature; they need not remove the
underlying endpoint ambiguity.
Heat and linear paths induce different conditional covariances,
but the bound does not imply that heat always produces a smaller CAG.

\textbf{Distributional effect of transition averaging}. The conditional ambiguity underlying CAG also affects distributional fidelity. Eq.~\ref{eq:prob_total_covariance} shows that deterministic transition regression suppresses the conditional variability represented by $\Sigma_k(s)$. Under the local short-step assumption above, $\operatorname{tr}\Sigma_{t,h}(s)=O(h^2)$, so finer transition grids reduce the variability averaged out by each finite map. Constraint curvature determines whether the same averaging also induces physical error: for affine constraints, CAG vanishes even though the distributional averaging effect may remain. The improved SMSE at larger deployment budgets in Dynamic Stall is consistent with this reduced local averaging, while the complete multi-step behavior also depends on approximation and rollout errors.

\subsection{Implications for the PAFM objective}\label{app:cag_objective}
By Eq.~\ref{eq:prob_regression_decomposition}, the unrestricted
conditional base objective is, up to an additive constant and a
positive interval weight,
\begin{equation}
    \min_{\tilde s}
    \|\tilde s-m_k(s)\|_2^2
    +
    \lambda_{\mathrm{phys}}\|R(\tilde s)\|_2^2.
    \label{eq:cag_regularized_objective}
\end{equation}
For any global minimizer \(\tilde s^\lambda\), comparison with \(\tilde s=m_k(s)\)
gives
\begin{equation}
    \|\tilde s^\lambda-m_k(s)\|_2
    \leq
    \sqrt{\lambda_{\mathrm{phys}}}\,
    \operatorname{CAG}_k(s).
    \label{eq:cag_regularization_shift}
\end{equation}
Thus, physical supervision can move the prediction away from an
infeasible conditional mean, while its idealized displacement is controlled by CAG. It does not reveal the hidden pairing or guarantee
recovery of the full conditional distribution.
Physical-closure recovery similarly controls physical error through
Eq.~\ref{eq:prob_recovery_residual}, while its distributional effect remains covered by
Equations~\ref{eq:prob_terminal_bound}
and~\ref{eq:prob_recovery_distribution}.

Finally, fixed training pairs should not be confused with a deterministic population coupling.
A finite bank can assign a unique endpoint to each stored source without establishing unique transitions for unseen sources.
For example, under independent source--target pairing and a single step,
\[
    m_0(s)=\mathbb E[S_1],
\]
so transition-only population regression selects a constant output.
The guarantees therefore retain conditional ambiguity and learning
error explicitly, rather than identifying exact teacher feasibility
with exact finite-budget generation.

\section{Benchmark Definitions, Data, and Evaluation Protocols}\label{app:benchmarks}
This section specifies the generated random field, conditioning information, physical constraints, data split, and evaluation protocol for each benchmark. The three tasks  cover a linear incompressibility constraint, local nonlinear algebraic relations, and a globally coupled elliptic PDE.  Throughout this paper, \emph{BASE} denotes the finite-transition backbone before transition recovery distillation (TRD). BASE predicts increments in the complete
normalized state, whereas the free-variable representation is used to construct physically consistent teacher paths and to identify the channels that TRD may correct. Table~\ref{tab:task_summary_appendix} summarizes the three instantiations.

\begin{table}[!t]
\centering
\caption{Benchmark instantiations. ``Condition'' denotes information supplied to the neural generator. Dynamic Stall geometry is fixed side information and is not counted among the six generated fields.}
\label{tab:task_summary_appendix}
\small
\setlength{\tabcolsep}{7pt}
\renewcommand{\arraystretch}{1.18}

\begin{tabular}{@{}p{0.28\linewidth}p{0.66\linewidth}@{}}
\toprule

\multicolumn{2}{l}{\textbf{Kolmogorov Flow}} \\
\midrule
Grid
& $128^2$, periodic \\

Generated state $x$
& $(u_x,u_y)$ \\

Free variables $z$
& unconstrained two-channel velocity field \\

Condition $c$
& scalar $\mathrm{Re}$ \\

Field(s) set by physical completion
& none in the stored state \\

Sample-wise constraint
& $\nabla\!\cdot u=0$ \\

\midrule
\multicolumn{2}{l}{\textbf{Dynamic Stall}} \\
\midrule
Grid
& $128^2$ \\

Generated state $x$
& $(p,g_x,g_y,T,\rho,\tau_w)$ \\

Free variables $z$
& $(\log T,\log\rho,q,\eta)$ \\

Condition $c$
& four operating parameters \\

Field(s) set by physical completion
& $(p,\tau_w)$ \\

Sample-wise constraint
& ideal-gas and wall-shear relations \\

\midrule
\multicolumn{2}{l}{\textbf{Darcy Flow}} \\
\midrule
Grid
& $64^2$ \\

Generated state $x$
& $(p,a)$, where $a=\log K$ \\

Free variables $z$
& $a$ \\

Condition $c$
& none \\

Field(s) set by physical completion
& $p$ \\

Sample-wise constraint
& $-\nabla\!\cdot(e^a\nabla p)=f$ \\

\bottomrule
\end{tabular}
\end{table}

\subsection{Kolmogorov Flow}
\label{app:kolmogorov_definition}

\paragraph{Dataset provenance and numerical generation.}
We use the Kolmogorov Flow HDF5 datasets released with PBFM
\citep{baldan2026pbfm}. The data were generated at spatial resolution
$128\times128$ using the vorticity--streamfunction formulation and the
GPU-accelerated Fourier spectral solver TorchFSM
\citep{liu2025torchfsm}. The corresponding TorchFSM Kolmogorov configuration uses the periodic domain $[0,2\pi)^2$ and evolves
vorticity according to
\[
    \partial_t\omega+\boldsymbol u\cdot\nabla\omega
    =\frac{1}{\mathrm{Re}}\Delta\omega
     -0.1\,\omega-4\cos(4y),
\]
with the velocity recovered from vorticity through the periodic
streamfunction solve. TorchFSM uses a fourth-order stable exponential
time-differencing Runge--Kutta integrator (SETDRK4) by default for
nonlinear operators, together with a default $2/3$ de-aliasing rule.
The PBFM simulations use the time step
$\Delta t=1/\mathrm{Re}$. Initial vorticity fields follow the
diffused-random-noise construction provided by TorchFSM.

For each Reynolds-number condition, the PBFM generation protocol runs
256 simulations from slightly perturbed initial states. Each simulation
is first advanced for 10,000 time steps to reach a statistically steady
state, after which snapshots are sampled every 4,000 time steps. This
procedure yields 1,024 stored velocity snapshots per condition
\citep{baldan2026pbfm}. We use the released HDF5 fields directly and do
not regenerate the simulation trajectories.

\paragraph{Field, conditioning, and residual.}
Each realization is a two-component velocity field
$u=(u_x,u_y)\in\mathbb{R}^{2\times128\times128}$ on the periodic domain $[0,2\pi)^2$. 
The scalar Reynolds number indexes the conditional data distribution and is normalized before entering the model as
\begin{equation}
    \widetilde{\mathrm{Re}}
    = \frac{\mathrm{Re}-300}{200}
    = \frac{\mathrm{Re}-100}{200}-1.
\end{equation}
Thus, the reference interval $\mathrm{Re}\in[100,500]$ is mapped to
$[-1,1]$. Independently, both velocity components are divided by the fixed field scale $5.0$. Physical consistency is measured only through incompressibility,
\begin{equation}
    R_{\mathrm K}(u)=\partial_x u_x+\partial_y u_y,
    \qquad
    \mathrm{RE}_{\mathrm K}
    =\mathbb{E}\!\left[\left\|R_{\mathrm K}(u)\right\|_2^2\right].
    \label{eq:app_kol_residual}
\end{equation}
Both derivatives follow the same periodic spectral convention as Leray projection
and evaluator. The reported RE is therefore the divergence residual, not the
full Navier--Stokes momentum residual.

\paragraph{Physical completion and physical prior.}
Let $P_{\mathrm L}$ denote the discrete Fourier--Leray projector. For Kolmogorov Flow, the free coordinates \(z\) form an unconstrained two-channel velocity field, while the complete teacher state is obtained by Leray projection,
\begin{equation}
   D(z)=P_{\mathrm L}z.
\end{equation}
We use the identity prior in the free-coordinate space,
\begin{equation}
 z_0=\xi, \qquad \xi\sim\mathcal N(0,I),
\end{equation}
and project it to the physical initial state
\begin{equation}
  s_0=P_{\mathrm L}z_0,
    \qquad x_0=\mathcal A^{-1}(s_0).
\end{equation}

The teacher sequence uses a periodic Fourier heat semigroup with $\kappa=0.01$ and the same Leray convention at every physically completed node.

\paragraph{Data split and preprocessing.}
The training HDF5 contains $32$ Reynolds conditions and $1{,}024$ fields per
condition. The disjoint test HDF5 contains $16$ unseen Reynolds conditions and
$1{,}024$ reference fields per condition. Formal evaluation generates $128$
samples for each unseen condition, for $2{,}048$ generated fields in total.
BASE and TRD selection use fixed conditions from the training file only; the
formal test file is accessed only after selection. Velocity channels are
divided by five during training and converted back to physical units before
evaluation.

\subsection{Dynamic Stall}
\label{app:dynamic_definition}

\paragraph{Dataset provenance and CFD generation.}
We use the Dynamic Stall datasets released with PBFM directly, without
regenerating the underlying CFD solutions \citep{baldan2026pbfm}.
The datasets were generated by solving the unsteady, compressible,
two-dimensional RANS equations around a sinusoidally pitching NACA0012
airfoil using ANSYS Fluent 2024 R2 \citep{ansys2024fluent}.
The computational mesh is an O-grid with 512 nodes along the airfoil
surface and 128 nodes in the wall-normal direction. Spatial
discretization uses a second-order upwind scheme, time integration uses
a second-order implicit scheme, gradients are reconstructed with the
least-squares cell-based method, and pressure--velocity coupling is
handled by the coupled solver with Rhie--Chow momentum interpolation.
Turbulence closure is provided by the SST model augmented with an
intermittency transport equation.

The sinusoidal pitching motion is imposed as rigid-body motion of the
mesh,
\begin{equation}
    \dot{\alpha}(t)=\omega\alpha_s\cos(\omega t),
\end{equation}
with the initial mesh rotated to the prescribed mean incidence
$\alpha_0$. Each pitching cycle is resolved with 2,048 time steps, and
the simulations are continued until periodic convergence
\citep{baldan2026pbfm}. The wall quantities over one complete pitching
cycle are subsequently represented on a $128\times128$
surface-location--cycle-phase grid. Hence, the two axes of each stored
field correspond to position along the airfoil surface and position
within the pitching cycle, respectively, rather than to the two
Cartesian coordinates of the full CFD domain.

\paragraph{State and local physical relations.}
One sample is a six-channel field
\begin{equation}
    x=(p,g_x,g_y,T,\rho,\tau_w)
    \in\mathbb{R}^{6\times128\times128}.
\end{equation}
Two additional geometry arrays encode the known local unit tangent. For
clarity, we denote this tangent by $\boldsymbol t=(t_x,t_y)$ and its unit normal
by $\boldsymbol n=(-t_y,t_x)$. These arrays are fixed side information used by
the physical completion map, residual, and recovery head; they are neither generated nor taken
from a future target. At each pixel, the state is required to satisfy
\begin{subequations}
\label{eq:app_dynamic_relations}
\begin{align}
    p &= \rho R_{\mathrm{air}}T,
    \qquad
    R_{\mathrm{air}}
    =\frac{8.31446261815324}{28.966}\times10^3,
    \label{eq:app_dynamic_ideal}\\
    \tau_w
    &=\operatorname{sgn}\!\left(\mu(T)\boldsymbol g\!\cdot\!\boldsymbol t\right)
      \mu(T)\|\boldsymbol g\|_2,
    \qquad
    \boldsymbol g=(g_x,g_y),
    \label{eq:app_dynamic_wall}\\
    \mu(T)
    &=1.716\times10^{-5}
      \frac{273.11+110.56}{T+110.56}
      \left(\frac{T}{273.11}\right)^{3/2}.
    \label{eq:app_sutherland}
\end{align}
\end{subequations}
The Ideal and Wall metrics in the main paper are the squared normalized
residuals of Equations~\ref{eq:app_dynamic_ideal} and
\ref{eq:app_dynamic_wall}; Total is their sum.

\paragraph{Free variables and analytical completion.}
We parameterize the gradient field by a signed magnitude $q$ and an angular
coordinate $\delta$,
\begin{equation}
    \boldsymbol g
    =q\bigl(\cos\delta\,\boldsymbol t+\sin\delta\,\boldsymbol n\bigr),
    \qquad
    \delta=\left(\frac{\pi}{2}-10^{-4}\right)\tanh\eta.
    \label{eq:app_dynamic_intrinsic}
\end{equation}
Together with $\log T$ and $\log\rho$, the standardized tuple
$z=(\log T,\log\rho,q,\eta)$ provides four independent coordinates. The fixed
completion map exponentiates the first two coordinates, reconstructs
$(g_x,g_y)$ using Eq.~\ref{eq:app_dynamic_intrinsic}, and sets
$p=\rho R_{\mathrm{air}}T$ and $\tau_w=\mu(T)q$. Only training-set statistics
are used for standardization. Before exponentiation, $\log T$ and $\log\rho$
are clipped to the corresponding training range enlarged by a $10\%$ margin.
A four-channel Gaussian draw can therefore be lifted pointwise to a complete
six-channel physical prior.

The six stored channels are normalized with means
$(10^5,10^7,4\!\times\!10^5,290,1.17,-2.55)$ and standard deviations
$(8\!\times\!10^4,1.8\!\times\!10^7,2\!\times\!10^7,56,0.8,400)$.
These affine transformations are coordinate encodings and do not alter the
physical definitions above.

\paragraph{Conditions and split.}
Each operating condition is one four-dimensional vector, rather than
one entry of a Cartesian product. Its components are the free-stream
Mach number, mean angle of attack, pitching amplitude, and reduced
frequency. The physical operating ranges are
$M_\infty\in[0.3,0.5]$,
$\alpha_0,\alpha_s\in[5^\circ,10^\circ]$, and
$k\in[0.05,0.1]$ \citep{baldan2026pbfm}.
To reproduce the released preprocessing, we use the condition channels
exactly as stored in the PBFM HDF5 files and apply the released
channelwise normalization unchanged.

The training file contains $128$ distinct nominal condition vectors
and $32$ realizations per nominal condition. The test file contains
$16$ unseen nominal condition vectors with $32$ reference realizations
each, and formal evaluation generates $128$ samples per test condition.
Training-file conditions $0$--$111$ are used for model fitting, while
conditions $112$--$127$ are reserved for BASE and TRD selection.
None of the formal test conditions are used for training or model
selection.

\subsection{Darcy Flow}
\label{app:darcy_definition}
\paragraph{Target-data provenance and permeability distribution.}
We use the Darcy Flow coefficient--solution pairs released with
Physics-Informed Diffusion Models
\citep{bastek2025pidm,bastek2024pidmdata}. The permeability is
log-normal,
\begin{equation}
    K(\xi)=\exp\big( G(\xi)\big),
    \qquad
    G(\cdot)\sim\mathcal N(0,\kappa),
\end{equation}
with exponential covariance
\begin{equation}
    \kappa(\xi,\xi')
    =\exp\!\left(-\frac{\|\xi-\xi'\|_2}{0.1}\right).
\end{equation}
Thus, $G$ has zero mean, unit marginal variance, and correlation
length $l=0.1$. In our notation, the free variable is the log-permeability
$a(\xi)=\log K(\xi)=G(\xi)$. The random field is represented by the
leading 64 terms of its Karhunen--Lo\`eve expansion,
\begin{equation}
    G(\xi)=\sum_{i=1}^{64}
    \sqrt{\lambda_i}\,z_i\phi_i(\xi),
    \qquad
    z_i\overset{\mathrm{iid}}{\sim}\mathcal N(0,1),
\end{equation}
where the eigenpairs $(\lambda_i,\phi_i)$ are ordered by decreasing
eigenvalue.

The corresponding pressure fields are computed on a $64\times64$
grid using second-order central finite differences. The discrete Darcy
equations, homogeneous no-flux boundary conditions, and zero-mean
pressure constraint are assembled into an overdetermined linear system,
which is solved using \texttt{scipy.linalg.lstsq}. The released dataset
contains 10,000 training pairs and 1,000 validation pairs.

\paragraph{Coefficient--solution distribution.}
The generated state is $x=(p,a)$ on $\Omega=[0,1]^2$, discretized on a
$64\times64$ grid, with permeability $K=e^a>0$. Pressure satisfies
\begin{subequations}
\label{eq:app_darcy_system}
\begin{align}
    -\nabla\!\cdot(K\nabla p) &= f
    && \text{in }\Omega,
    \label{eq:app_darcy_pde}\\
    \nabla p\cdot n &=0
    && \text{on }\partial\Omega,
    \label{eq:app_darcy_bc}\\
    \int_\Omega p\,\mathrm dx &=0.
    &&
    \label{eq:app_darcy_gauge}
\end{align}
\end{subequations}
The forcing is fixed for every sample:
\begin{equation}
    f(x,y)=
    \begin{cases}
        10,  & (x,y)\in[0,0.125]^2,\\
        -10, & (x,y)\in[0.875,1]^2,\\
        0,   & \text{otherwise}.
    \end{cases}
    \label{eq:app_darcy_forcing}
\end{equation}
Thus, the forcing, homogeneous Neumann boundary condition, and zero-mean gauge
are fixed properties of the benchmark rather than learned or sampled
quantities. All stochastic variation is carried by $a=\log K$. The completion map
exponentiates $a$ and solves Equations~\ref{eq:app_darcy_pde}--
\ref{eq:app_darcy_gauge} for $p$. The boundary condition imposes zero normal
pressure gradient, while the gauge removes the additive null space of the
all-Neumann elliptic system.

\paragraph{Data and initial prior.}
We use $10{,}000$ training coefficient--solution pairs and $1{,}000$ disjoint
reference pairs. Formal metrics are computed from $1{,}024$ generated samples.
The physical prior is obtained by drawing a Gaussian field $a_0$, setting
$K_0=e^{a_0}$, and solving the same discretized Darcy system once for $p_0$.
The $1{,}024$ formal-evaluation priors are stored only to keep checkpoint and
method comparisons deterministic. Sampling begins from a prepared prior; the
subsequent learned updates invoke no PDE solver.

\paragraph{Training path sampling.}
Training examples are traversed through seeded shuffled permutations of all
$10{,}000$ targets, without replacement within each data epoch. Each visited
target is paired with a newly drawn independent Gaussian $a_0$, from which the
two finite Heat states required by the sampled transition are physically completed on demand. BASE therefore sees the full target set repeatedly together with fresh source realizations.

\paragraph{Validity and metrics.}
Darcy RE is computed with the released strong-form residual under the same interior, Neumann-boundary, and gauge conventions. Valid is the fraction of
finite samples whose permeability is strictly positive throughout the domain.
Marginal WD and JS are reported separately for $p$, $K$, and $\log K$; the
log-space metrics are computed only from valid samples. These marginal scores
do not measure whether each pressure field is paired with the correct
permeability realization, which is why they are reported together with RE.

\section{Implementation and Reproducibility Details}
\label{app:implementation}

\subsection{Finite-transition grids}
\label{app:nonuniform}

For a deployment budget \(N\), PAFM is trained directly on the finite
transitions executed by the sampler. Given a grid
\begin{equation}
    0=t_0<t_1<\cdots<t_N=1,
    \qquad
    h_k=t_{k+1}-t_k,
\end{equation}
the supervision target at step \(k\) is
\begin{equation}
    \Delta^\star_k=s_{t_{k+1}}-s_{t_k}.
\end{equation}
The weight $w_k=h_k^{-2}$ in Eq.~\ref{eq:base_objective} normalizes the
squared transition error by the squared interval length; on a uniform grid,
it reduces to the constant $N^2$. No corresponding scaling is applied to
the deployed state update.
For a given budget, exactly the same node set \(\{t_k\}_{k=0}^{N}\) is used
for teacher construction, BASE training, TRD-cache construction, and inference.

\paragraph{Candidate \(N=20\) schedule family.}
We define a common family of candidate non-uniform schedules at the largest
evaluated deployment budget, (N=20). For the first sixteen transitions,
\begin{equation}
    h_k
    =
    a+(b-a)\frac{k}{15},
    \qquad
    k=0,\ldots,15,
    \label{eq:app_nonuniform_steps}
\end{equation}
while the final four intervals are fixed to \(0.05\). Since
\((a+b)/2=0.05\), the first sixteen intervals sum to \(0.8\), and every schedule therefore terminates exactly at \(t_{20}=1\).
Table~\ref{tab:nonuniform_exact} lists the candidate family. The notation
``3--7'', for example, denotes a linear increase from \(0.03\) to \(0.07\) over the first sixteen transitions. Keeping the last four intervals at \(0.05\) avoids excessively coarse discretization close to the data endpoint,
where the heat bridge restores finer spatial structure.

\begin{table}[!t]
\centering
\caption{Candidate \(N=20\) schedule family. The final four step sizes are
fixed to \(0.05\) in every configuration.}
\label{tab:nonuniform_exact}
\small
\setlength{\tabcolsep}{5pt}
\renewcommand{\arraystretch}{1.08}
\begin{tabular}{lccc}
\toprule
Schedule & \((a,b)\), first 16 steps & \(h_{16:19}\) & Total \\
\midrule
Uniform 5--5    & \((0.05,0.05)\) & \(0.05\) & \(1.00\) \\
Mild 4--6       & \((0.04,0.06)\) & \(0.05\) & \(1.00\) \\
Strong 3--7     & \((0.03,0.07)\) & \(0.05\) & \(1.00\) \\
Aggressive 2--8 & \((0.02,0.08)\) & \(0.05\) & \(1.00\) \\
\bottomrule
\end{tabular}
\end{table}

For reference, the (N=20) Strong 3--7 grid is
\begin{equation}
\begin{aligned}
\mathcal T_{20}=\{&
0,\ 0.030000,\ 0.062667,\ 0.098000,\ 0.136000,\\
&0.176667,\ 0.220000,\ 0.266000,\ 0.314667,\ 0.366000,\\
&0.420000,\ 0.476667,\ 0.536000,\ 0.598000,\ 0.662667,\\
&0.730000,\ 0.800000,\ 0.850000,\ 0.900000,\ 0.950000,\ 1
\}.
\end{aligned}
\label{eq:strong20_nodes}
\end{equation}

\paragraph{Nested grids for smaller budgets.}
The lower-budget grids are obtained by nested subsampling of
\(\mathcal T_{20}\), rather than by independently redefining a new schedule.
Specifically, \(N=10\) retains every second node of the \(N=20\) grid,
\(N=5\) retains every fourth node, and \(N=1\) reduces to the two endpoints.
This gives
\begin{align}
\mathcal T_{1}
={}&
\{0,1\},\\
\mathcal T_{5}
={}&
\{0,\ 0.136000,\ 0.314667,\ 0.536000,\ 0.800000,\ 1\},\\
\mathcal T_{10}
={}&
\{0,\ 0.062667,\ 0.136000,\ 0.220000,\ 0.314667,\nonumber\\
&\quad
0.420000,\ 0.536000,\ 0.662667,\ 0.800000,\ 0.900000,\ 1\}.
\end{align}
The same construction is applied to the other candidate (N=20) schedules when forming their lower-budget candidates. This preserves exact endpoints and nested node locations across deployment budgets while retaining the relative early/late density pattern of the parent schedule.

\paragraph{Task- and budget-specific selection.}
The schedules above define a common candidate family; the final grid is not selected on one benchmark and then transferred to the others.
Instead, for each task and deployment budget, we perform the same training-side pilot selection over the corresponding candidate grids and retain the selected schedule for that configuration. Appendix~\ref{app:kol_schedule_pilot} reports the Kolmogorov Flow pilot in detail as a representative example of this
selection procedure; analogous selection is performed independently for Dynamic Stall and Darcy Flow. No formal test conditions are used for grid selection. Table~\ref{tab:selected_grids} summarizes the grids used in the reported experiments. 

\begin{table}[!t]
\centering
\caption{Finite-transition grid used for each task and deployment budget.}
\label{tab:selected_grids}
\small
\setlength{\tabcolsep}{5pt}
\renewcommand{\arraystretch}{1.08}
\begin{tabular}{lcccc}
\toprule
Task & \(N=1\) & \(N=5\) & \(N=10\) & \(N=20\) \\
\midrule
Kolmogorov Flow
& Endpoints & -- & -- & Strong 3--7 \\
Dynamic Stall
& Endpoints
& Uniform
& Uniform
& Uniform \\
Darcy Flow
& Endpoints
& Strong 3--7
& Strong 3--7
& Strong 3--7 \\
\bottomrule
\end{tabular}
\end{table}

Because the grid determines both the teacher states and the finite increments being regressed, it is part of the training specification rather than an inference-time sampler choice. Separate deployment-aligned models are therefore
trained for \(N\in\{1,5,10,20\}\).

\subsection{BASE architectures and optimization}
\label{app:base_architecture}

All BASE models use a DiT backbone with $4\times4$ patchification, fixed
two-dimensional sine--cosine positional embeddings, adaLN-Zero conditioning,
GELU MLPs with expansion ratio four, and a zero-initialized output layer. The
architectures differ across tasks because the spatial resolution, conditioning
dimension, and required coupling range are different. Table~\ref{tab:base_architecture}
reports the selected $N=20$ configurations. ``Stored'' includes the fixed
positional tensor, whereas ``optimized'' counts parameters with
\texttt{requires\_grad=True}.

\begin{table}[!t]
\centering
\caption{BASE architectures for the selected $N=20$ configurations.}
\label{tab:base_architecture}
\small
\setlength{\tabcolsep}{7pt}
\renewcommand{\arraystretch}{1.16}

\begin{tabular}{@{}p{0.31\linewidth}p{0.63\linewidth}@{}}
\toprule

\multicolumn{2}{l}{\textbf{Kolmogorov Flow}} \\
\midrule
Input / output
& $2/2$ channels at $128^2$ resolution \\

Patch size / tokens
& $4 / 1024$ \\

Transformer width
& $256$ \\

Depth / heads
& $8 / 8$ \\

Attention
& linear \\

Condition injection
& learned MLP embedding of $\mathrm{Re}$ together with time \\

Parameters
& $10{,}076{,}192$ stored; $9{,}814{,}048$ optimized \\

\midrule
\multicolumn{2}{l}{\textbf{Dynamic Stall}} \\
\midrule
Input / output
& $6/6$ channels at $128^2$ resolution \\

Patch size / tokens
& $4 / 1024$ \\

Transformer width
& $128$ \\

Depth / heads
& $4 / 4$ \\

Attention
& linear \\

Condition injection
& repeated four-dimensional operating condition together with time \\

Parameters
& $1{,}425{,}632$ stored; $1{,}294{,}560$ optimized \\

\midrule
\multicolumn{2}{l}{\textbf{Darcy Flow}} \\
\midrule
Input / output
& $2/2$ channels at $64^2$ resolution \\

Patch size / tokens
& $4 / 256$ \\

Transformer width
& $256$ \\

Depth / heads
& $8 / 8$ \\

Attention
& full \\

Condition injection
& time only \\

Parameters
& $9{,}813{,}280$ stored; $9{,}747{,}744$ optimized \\

\bottomrule
\end{tabular}
\end{table}

\begin{table*}[!t]
\centering
\caption{BASE optimization and heat path for the $N=20$ models.}
\label{tab:base_training}
\small
\setlength{\tabcolsep}{4.0pt}
\renewcommand{\arraystretch}{1.10}
\resizebox{\textwidth}{!}{%
\begin{tabular}{@{}lccccccl@{}}
\toprule
Task & Batch & Optimizer & LR & Weight decay & EMA & Seed & Heat convention \\
\midrule
Kolmogorov Flow & 64 & AdamW & $10^{-4}$ & 0 & 0.999 & 15 
& periodic spectral, $\kappa=0.01$ \\
Dynamic Stall & 64 & AdamW & $10^{-4}$ & 0 & 0.999 & 15 
& normalized periodic–reflect, $\kappa=1$\\
Darcy Flow & 64 & AdamW & $3\!\times\!10^{-5}$ & 0 & 0.999 & 15 &
normalized reflect–reflect, $\kappa=1$\\
\bottomrule
\end{tabular}}
\vspace{2pt}
\begin{minipage}{0.98\textwidth}
\footnotesize
\textit{Note.}
Kolmogorov Flow uses the periodic spectral heat operator on both spatial
directions. For Dynamic Stall, the normalized spectral heat operator uses a
periodic boundary condition along the first spatial axis
($H$, axis $-2$) and a reflective boundary condition along the second
($W$, axis $-1$). Darcy Flow uses reflective boundary conditions along both
spatial axes. The normalization affects only the heat-path construction and
does not alter the physical variables used for evaluation.
\end{minipage}
\end{table*}

Full attention is used for Darcy deliberately. In Kolmogorov Flow and Dynamic
Stall, the teacher constraints are diagonal in the Fourier basis or pointwise
once geometry is supplied, so linear attention provides an efficient global
token mixer. In Darcy Flow, a local change in $K=e^a$ changes the elliptic
operator and may alter pressure throughout the domain. Full attention in BASE
and a domain-scale bottleneck in TRD provide a stronger receptive field for
this coefficient-dependent nonlocal response. The task-specific BASE optimization settings and heat-path conventions are summarized in Table~\ref{tab:base_training}.

\subsection{TRD heads, targets, and optimization}
\label{app:trd_details}

Every TRD head predicts a direct correction in normalized state coordinates.
If $b_k=f_{\theta}(s_k,t_k,c)=\hat s_{k+1}-s_k$ denotes the
BASE increment, the deployed update is
\begin{equation}
    s_{k+1}=s_k+b_k+g_{\phi}(s_k,b_k,t_k,c).
    \label{eq:app_direct_trd}
\end{equation}
Any interval normalization used internally by BASE is
undone before $b_k$ is formed, so both terms added in
Eq.~\ref{eq:app_direct_trd} are state increments in the same coordinates.
The task-specific TRD architectures, inputs, corrected variables,
and parameter counts are summarized in Table~\ref{tab:trd_architecture}.

\begin{table}[!t]
\centering
\caption{Task-specific TRD implementations. TRD/BASE percentages compare the TRD parameter count with the full BASE parameter counts in Table~\ref{tab:base_architecture}.}
\label{tab:trd_architecture}
\small
\setlength{\tabcolsep}{7pt}
\renewcommand{\arraystretch}{1.16}

\begin{tabular}{@{}p{0.25\linewidth}p{0.7\linewidth}@{}}
\toprule

\multicolumn{2}{l}{\textbf{Kolmogorov Flow}} \\
\midrule
Architecture
& complex $2\times2$ Fourier multiplier applied independently to each of the $128\times65$ nonredundant Fourier modes \\

Head input
& FFT of the normalized provisional endpoint
$\hat s_{k+1}=s_k+b_k$;
mode-wise learned complex $2\times2$ multiplier \\

Corrected field(s)
& $(u_x,u_y)$ increments \\

Parameters
& $66{,}560$ \\

TRD / BASE
& $0.661\%$ \\

\midrule
\multicolumn{2}{l}{\textbf{Dynamic Stall}} \\
\midrule
Architecture
& deterministic pointwise feature construction followed by two independent $1\times1$ branches,
each $4\!\to\!32\!\to\!32\!\to\!1$, with SiLU activations and
zero-initialized output layers \\

Head input
& External inputs: normalized state $s_k$ (6), BASE increment $b_k$ (6), and geometry tangent $(t_x,t_y)$ (2). From $r := s_k + b_k = \hat s_{k+1}$,
the pressure branch uses
$(r_p,r_T,r_\rho,r_T r_\rho)$,
and the wall-shear branch uses
$(r_{\tau_w},r_T,q,r_T q)$. \\

Corrected field(s)
& $p$ and $\tau_w$ increments \\

Parameters
& $2{,}498$ \\

TRD / BASE
& $0.175\%$ \\

\midrule
\multicolumn{2}{l}{\textbf{Darcy Flow}} \\
\midrule
Architecture
& compact coordinate-aware U-Net with a $7\!\to\!16$ five-by-five stem,
channel widths $16/24/32/48/56$, four downsampling stages to a $4\times4$
global bottleneck, skip connections, and a symmetric bilinear upsampling path
 \\

Head input
& current normalized state $s_k$ (2), BASE increment $b_k$ (2), time $t_k$ (1), and fixed spatial coordinates (2) \\

Corrected field(s)
& $p$ increment \\

Parameters
& 496,633\\

TRD / BASE
& $5.061\%$ \\

\bottomrule
\end{tabular}
\end{table}

All TRD output layers are zero initialized, so BASE+TRD is initially identical
to the frozen BASE. The Kolmogorov head is global and periodic but linear,
matching the structure of Leray closure. The Dynamic Stall head is pointwise because Equations~\ref{eq:app_dynamic_ideal}--\ref{eq:app_dynamic_wall} are
local once geometry and the four generating fields are known. Darcy instead requires a larger spatial receptive field,
since the pressure correction depends nonlocally on the permeability over the
entire domain. To limit both training and inference overhead, we nevertheless
use a relatively compact TRD head that preserves this domain-scale coupling
while providing sufficient recovery accuracy. 

\begin{table}[htbp]
\centering
\caption{TRD cache construction, optimization, and selection for the selected
$N=20$ configurations. The BASE backbone is frozen throughout TRD training.}
\label{tab:trd_training}
\small
\setlength{\tabcolsep}{7pt}
\renewcommand{\arraystretch}{1.16}

\begin{tabular}{@{}p{0.31\linewidth}p{0.6\linewidth}@{}}
\toprule

\multicolumn{2}{l}{\textbf{Kolmogorov Flow}} \\
\midrule
Prefix distribution
& R0: BASE rollout; R1: BASE + R0 rollout \\

Cache
& $10{,}240$ transitions \\

Batch size
& $32$ \\

Training schedule
& $200$ epochs (R0) $+$ $100$ epochs (R1) \\

Learning rate
& $2\times10^{-4}$ (R0), $1\times10^{-4}$ (R1) \\

EMA
& $0.995$ \\

\midrule
\multicolumn{2}{l}{\textbf{Dynamic Stall}} \\
\midrule
Prefix distribution
& R0: BASE rollout; R1: BASE + R0 rollout \\

Cache
& $4{,}096$ transitions per round, with $3{,}584/512$ fit/holdout split \\

Batch size
& $8$ with four-step gradient accumulation
(effective batch size $32$) \\

Training schedule
& $20$ epochs (R0) $+$ $40$ epochs (R1) \\

Learning rate
& $3\times10^{-3}$ (R0), $1\times10^{-4}$ (R1) \\

EMA
& $0.990$ \\

\midrule
\multicolumn{2}{l}{\textbf{Darcy Flow}} \\
\midrule
Prefix distribution
& balanced mixture of exact-teacher and deployed-rollout states \\

Cache
& $4{,}096/512$ train/validation transitions;
$8{,}192/1{,}024$ exact solves\\

Batch size
& $64$ \\

Training schedule
& selection up to $10{,}000$ epochs \\

Learning rate
& $2\times10^{-4}$ \\

EMA
& $0.995$ \\

\bottomrule
\end{tabular}
\end{table}

\paragraph{TRD state distributions.}
The recovery-state distribution is task-specific. A teacher-current entry starts from an exactly constructed state at node $t_k$. This source is used only for Darcy Flow, where the pressure corresponding to the current
permeability field is obtained from the exact offline solver. A
rollout-current entry instead starts from the deployment prior and executes a frozen sampler prefix to obtain the normalized current state $s_k$.
Kolmogorov Flow and Dynamic Stall use rollout-current entries only. Their R0 prefixes use BASE alone, whereas R1 prefixes use BASE together with the selected frozen R0 head. Darcy Flow uses a balanced mixture of teacher-current and frozen-BASE rollout-current entries and does not employ the two-round R0/R1 procedure.

For every cache entry, regardless of its current-state source, the frozen BASE first produces a provisional next state. A task-specific offline physical
closure is then applied to this provisional state to obtain its
physically closed counterpart, and their difference defines the recovery target. For Dynamic Stall and Darcy Flow, the free components proposed by BASE are held fixed and only the coupled components are reconstructed. Prefix rollout, BASE evaluation, and target construction are all performed without gradient tracking. No future teacher node, test realization, physical residual, or closure target is provided as input to the deployed recovery head. The corresponding TRD cache construction and optimization settings are summarized in Table~\ref{tab:trd_training}.

\paragraph{Which channels TRD corrects.}
Dynamic Stall TRD changes $p$ and $\tau_w$, but not
$(g_x,g_y,T,\rho)$; Darcy TRD changes $p$, but not $a=\log K$. Kolmogorov Flow
is the linear-subspace case: both velocity channels are corrected jointly
because they encode the same divergence-free constraint. After the initial
prior has been prepared, each online update consists of one BASE call and one TRD call, with no call to the exact physical closure or any numerical optimization.

\section{Solver-free generation from physics-free Gaussian initialization}
\label{app:prior_ablation}
The main experiments use a physically completed prior as the starting state of the learned transport. The main results show that this physical consistency is not required at initialization. Here we keep the trained BASE and TRD checkpoints fixed, change only the initial state, and report the resulting metrics.

This setting is practically important because it separates the physics used to teach the transport from the information required to execute it.
At deployment, a new sample can be generated from independent Gaussian noise without first constructing a PDE-consistent state or supplying a sample-specific physical solution. The resulting pipeline therefore behaves like a conventional black-box generator: once training is complete, generation requires only random sampling and forward evaluations of the learned BASE and
TRD maps. The governing relations remain encoded in the learned transport through the physically aligned teacher states used during training, rather than being re-evaluated for each new sample.

The Gaussian variables need not coincide with the final physical channels. The initial state uses each task's generating-coordinate convention; where needed, a fixed coordinate lift places those variables in the normalized network state before the learned transitions begin. The experiment therefore tests whether the initially coupled fields must already satisfy the selected relations, rather than whether generating coordinates can be dispensed with.

The results below therefore isolate a deployment property rather than a new training configuration. They show how much of the physically aligned source construction remains necessary after the transport has already been learned.

\paragraph{Kolmogorov Flow.}
Kolmogorov Flow is a special case because its generating coordinates
are an unconstrained two-channel velocity field in normalized coordinates
and incompressibility is enforced by the linear Leray projector.
The formal network prior is \(s_0=P_{\mathrm L}\xi\), with
\(\xi\sim\mathcal N(0,I)\).
Table~\ref{tab:kolmogorov_deployment_init} compares this prior
with the unprojected iid source \(s_0=\xi\).
Removing the projection causes only a small degradation in the
reported metrics; all generated fields remain finite.
This shows that the frozen learned maps remain robust even when
the source itself is not made divergence-free.

\begin{table}[htbp]
\centering
\caption{
Kolmogorov Flow results under Gaussian deployment initialization using the same trained BASE and TRD checkpoint.
}
\label{tab:kolmogorov_deployment_init}
\footnotesize
\setlength{\tabcolsep}{3.2pt}
\renewcommand{\arraystretch}{1.02}
\begin{tabular}{lrrrrrr}
\toprule
Initialization
& RE $\cdot10^{1}$
& WD $\cdot10^{1}$
& JS $\cdot10^{2}$
& MMSE $\cdot10^{4}$
& SMSE $\cdot10^{4}$
& Valid \\
\midrule
Unprojected iid, \(s_0=\xi\)
& 0.2440
& 1.0689
& 6.6953
& 2.461
& 2.317
& 1.000
\\
Projected iid, \(s_0=P_{\mathrm L}\xi\) (formal)
& \textbf{0.1741}
& \textbf{1.0642}
& \textbf{6.6876}
& \textbf{2.407}
& \textbf{2.170}
& 1.000
\\
\bottomrule
\end{tabular}

\vspace{1pt}
\begin{minipage}{0.98\linewidth}
\scriptsize
\textit{Note.}
The Kolmogorov free variables contain both unconstrained velocity channels.
The formal network prior is exactly \(s_0=P_{\mathrm L}\xi\), where \(\xi\) is normalized iid Gaussian noise. Valid here records finite generated fields; it does not assert exact incompressibility. The alternative is the unprojected source \(s_0=\xi\).
\end{minipage}
\end{table}

\paragraph{Dynamic Stall.}
Dynamic Stall shows that the initial coupled channels need not already satisfy
the two constitutive relations, while the placement of randomness matters.
As shown in Table~\ref{tab:dynamic_prior_ablation}, replacing the formal
completed prior by iid Gaussian samples in its four free coordinates,
with the normalized \(p\) and \(\tau_w\) channels initialized to zero, leaves
the final physical residual essentially unchanged. Its Ideal, Wall, and Total
residuals are even marginally lower than those of the formal prior, while
WD, JS, MMSE, and SMSE remain close to the formal setting.

By contrast, lifting iid Gaussian noise into all six channels still allows the
same frozen BASE+TRD model to recover nearly identical physical residuals, but
substantially worsens WD, JS, and MMSE. Thus, physical feasibility of the
initial complete state is not itself required at deployment. What matters is that stochasticity is introduced through the free variables from which the physically completed training states are constructed.

\begin{table*}[htbp]
\centering
\caption{
Dynamic Stall results under alternative deployment initializations using the same trained BASE and TRD checkpoint.
}
\label{tab:dynamic_prior_ablation}
\small
\setlength{\tabcolsep}{4.2pt}
\renewcommand{\arraystretch}{1.06}
\begin{tabular}{lrrrrrrr}
\toprule
Initialization
& RE $\cdot 10^{6}$
& WD $\cdot 10^{4}$
& JS $\cdot 10^{4}$
& MMSE $\cdot 10^{5}$
& SMSE $\cdot 10^{5}$ \\
\midrule
Lifted six-channel iid
& 0.007617
& 16.1753
& 9.9993
& 5.7793
& \textbf{1.3167}
\\

Lifted four-channel iid, \(s_{0,p}=s_{0,\tau_w}=0\)
& \textbf{0.007402}
& 5.7990
& 4.3636
& 1.5894
& 1.6094
\\

Physically completed prior
& 0.007462
& \textbf{5.5943}
& \textbf{3.8970}
& \textbf{1.4428}
& 1.4513
\\
\bottomrule
\end{tabular}
\end{table*}

\paragraph{Darcy Flow.}
Darcy Flow provides the strongest practical consequence because initialization without physical completion removes the only numerical PDE solve otherwise required before the learned rollout. Sampling \(a=\log K\) directly from its Gaussian reference and setting the normalized pressure channel to zero preserves full validity and a low final residual, while increasing the permeability-distribution error relative to the completed physical prior. Randomizing both \(p\) and \(\log K\) further improves the pressure-side metrics and slightly lowers RE, but leads to a larger degradation of the \(K\) marginal. These results again show that the frozen learned maps are highly tolerant to inaccurate dependent-variable initialization, whereas the placement of stochasticity has a stronger effect on the final generative distribution.

\begin{table}[htbp]
\centering
\caption{
Darcy Flow results under alternative deployment initializations using the same
trained BASE and TRD checkpoint.
}
\label{tab:darcy_prior_ablation}
\small
\setlength{\tabcolsep}{4.2pt}
\renewcommand{\arraystretch}{1.06}
\begin{tabular}{lrrrrrr}
\toprule
Initialization
& RE
& $\mathrm{WD}_{p}$
& $\mathrm{WD}_{K}$
& $\mathrm{JS}_{p}$
& $\mathrm{JS}_{K}$
& Valid \\
\midrule
\(p,\log K\) iid Gaussian
& \textbf{0.0339}
& \textbf{0.001698}
& 0.300047
& \textbf{0.000459}
& 0.018474
& 1.0000
\\
\(\log K\) iid Gaussian, \(p=0\)
& 0.0354
& 0.002504
& 0.201088
& 0.000605
& 0.011372
& 1.0000
\\
Physically completed prior
& 0.0399
& 0.002474
& \textbf{0.131098}
& 0.000555
& \textbf{0.004213}
& 1.0000
\\
\bottomrule
\end{tabular}
\end{table}

Across the three benchmarks, the same deployment behavior emerges. Physical completion is important for constructing the training transport, but the initial state need not be physically completed once this structure has been learned by the finite maps. PAFM can therefore start from simple Gaussian randomness and generate complete physical fields without solving the governing relations during deployment. However, the Dynamic Stall and Darcy results also show that the Gaussian source should still be introduced through the free variables used during training; arbitrary full-field initialization can degrade distributional fidelity. PAFM therefore separates the physical information needed to learn the transport from the physical computation needed to execute it.

\section{Terminal Completion and Recovery Placement}
\label{app:terminal_completion}

\subsection{Free-Variable Generation with Terminal Completion}
\label{app:free_variable_tc}
PAFM generates complete coupled fields through learned BASE
and TRD transitions. We first compare it with a separate
terminal-completion (TC) pipeline that generates only the free
variables and reconstructs the remaining physical quantities
once after sampling. In the notation of
\S\ref{sec:method},
\begin{equation}
    \hat z\sim q_\theta(z\mid c),
    \qquad
    \hat x=D_c(\hat z).
\end{equation}
This comparison evaluates the choice of generated variables
and the resulting deployment requirements.

TC enforces the selected physical relations to the accuracy of the final physical completion. It also reduces the learning problem to the variables that carry the stochastic degrees of freedom. However, the physical model remains part of deployment. Generating a sample requires not only the learned generator, but also the physical information and computation needed to recover the coupled variables.

This distinction is minor when physical completion is inexpensive. For Kolmogorov Flow, for example, the final velocity field can be recovered through a spectral divergence-free construction at very small additional cost. TC can
therefore enforce incompressibility almost exactly while retaining a practical sampling speed. However, this advantage depends on the completion operator remaining available during inference.

Dynamic Stall provides a complementary test under nonlinear
physical constraints. Its four generating fields determine
pressure and wall shear through known pointwise relations,
making analytical terminal completion straightforward.
This allows us to examine whether learning physically aligned
full-state transitions preserves distributional fidelity
compared with free-variable generation followed by exact
completion.

The difference becomes more important for globally coupled systems. In Darcy Flow, generating permeability alone is insufficient to produce the complete state: each new permeability realization requires solving
\begin{equation}
    -\nabla\cdot(\hat K\nabla \hat p)=f
\end{equation}
to obtain the corresponding pressure field. TC therefore introduces one new coefficient-dependent PDE solve for every generated sample. In contrast, PAFM
uses these solves only to construct training states and offline recovery targets, and generates both permeability and pressure directly with the learned BASE and TRD maps.
Table~\ref{tab:terminal_completion} summarizes the two deployment modes.

\begin{table}[t]
\centering
\caption{
Comparison of complete-field generation (PAFM) and free-variable generation with terminal completion (TC).
TC models only the free coordinates and applies $D_c$ once after sampling.
}
\label{tab:terminal_completion}
\small
\begin{tabular}{llcccc}
\toprule
Task & Method & RE & WD & JS & IT [ms] \\
\midrule
Kolmogorov
& PAFM
& $1.74{\times}10^{-2}$
& $1.06{\times}10^{-1}$
& $6.69{\times}10^{-2}$
& 22.32 \\
& TC
& $1.95{\times}10^{-10}$
& $5.12{\times}10^{-2}$
& $2.27{\times}10^{-2}$
& 23.80 \\
\midrule
{Dynamic Stall}
& {PAFM}
& {$7.5\times10^{-9}$}
& {$5.5943\times10^{-4}$}
& {$3.8970\times10^{-4}$}
& {6.25} \\
& {TC}
& {$1.1392\times10^{-15}$}
& {$7.0170\times10^{-4}$}
& {$5.4126\times10^{-4}$}
& {6.30} \\
\midrule
Darcy
& PAFM
& 0.0399
& 0.1311
& 0.0042
& 5.60 \\
& TC
& 0.0012
& 0.0805
& 0.0086
& 19.60 \\
\bottomrule
\end{tabular}

\vspace{5pt}

\footnotesize
\textbf{Additional Dynamic Stall metrics}

\smallskip
\begin{tabular}{lcccc}
\toprule
Method & MMSE $\cdot 10^5$ & SMSE $\cdot 10^5$
& VR & Coverage \\
\midrule
PAFM & 1.4428 & 1.4513 & 0.6716 & 83.92\% \\
TC   & 1.8975 & 1.8987 & 0.6076 & 78.20\% \\
\bottomrule
\end{tabular}

\par\smallskip
\begin{minipage}{0.98\linewidth}
\scriptsize
For Darcy Flow, WD and JS are computed on the free permeability variable $K$ only.
\end{minipage}
\end{table}



\textbf{Kolmogorov Flow.}
The generating coordinates already contain both velocity
channels, making terminal Leray projection a natural and
efficient choice. This benchmark therefore primarily tests
whether PAFM can handle a projection-based constraint
within the same framework.
While TC achieves lower residual and distributional errors,
PAFM retains competitive distributional fidelity, with
WD and JS slightly better than the unconstrained FM-OT
baseline in Table~\ref{tab:kolmogorov_results}.
The learned recovery also changes BASE's distributional
metrics only marginally, as shown in
Appendix~\ref{app:kolmogorov_results}.
These results show that the unified physics-aligned
formulation preserves the learned distribution well
under linear constraints.

\textbf{Dynamic Stall.}
Under nonlinear physical coupling, PAFM achieves $20.3\%$ lower WD and $28.0\%$ lower JS than TC,
together with $24.0\%$ lower MMSE and $23.6\%$ lower SMSE.
PAFM also improves VR from 0.6076 to 0.6716 and coverage from $78.20\%$ to $83.92\%$.
Although TC enforces the selected constraints to near machine precision, PAFM maintains a low residual
while achieving better distributional fidelity and conditional diversity.
These results show that physics-aligned complete-field generation can achieve better distributional fidelity
than free-variable generation followed by exact terminal completion, while retaining low physical residuals.

\textbf{Darcy Flow.}
TC reduces the residual to 0.0012 and achieves lower permeability WD, while PAFM retains lower permeability JS.
However, TC requires a coefficient-dependent elliptic solve for every generated sample, increasing
the reported inference time from 5.60 to
19.60 ms/sample.
PAFM instead learns the coupled pressure--permeability generation process and requires no physical solver
during its learned rollout.
The completed-prior construction cost is reported separately in Appendix~\ref{app:prior_cost}, and
solver-free Gaussian initialization is evaluated in Appendix~\ref{app:prior_ablation}.

Overall, terminal completion provides accurate physical
enforcement when the required operators are available,
while PAFM learns to generate complete coupled fields
without online physical completion.
The results demonstrate the different accuracy and
deployment trade-offs of these two generation strategies.
We next isolate the effect of recovery placement while
holding the complete-field generator fixed.



\subsection{Recovery Placement with a Shared BASE}\label{app:recovery_placement}
We now fix the same full-state BASE model and examine
whether physical recovery is applied after each transition
or only at the final output.
Unlike the preceding comparison, all variants generate
complete physical fields using the same frozen backbone.
All Dynamic Stall variants use the same frozen $N=20$ BASE,
physical prior, normalization, and test data, with 16 conditions
and 128 generated samples per condition.
Each variant performs 20 BASE evaluations ($N=20$).
PAFM applies TRD after every transition, while terminal-only
recovery is applied once after the final BASE transition.
The learned terminal head uses the same 2,498-parameter
architecture as TRD. Exact terminal completion recomputes
pressure and wall shear from the generated free quantities.

\begin{table}[t]
\centering
\caption{Dynamic Stall recovery-placement comparison with a shared
frozen BASE at $N=20$. Total RE is unscaled. WD and JS are
multiplied by $10^4$, and MMSE and SMSE by $10^5$.
All errors are lower-is-better.}
\label{tab:dynamic_recovery_placement}
\small
\setlength{\tabcolsep}{3pt}
\renewcommand{\arraystretch}{1.08}
\begin{tabular*}{\textwidth}{@{\extracolsep{\fill}}lrrrrrr@{}}
\toprule
Method & Total RE & WD & JS & MMSE & SMSE & IT [ms] \\
\midrule
BASE
& $8.0776\times10^{-6}$
& 5.6425 & 4.3254 & 1.4407 & 1.4569 & 4.9253 \\
PAFM
& $7.4617\times10^{-9}$
& 5.5943 & 3.8970 & 1.4428 & 1.4513 & 5.4005 \\
BASE + exact TC
& $8.3460\times10^{-16}$
& 5.6527 & 4.1914 & 1.4384 & 1.4548 & 4.9619 \\
PAFM + exact TC
& $8.3537\times10^{-16}$
& 5.5963 & 3.8993 & 1.4426 & 1.4514 & 5.4345 \\
BASE + learned TC
& $7.9336\times10^{-9}$
& 5.6546 & 4.1916 & 1.4384 & 1.4548 & 4.9480 \\
\bottomrule
\end{tabular*}

\par\smallskip
\begin{minipage}{\textwidth}
\footnotesize
Here, TC denotes a terminal operation on the shared full-state
BASE output. 
Times are measured under the same protocol within this controlled
experiment, with batch size 16, and are reported in ms/sample.
The main benchmark timings remain those in
Table~\ref{tab:dynamic_nfe}.
\end{minipage}
\end{table}

The learned terminal head reaches a residual comparable to PAFM
($7.9336\times10^{-9}$ versus $7.4617\times10^{-9}$).
PAFM has $1.1\%$ lower WD and $7.0\%$ lower JS at an additional
cost of approximately 0.45 ms/sample.
Applying the same exact terminal completion to BASE and PAFM
outputs brings both residuals to approximately
$8.35\times10^{-16}$, while PAFM retains $1.0\%$ lower WD
and $7.0\%$ lower JS.
Thus, equalizing terminal physical consistency does not
produce the same generated distribution.
Since exact completion leaves the free quantities unchanged,
this comparison supports the role of intermediate recovery
in influencing subsequent full-state transitions.
MMSE remains slightly lower for terminal-only recovery,
while PAFM has slightly lower SMSE.
These results isolate the effect of intermediate recovery:
even with identical terminal physical enforcement,
recovering the coupled fields during generation changes
the subsequent transitions and improves the final
distributional metrics.


\section{Supplementary Kolmogorov Flow Results}
\label{app:kolmogorov_results}

\subsection{Qualitative samples and recovery behavior}
\label{app:kolmogorov_qualitative}

\begin{figure*}[t]
\centering
\includegraphics[width=\textwidth]{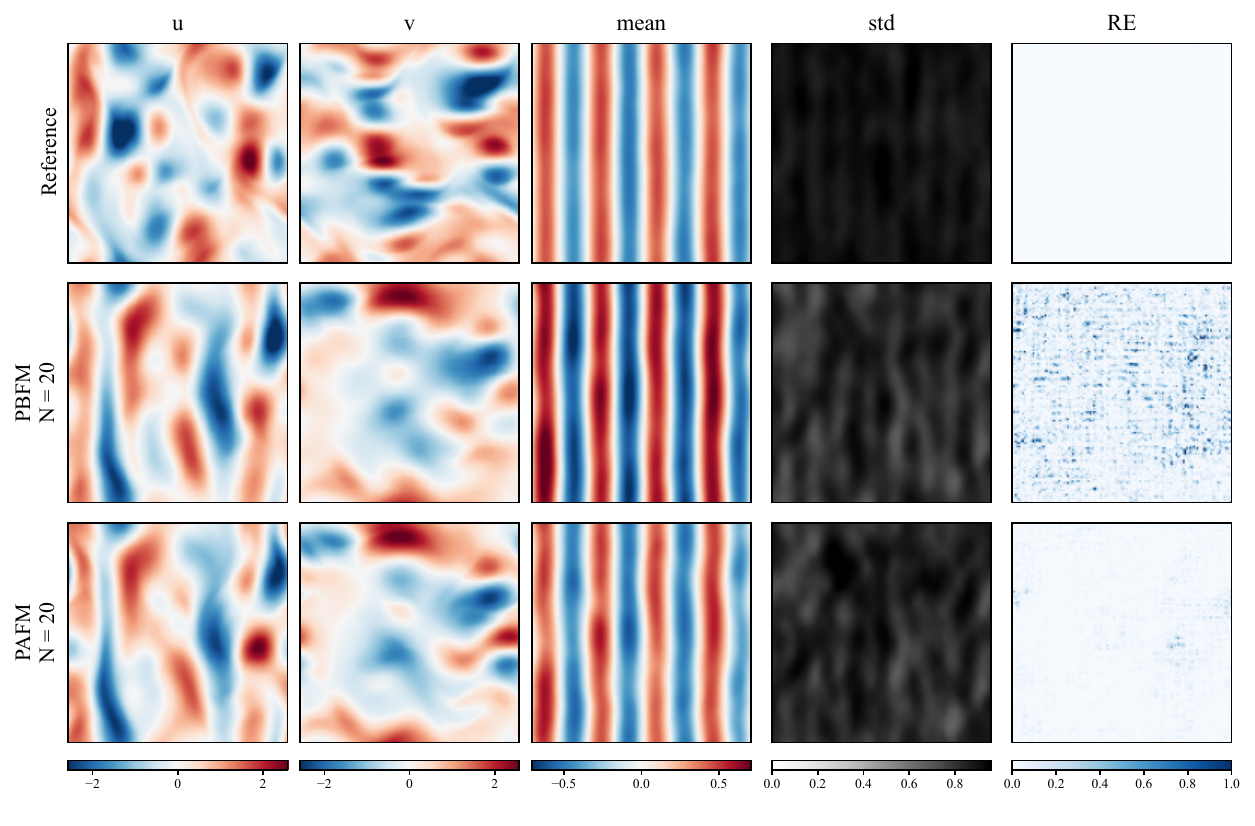}
\caption{Kolmogorov qualitative comparison. Reference, PBFM, and
PAFM fields at the same condition are shown together with conditional mean,
standard-deviation, and divergence-error views. Color limits are shared across
methods for each displayed quantity.}
\label{fig:kol_gallery}
\end{figure*}

Figure~\ref{fig:kol_gallery} compares generated velocity fields, conditional means and standard deviations, and divergence errors. PAFM preserves coherent vortical structure and reference ensemble variability; the effect of recovery is most visible in the divergence map rather than as artificial smoothing of the velocity channels. This agrees with the formal $N=20$ result: TRD reduces RE from $0.11292$ to $0.01741$ ($84.58\%$), while WD, JS, MMSE, and SMSE change by at most $1.5\%$ relative to the frozen BASE.

\subsection{Non-uniform-grid study}
\label{app:kol_schedule_pilot}

We compared the four candidate grids for $2{,}000$ BASE updates from a common
initialization, using training conditions only. To avoid selecting a schedule
that improves one metric at the expense of a severe regression in another, we
used the geometric mean of metric ratios
\begin{equation}
    Q=
    \left[
        \prod_{m\in\{\mathrm{RE,WD,JS,MMSE,SMSE}\}}
        \frac{m_{\mathrm{schedule}}}{m_{\mathrm{uniform}}}
    \right]^{1/5},
    \label{eq:app_schedule_score}
\end{equation}
where lower values are better. Table~\ref{tab:kol_schedule_pilot} shows that
Strong 3--7 attains the lowest joint ratio, narrowly ahead of Mild 4--6.
Aggressive 2--8 gives the lowest RE and JS but regresses WD, MMSE, and SMSE
enough to lose under the joint criterion. We therefore selected Strong 3--7
for the subsequent non-uniform experiment. 

\begin{table*}[htbp]
\centering
\caption{Kolmogorov common-initialization schedule pilot after 2k updates.
All metrics and the joint ratio are lower-is-better.}
\label{tab:kol_schedule_pilot}
\small
\setlength{\tabcolsep}{5.0pt}
\renewcommand{\arraystretch}{1.08}
\begin{tabular}{lrrrrrr}
\toprule
Grid & RE & WD & JS & MMSE${\cdot}10^{4}$ & SMSE${\cdot}10^{4}$ & Joint ratio $Q$ \\
\midrule
Uniform 5--5
& 150.7368 & 0.174907 & 0.127703
& 9.5955 & 4.1322 & 1.00000 \\
Mild 4--6
& 157.3750 & \textbf{0.161062} & 0.126165
& $\textbf{7.3206}$ & $3.5536$ & 0.90975 \\
Strong 3--7
& 151.6692 & 0.161591 & 0.123363
& $7.5316$ & $\textbf{3.4242}$ & \textbf{0.89804} \\
Aggressive 2--8
& \textbf{145.7484} & 0.176373 & \textbf{0.123128}
& $9.0593$ & $5.0938$ & 1.01814 \\
\bottomrule
\end{tabular}
\end{table*}

\subsection{Multiscale energy statistics}
\label{app:kol_spectral}

The preceding results evaluate physical consistency and distributional
agreement in state space, but do not directly measure how generated kinetic
energy is distributed across spatial scales. This is particularly relevant for
Kolmogorov Flow, where two models with similar WD or low-order moments may
still differ substantially in spectral organization or small-scale vortical
activity. We therefore supplement the standard metrics with scale-aware
diagnostics computed on the de-normalized physical velocity fields.

For each Reynolds number, we compute the mean kinetic energy
\begin{equation}
    K=\frac{1}{2}\left\langle u_x^2+u_y^2\right\rangle,
\end{equation}
the shell-integrated radial Fourier energy spectrum
\begin{equation}
    E(k)
    =
    \frac{1}{2}
    \sum_{\boldsymbol{\kappa}\in\mathcal B_k}
    \left(
        |\widehat u_x(\boldsymbol{\kappa})|^2+
        |\widehat u_y(\boldsymbol{\kappa})|^2
    \right),
\end{equation}
where $\boldsymbol{\kappa}=(\kappa_x,\kappa_y)$ is a discrete Fourier wavevector and $\mathcal B_k$ denotes the set of wavevectors whose radial
wavenumbers fall in the frequency bin centered at $k$, i.e.,
\[
\mathcal B_k
=
\left\{
\boldsymbol{\kappa}:
k-\frac{\Delta k}{2}
\leq
\|\boldsymbol{\kappa}\|_2
<
k+\frac{\Delta k}{2}
\right\},
\]
with $\Delta k$ equal to one fundamental wavenumber. Under the adopted
orthonormal FFT normalization, summing $E(k)$ over all radial bins recovers
the total kinetic energy. We further compute the enstrophy
\begin{equation}
    \Omega
    =
    \frac{1}{2}
    \left\langle
        \left(
        \partial_xu_y-\partial_yu_x
        \right)^2
    \right\rangle .
\end{equation}
Spec-L1 measures the total discrepancy between generated and reference energy spectra, while Spec-W1 compares their normalized spectral distributions along
the wavenumber axis. We additionally report relative kinetic-energy and enstrophy errors, the error in the reference-defined high-frequency energy fraction, and the relative error of the spectral centroid. All quantities are computed independently for each of the 16 unseen Reynolds numbers and then averaged across conditions.

To isolate the contribution of the teacher path itself, we evaluate the
\emph{BASE-only} models without TRD. PAFM (Heat) uses the formal dissipative
bridge, while PAFM (Linear) is a strictly controlled variant obtained by
replacing \(\exp[-\kappa_c(1-t)L_c]\) with the identity. The prior, Leray projection,
architecture, training budget, physical supervision, EMA, and 20-step BASE rollout are otherwise unchanged. Thus, any difference between Heat and Linear reflects
the path used to train the discrete transport. PBFM and FM-OT are evaluated under the same test conditions, with
no post-processing.

\begin{figure}[htbp]
    \centering
    \includegraphics[width=0.82\linewidth]{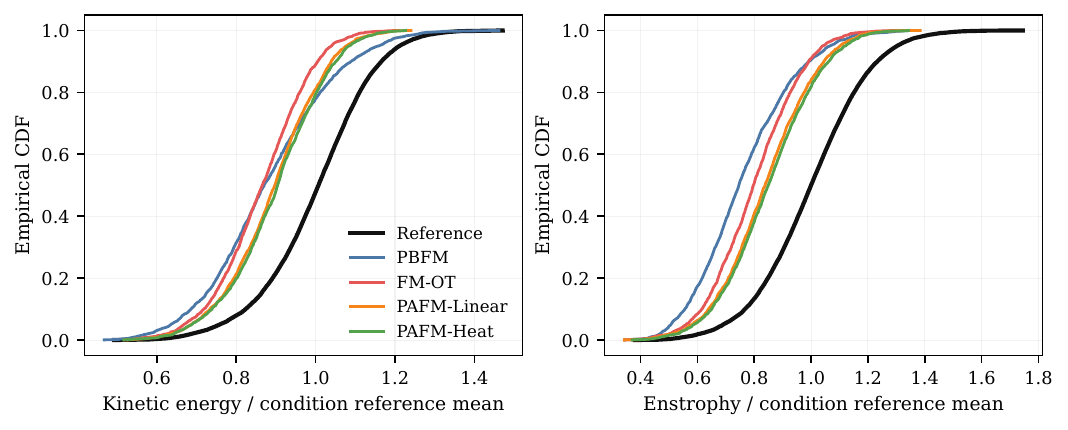}
    \caption{Energy and vortical statistics for Kolmogorov Flow.
    Empirical CDFs of per-sample kinetic energy (left) and enstrophy (right),
    each normalized by the corresponding condition-wise reference mean.
    }
    \label{fig:kol_energy_cdf}
\end{figure}

Figure~\ref{fig:kol_energy_cdf} provides a distribution-level view complementary
to the scalar errors below. All generated models slightly shift the energy
statistics relative to the reference ensemble, but PAFM-Heat consistently
reduces this discrepancy and more closely preserves the distribution of
small-scale vortical activity.

\begin{table*}[t]
\centering
\caption{
Scale-aware statistics on 16 unseen Reynolds numbers. All metrics are computed
on de-normalized velocity fields and averaged across conditions. Lower is
better; best and second-best values are shown in bold and underline.
}
\label{tab:kolmogorov_spectral}
\small
\setlength{\tabcolsep}{5.0pt}
\renewcommand{\arraystretch}{1.08}
\begin{tabular}{lcccccc}
\toprule
Method
& Spec-L1
& Spec-W1
& KE Err.
& Enstrophy Err.
& HF Err.
& Centroid Err.
\\
\midrule
FM-OT
& 0.138452
& $1.205\times10^{-3}$
& 0.136868
& 0.199840
& 0.017406
& 0.036683
\\
PBFM
& 0.162886
& $1.981\times10^{-3}$
& 0.118231
& 0.237427
& \textbf{0.008067}
& 0.061332
\\
PAFM BASE (Linear)
& \underline{0.109585}
& \underline{$8.218\times10^{-4}$}
& \underline{0.107879}
& \underline{0.159896}
& 0.009928
& \underline{0.026014}
\\
PAFM BASE (Heat)
& \textbf{0.102715}
& $\textbf{7.305}\times\textbf{10}^{\textbf{-4}}$
& \textbf{0.101052}
& \textbf{0.148603}
& \underline{0.008241}
& \textbf{0.022982}
\\
\bottomrule
\end{tabular}
\end{table*}

The scale-aware metrics reveal a clearer advantage of the heat path than the
standard distributional metrics alone. Heat and Linear have very similar WD
(\(0.1063\) versus \(0.1088\)) and nearly identical JS
(\(0.066869\) versus \(0.066884\)), while MMSE differs by less than one
percent. In contrast, Table~\ref{tab:kolmogorov_spectral} consistently favors the heat bridge: relative to Linear, it reduces Spec-L1 by \(6.27\%\), Spec-W1 by \(11.11\%\), kinetic-energy error by \(6.33\%\), enstrophy error
by \(7.06\%\), high-frequency error by \(16.99\%\), and spectral-centroid
error by \(11.66\%\). The benefit of heat is therefore expressed primarily in
the organization of energy across spatial scales rather than through a simple
change in field amplitude. Importantly, both variants are evaluated at the
BASE level, so this separation arises before recovery is introduced and
directly reflects the learned teacher-path transport. We additionally evaluated the corresponding BASE+TRD models; all reported
spectral and energy metrics changed by less than \(5\%\), while the relative
advantage of the heat path was preserved. This stability is consistent with
the role of TRD in PAFM: recovery primarily removes the constraint-violating
component of the provisional state rather than relearning the distribution encoded by the physics-aligned teacher sequence. In Kolmogorov Flow,
this amounts to correcting the non-solenoidal component toward the Leray-consistent subspace while largely preserving the solenoidal content that carries the learned multiscale energy statistics. The spectral advantage induced by the heat path is therefore retained naturally after recovery.

The comparison with the baselines leads to the same conclusion. PAFM BASE (Heat)
reduces Spec-W1 by \(63.1\%\) relative to PBFM and by \(39.4\%\) relative to
FM-OT, while lowering enstrophy error by \(37.4\%\) and \(25.6\%\),
respectively. PBFM attains a slightly smaller high-frequency fraction error
than PAFM, but its overall spectrum, spectral centroid, and enstrophy remain
substantially less accurate. This distinction shows that matching a single
high-frequency energy ratio, or achieving a low incompressibility residual,
does not by itself imply a correct multiscale flow distribution.

Together with the standard metrics, these BASE-only results show that the
advantage of the PAFM transport already extends beyond divergence reduction
before recovery is applied. The heat bridge yields velocity fields with more
faithful energy allocation and small-scale vortical statistics than the
controlled linear path, demonstrating that the physically structured teacher
path itself contributes to the quality of the learned generative transport.





\paragraph{Early learning and conditional variability.}
To complement the spectral comparison, we evaluate Heat and Linear
using field-space errors and diversity diagnostics at $N=20$.
Both variants use BASE alone, without TRD.
The early-training pilot uses 5,000 updates and 64 generated
samples per training condition.
The PAFM results correspond to the formal $N=20$ BASE-only evaluation reported in the main paper, using 16 unseen Reynolds-number conditions and 128 generated samples per condition.
These two evaluations are reported separately in
Table~\ref{tab:kol_heat_learning}.
Variance ratio (VR) and coverage are defined in
Appendix~\ref{app:diversity}.

\begin{table}[t]
\centering
\caption{Kolmogorov Heat--Linear comparisons using BASE alone at
$N=20$. 
Error metrics are unscaled and lower-is-better.
VR has ideal value 1 and coverage has nominal value 90\%.}
\label{tab:kol_heat_learning}
\small
\setlength{\tabcolsep}{4pt}
\renewcommand{\arraystretch}{1.08}
\begin{tabular*}{\textwidth}{@{\extracolsep{\fill}}lrrrr@{}}
\toprule
& \multicolumn{2}{c}{5,000-update pilot}
& \multicolumn{2}{c}{PAFM} \\
\cmidrule(lr){2-3}\cmidrule(lr){4-5}
Metric & Heat BASE & Linear BASE & Heat BASE & Linear BASE \\
\midrule
RE
& 93.3640 & 93.5507
& \textbf{0.1129} & 0.1488 \\
WD
& 0.254749 & 0.336931
& \textbf{0.1063} & 0.1088 \\
JS
& 0.130060 & 0.139838
& \textbf{0.066869} & 0.066884 \\
MMSE
& 0.00139218 & 0.00413143
& $\textbf{2.418084}\times\textbf{10}^{-4}$ & $2.423317\times10^{-4}$ \\
SMSE
& 0.00221844 & 0.00219837
& $\textbf{2.139}\times\textbf{10}^{-4}$ & $2.293\times10^{-4}$ \\
VR
& 0.560197 & 0.557414
& \textbf{0.886877} & 0.854349 \\
Coverage
& 74.37\% & 72.16\%
& \textbf{86.4544}\% & 85.7731\% \\
\bottomrule
\end{tabular*}
\end{table}

At 5,000 updates, Heat reduces WD by $24.4\%$ and MMSE by
$66.3\%$, while Linear has slightly lower SMSE.
After longer training, WD and JS are nearly identical,
but Heat retains $24.1\%$ lower RE and $6.7\%$ lower SMSE,
with VR and coverage closer to their reference values.
Together with the spectral results above, these findings indicate
that the heat bridge facilitates finite-transition learning
and better preserves the multiscale statistics of generated fields.
The controlled Dynamic Stall comparison in
Appendix~\ref{app:dynamic_heat_linear} provides complementary
results under nonlinear physical constraints.


\section{Supplementary Dynamic Stall Results}
\label{app:dynamic_results}

\subsection{Qualitative field statistics}
\label{app:dynamic_qualitative}
\begin{figure}[!t]
    \centering
    \includegraphics[width=0.9\linewidth]{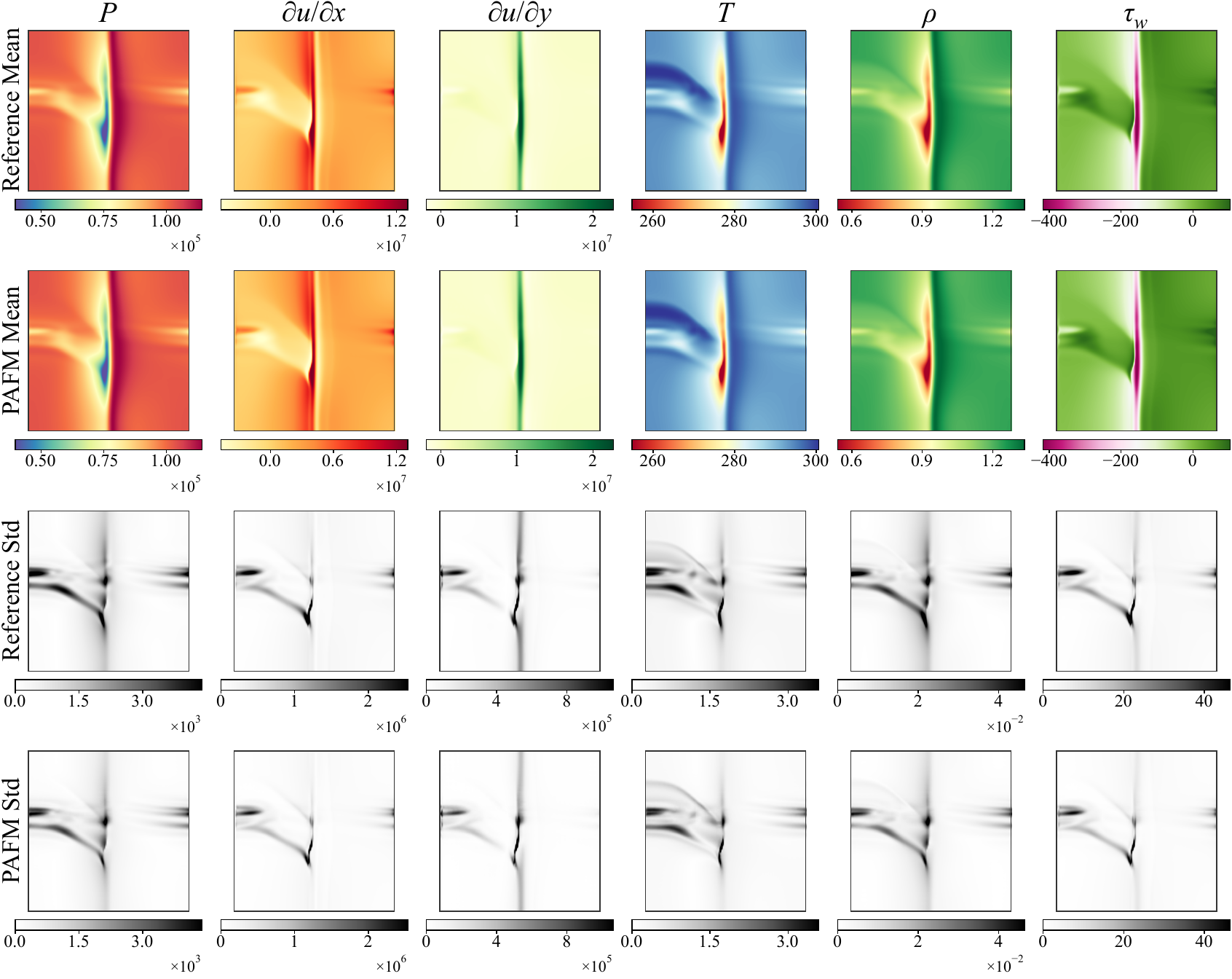}
    \caption{
    Dynamic Stall field statistics.
    Rows show reference mean, PAFM mean, reference standard
    deviation, and PAFM standard deviation across the six channels.
    Corresponding reference and PAFM panels share color scales.}
    \label{fig:dynamic_field_statistics}
\end{figure}

Figure~\ref{fig:dynamic_field_statistics} compares the reference
and generated mean and standard-deviation fields.
Across the six channels, PAFM reproduces the dominant transition
structures in the mean fields. The reference standard deviations are concentrated around narrow bands and curved transition regions.
PAFM captures these main localization patterns, while differences
in their local intensity and extent remain.
This distinction helps interpret Table~\ref{tab:dynamic_nfe}:
accurate mean fields can coexist with less accurate
standard-deviation fields. Physical consistency of individual generated states is evaluated separately by the Ideal and Wall residuals.

\subsection{Heat versus linear teacher paths}
\label{app:dynamic_heat_linear}

The Heat and Linear models use the same initialization, architecture, training stream, seed, optimizer, Strong 3-7 grid, physical weight, and 337k-update budget. The only intervention is replacing $\exp[-\kappa_c(1-t)L_c]$ by the identity. Evaluation uses the training-file holdout conditions $112$--$127$ and does not access the formal test set. Table~\ref{tab:dynamic_heat_linear} reports the selected aggregate metrics. Heat improves all five quality metrics, with the largest gains in WD ($14.58\%$) and MMSE ($18.50\%$). The measured inference times differ by 4.62\%; both samplers omit the heat operator at inference, so this difference does not reflect an additional online heat computation.

\begin{table}[htbp]
\centering
\caption{Strict Dynamic Stall bridge-only ablation after 337k updates on the
training-condition holdout. Residuals are multiplied by $10^6$, WD/JS by $10^4$, and MMSE/SMSE by $10^5$. All metrics are lower-is-better.}
\label{tab:dynamic_heat_linear}
\setlength{\tabcolsep}{4.5pt}
\renewcommand{\arraystretch}{1.08}

\begin{tabular}{lrrrrrr}
\toprule
Path & RE & WD & JS & MMSE & SMSE & ms/sample \\
\midrule
Heat
& \textbf{8.2744}
& \textbf{8.6729}
& \textbf{6.7451}
& \textbf{1.7287}
& \textbf{1.3272}
& 5.646 \\
Linear
& $8.3645$
& $10.1537$
& $7.2331$
& $2.1210$
& $1.3762$
& \textbf{5.397} \\
\bottomrule
\end{tabular}
\end{table}

\begin{figure*}[htbp]
\centering
\includegraphics[width=\textwidth]{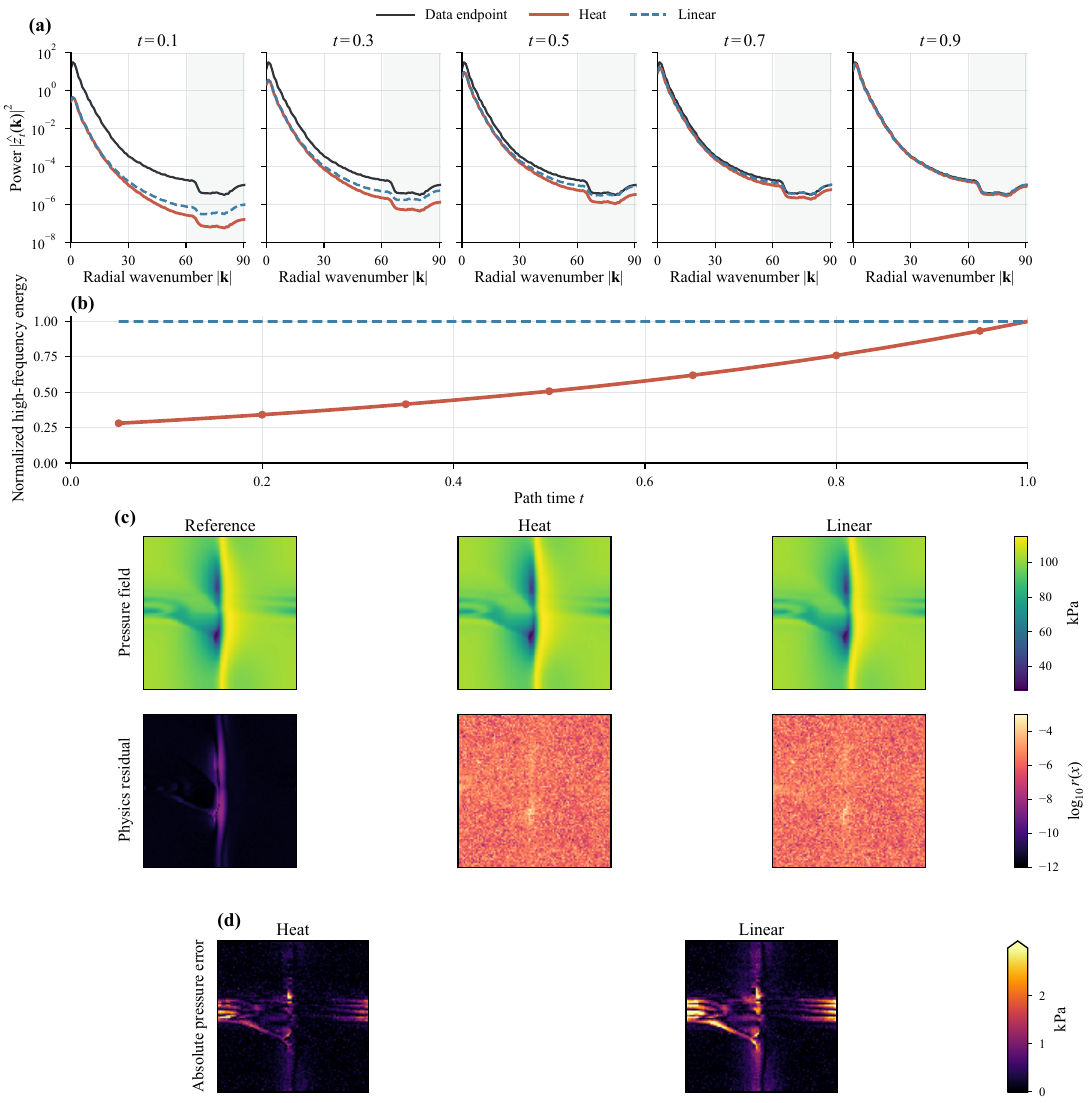}
\caption{Dynamic Stall Heat-versus-Linear mechanism. (a) Radial pressure
spectra along the two teacher paths. (b) Normalized high-frequency energy over
the four free-variable channels. (c) Reference, Heat, and Linear pressure and
physical-residual maps. (d) Absolute pressure error. The displayed field is
the preselected largest-gain holdout case (condition 113, generated sample
11, reference 3); aggregate evidence is reported in
Table~\ref{tab:dynamic_heat_linear}.}
\label{fig:dynamic_heat_linear}
\end{figure*}

Figure~\ref{fig:dynamic_heat_linear} examines the scale ordering produced by
Heat. For pressure frequencies $|k|\geq61$, the Heat/Linear power ratios at
$t=0.1,0.3,0.5,0.7,0.9$ are $0.219,0.310,0.437,0.612,0.851$. Aggregating the
high-frequency energy over all four free-variable channels and normalizing by the
shared endpoint gives $0.299,0.389,0.507,0.663,0.871$ at the same times and
one at $t=1$; Linear remains at one because it scales all frequencies equally.
Heat therefore does not shorten the Euclidean endpoint displacement. It
reorders teacher information from coarse to fine and delays
derivative-sensitive high-frequency content until later transitions.

\subsection{Same-source recovery ablation}\label{app:dynamic_trd_ablation}
The final compact-recovery experiment freezes the $N=20$ BASE at update 10,050 and constructs every recovery target from that same backbone. A legacy head trained on a different BASE is excluded from initialization and model selection. Table~\ref{tab:dynamic_trd} reports formal results on the $16$ test conditions with $128$ generated samples per condition. The deployed compact head reduces Total from $8.0776$ to $0.0075$ in the table's $10^6$ scale, a $99.91\%$ reduction with only 2,498 parameters. It also improves
WD and JS relative to BASE, with only a $0.15\%$ increase in MMSE and a small improvement in SMSE. The larger same-source head further reduces WD and JS, but more than doubles latency and uses $96.0\times$ as many parameters. It is included to expose the capacity--latency trade-off rather than as the deployed design.

\begin{table}[htbp]
\centering
\caption{Dynamic Stall $N=20$ recovery ablation with the same frozen BASE.
Residuals are multiplied by $10^6$, WD/JS by $10^4$, and MMSE/SMSE by $10^5$.
Compact is the deployed configuration; the medium and large heads are retained as architecture and capacity ablations.}
\label{tab:dynamic_trd}
\setlength{\tabcolsep}{4.2pt}
\renewcommand{\arraystretch}{1.08}
\begin{tabular}{lrrrrrrrrr}
\toprule
Recovery & Params. & Ideal & Wall & Total & WD & JS & MMSE & SMSE & ms/sample \\
\midrule
None
& 0 & 7.1145 & 0.9631 & 8.0776 & 5.6425 & 4.3254 & 1.4407 & 1.4569 & \textbf{4.8266} \\
Compact
& 2,498
& \textbf{0.0022}
& \textbf{0.0053}
& \textbf{0.0075}
& 5.5943
& 3.8970
& 1.4428
& 1.4513
& 6.2478 \\
Medium
& 5,378 & 0.1394 & 0.7738 & 0.9131 & 5.6697 & 4.0357 & 1.4468
& \textbf{1.4504} & 6.9151 \\
Large
& 239,874 & 0.0521 & 0.2313 & 0.2835
& \textbf{5.5727} & \textbf{3.8492} & \textbf{1.4365} & 1.4511 & 13.146 \\
\bottomrule
\end{tabular}
\end{table}

\section{Supplementary Darcy Flow Results}
\label{app:darcy_results}

\subsection{Qualitative pressure--permeability consistency}
\label{app:darcy_qualitative}

\begin{figure*}[htbp]
\centering
\includegraphics[width=0.98\textwidth]{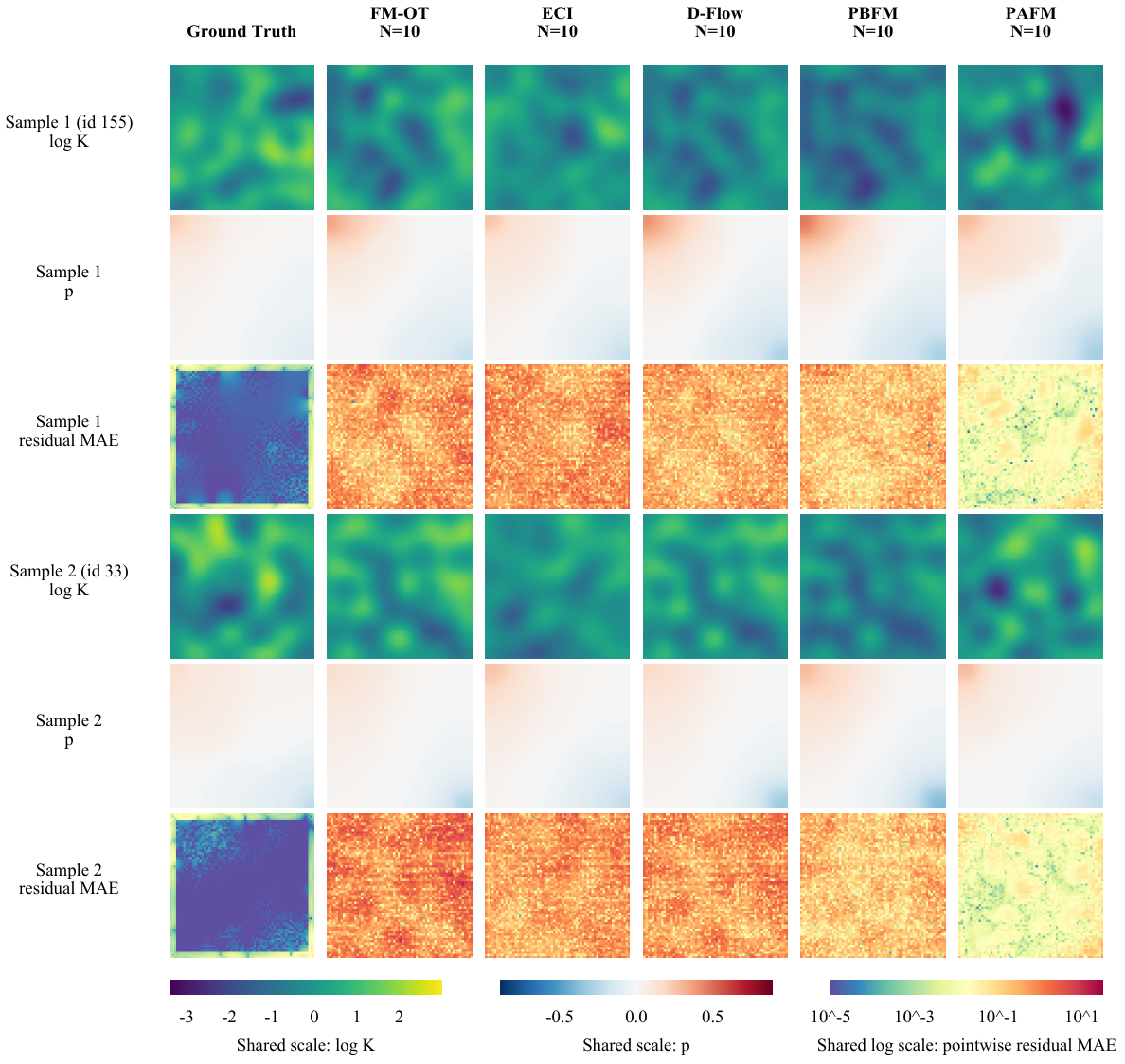}
\caption{Darcy qualitative comparison at $N=10$. For two fixed sample IDs,
rows show $\log K$, pressure $p$, and the strong-form residual magnitude for
the ground truth and five generators. Color limits are shared across methods
within each physical quantity.}
\label{fig:darcy_qualitative}
\end{figure*}

Figure~\ref{fig:darcy_qualitative} compares methods at $N=10$. A physically
meaningful sample requires more than a plausible $K$ texture or a matching
pressure marginal: the pressure must be induced by the \emph{same}
permeability realization under the fixed forcing, boundary condition, and
gauge. The shared residual scale prevents visually smooth samples with a large
coefficient--solution mismatch from appearing artificially physical.

\subsection{Global pressure recovery in Darcy Flow}
\label{app:darcy_trd_gain}

Darcy provides a particularly stringent recovery problem because pressure is globally coupled to the generated permeability through an elliptic equation. We first examine why this structure requires nonlocal recovery, and then
study how the frozen BASE maps and the learned pressure-only TRD heads interact across deployment budgets.

\begin{figure}[htbp]
    \centering
\includegraphics[width=0.96\linewidth]{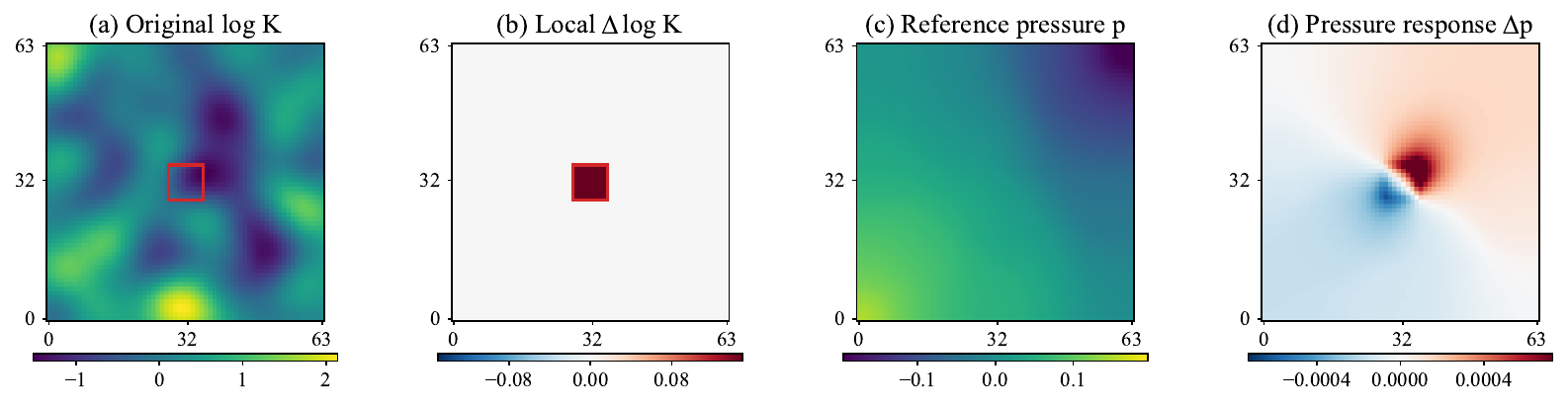}
    \caption{
    Nonlocal pressure response in Darcy Flow.
    (a) Original $\log K$ field.
    (b) A localized $8\times8$ perturbation with
    $\Delta\log K=+0.15$.
    (c) The corresponding pressure solution
    $p=\mathcal S(K)$.
    (d) The induced pressure change after re-solving the Darcy equation.
    }
    \label{fig:darcy_nonlocal_response}
\end{figure}

\paragraph{Why Darcy recovery requires global context.}
A local perturbation of the permeability can induce a pressure response over the
entire domain. Figure~\ref{fig:darcy_nonlocal_response} illustrates this effect:
perturbing an $8\times8$ region of $\log K$ changes the re-solved pressure
globally, with $87.1\%$ of the squared pressure-change magnitude lying outside
the perturbed region. Hence the physical pressure correction $\delta p^\star = \mathcal{S}(K)-\bar p$, with $\bar p$ in physical units,
cannot in general be represented by a pointwise relation. Estimating the
appropriate correction at one location may require information about the
generated permeability elsewhere in the domain.

We therefore use a spatial TRD head with a domain-scale receptive field that updates only pressure while leaving $a=\log K$ unchanged, matching the nonlocal coefficient--solution coupling of Darcy Flow.

\paragraph{Recovery across deployment budgets.}
We next evaluate each frozen BASE map with and without its associated TRD head.
All comparisons use paired initial states from the same locked $1{,}024$-sample physical-prior bank and the selected
$N\in\{1,5,10,20\}$ checkpoints. As shown in
Table~\ref{tab:darcy_trd_interaction}, TRD reduces endpoint RE by
$98.73\%$--$99.74\%$ while preserving full validity at every budget.
At the same time, BASE-only endpoint RE rises markedly with $N$, from
$2.3732$ to $15.5038$. However, this does not contradict the short-step result in Appendix~\ref{app:cag}, where
$\mathrm{CAG}_{t,h}(s)
\leq\varepsilon_{\mathrm{dec},c}+O(h^2)$ characterizes the local averaging-induced error of a teacher transition, rather than the error accumulated by a learned rollout. To distinguish this nominal short-step effect from deployment-induced off-path drift, we therefore measure the exact pressure
correction required under two state distributions: teacher-current states, which remain on the physically completed teacher sequence and probe the local transition
difficulty, and BASE-rollout-current states, which include errors accumulated through preceding learned maps. Comparing the two reveals whether the local
benefit of shorter transitions persists once the model is deployed autoregressively.


We quantify this difference by the exact physical-closure pressure correction
required after a provisional BASE update. Let $\bar s_p$ be the normalized
provisional pressure and $\bar K$ the proposed physical permeability. With
$s_p^{\mathrm{phys}}=\mathcal A_p(\mathcal S(\bar K))$ and
$d_p^\star=s_p^{\mathrm{phys}}-\bar s_p$, where $\mathcal A_p$ is the fixed
pressure-channel normalization, we use
\begin{equation}
    \operatorname{RMS}(d_p^\star)
    =
    \left(
    \frac{1}{G}
    \sum_{i=1}^{G}
    (s_{p,i}^{\mathrm{phys}}-\bar s_{p,i})^2
    \right)^{1/2},
    \qquad G=64^2 .
    \label{eq:darcy_pressure_correction_rms}
\end{equation}

For the multi-step models, this correction decreases on held-out teacher-current states from $0.0371$ at $N=5$ to $0.0352$ at $N=10$ and
$0.0285$ at $N=20$, consistent with the local short-step behavior characterized
in Appendix~\ref{app:cag}. On BASE-rollout-current states, however, the values remain nearly unchanged at $0.0383$, $0.0382$, and $0.0389$. Hence, the reduced local correction associated with finer teacher transitions does not carry over
to the states actually visited by the learned rollout, where accumulated transition error shifts the sampler away from the teacher sequence. The $N=1$
model is a direct endpoint map and is therefore excluded from this multi-step comparison.

\begin{table}[H]
\centering
\caption{
Paired Darcy recovery diagnostic. Endpoint RE is evaluated on the same $1{,}024$ initial states with and without TRD. Correction RMS measures the
physical-closure pressure correction in normalized coordinates on held-out teacher-current and BASE-rollout-current states. All variants have validity $1.0000$.
}
\label{tab:darcy_trd_interaction}
\small
\setlength{\tabcolsep}{3.6pt}
\renewcommand{\arraystretch}{1.05}
\begin{tabular}{@{}crrrr@{}}
\toprule
& \multicolumn{2}{c}{Endpoint RE}
& \multicolumn{2}{c}{Correction RMS} \\
\cmidrule(lr){2-3}\cmidrule(lr){4-5}
$N$ & BASE & BASE+TRD & Teacher state & Rollout state \\
\midrule
1  & 2.3732  & 0.03014 & 0.0129 & 0.0129 \\
5  & 8.6923  & 0.03059 & 0.0371 & 0.0383 \\
10 & 11.2319 & 0.03201 & 0.0352 & 0.0382 \\
20 & 15.5038 & 0.03987 & 0.0285 & 0.0389 \\
\bottomrule
\end{tabular}
\end{table}

\begin{figure}[htbp]
    \centering
    \includegraphics[width=0.55\linewidth]{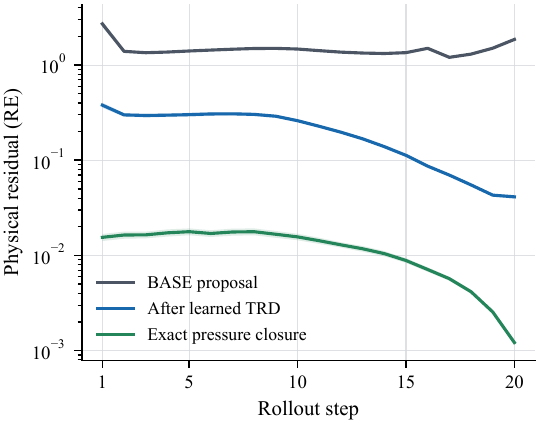}
    \caption{
    Stepwise physical recovery for the Darcy $N=20$ sampler on 128 fixed physical-prior samples. Curves show the sample-mean physical residual
    (RE) of each provisional BASE proposal, the state after learned TRD, and
    an offline exact pressure closure retaining the same proposed permeability.
    }
    \label{fig:darcy_trd_stepwise}
\end{figure}

\paragraph{Stepwise recovery at $N=20$.}
Figure~\ref{fig:darcy_trd_stepwise} follows 128 fixed physical-prior samples through the $N=20$ rollout. Each BASE transition reintroduces substantial
coefficient--pressure inconsistency, while TRD reduces the residual before the corrected state is passed to the next map. Averaged across all 20 transitions, the mean physical residual decreases from $1.488$ for the provisional BASE state
to $0.209$ after learned recovery, corresponding to an $85.9\%$ reduction.
At the final transition, RE decreases from $1.8599$ to $0.04128$. An exact pressure closure, evaluated only as an offline diagnostic while
retaining the same proposed permeability, reaches $0.001215$.

These results show that TRD consistently removes most of the physical inconsistency introduced by BASE, while remaining an approximate learned
recovery rather than an exact replacement for the elliptic pressure solve.

\subsection{Sensitivity to the physical-loss weight}
\label{app:lambda_phys}

The sample-wise compatibility of the transition and physical objectives
does not imply that the physical-loss weight is irrelevant for a finite-capacity
learned map. As discussed in Appendix~\ref{app:cag_objective}, population
regression may favor an averaged prediction under transition ambiguity, while
approximation error can further move the learned map away from the completed
teacher state. We therefore examine the sensitivity of BASE to
$\lambda_{\mathrm{phys}}$.

We use the Darcy $N=20$ configuration and vary only the physical-loss weight
around its default value
$\lambda_0=5.8935\times10^{-8}$.
All other training, teacher-path, initialization, and evaluation settings are
kept unchanged. To isolate the BASE objective itself, this sweep is evaluated
\emph{before TRD}; attaching a recovery head would otherwise mask part of the
dependence on $\lambda_{\mathrm{phys}}$.

\begin{table}[ht]
\centering
\caption{
Darcy $N=20$ BASE-only sensitivity to the physical-loss weight.
$\lambda_0=5.8935\times10^{-8}$ is the default setting.
All models use the same physical teacher path and differ only in
$\lambda_{\mathrm{phys}}$. Lower is better except Valid.
}
\label{tab:lambda_phys}
\small
\setlength{\tabcolsep}{3.2pt}
\renewcommand{\arraystretch}{1.05}
\resizebox{\linewidth}{!}{%
\begin{tabular}{crrrrrrrrrr}
\toprule
$\lambda/\lambda_0$
& $\lambda_{\mathrm{phys}}$
& RE
& $\mathrm{WD}_p$
& $\mathrm{WD}_K$
& $\mathrm{WD}_{\log K}$
& $\mathrm{JS}_p$
& $\mathrm{JS}_K$
& $\mathrm{JS}_{\log K}$
& Valid
& IT [ms] \\
\midrule
0
& 0
& 24.92463
& 0.002930
& 0.131263
& 0.080487
& 0.000676
& 0.004261
& 0.004433
& 1.0000
& 4.4194 \\

0.1
& $5.8935{\times}10^{-9}$
& 22.17045
& \textbf{0.002918}
& \textbf{0.130639}
& \textbf{0.079708}
& \textbf{0.000654}
& \textbf{0.004189}
& \textbf{0.004357}
& 1.0000
& 4.4144 \\

1
& $5.8935{\times}10^{-8}$
& 15.50376
& 0.003106
& 0.131538
& 0.080243
& 0.000734
& 0.004220
& 0.004394
& 1.0000
& 4.4252 \\

10
& $5.8935{\times}10^{-7}$
& \textbf{10.14121}
& 0.003077
& 0.132720
& 0.080987
& 0.000731
& 0.004300
& 0.004470
& 1.0000
& 4.4162 \\
\bottomrule
\end{tabular}}
\end{table}

Increasing $\lambda_{\mathrm{phys}}$ produces a clear reduction in BASE
physical error: RE decreases from $24.92$ without the explicit physical term
to $15.50$ at the default weight and $10.14$ at $10\lambda_0$.
At the same time, the distributional metrics vary much less over the sweep.
The $0.1\lambda_0$ model gives the lowest WD and JS values, whereas stronger
physical weighting slightly worsens several permeability metrics. The default
$\lambda_0$ therefore represents an intermediate operating point rather than
an individually optimal setting for either objective.

These results clarify the role of the physical term in PAFM. Physical
completion makes transition matching and physical supervision compatible at
each paired teacher target, but it does not eliminate finite-capacity or
population-level averaging effects. Consequently, explicit physical
supervision can still move the learned BASE prediction toward lower residual
error, while sufficiently strong weighting can introduce a modest
physics--distribution trade-off. Importantly, this sensitivity is already
visible before recovery; the subsequent TRD stage addresses rollout-state
physical inconsistency rather than defining the trade-off observed here.

\subsection{Ablation of the physical teacher path}
\label{app:darcy_no_decoder}

Darcy Flow provides a stringent ablation of the role of the physical teacher path because pressure is globally coupled to permeability through the elliptic PDE. To test the combined contribution of the physically completed source and teacher sequence, we compare the standard PAFM construction with an
ambient-teacher control in which both source and intermediate teacher states are formed directly in the normalized $(p,\log K)$ space. Specifically, the no-completion model starts from iid Gaussian noise in both channels and applies the same heat interpolation without solving the Darcy equation at intermediate nodes. Its BASE model
is retrained from scratch under the same deployment grid, while the next-state physical loss remains active. TRD is then retrained on the corresponding rollout distribution using the same pressure-only recovery target. Thus, the comparison changes the physical structure of the teacher path while retaining the same finite-map learning and recovery
framework.

\begin{table*}[ht]
\centering
\begin{threeparttable}

\caption{Darcy \(N=20\) ablation of the physical teacher path.}
\label{tab:darcy_nodecoder}

\small
\setlength{\tabcolsep}{4.2pt}
\renewcommand{\arraystretch}{1.08}

\begin{tabular}{lrrrrrr}
\toprule
Method
& RE
& $\mathrm{WD}_{p}$
& $\mathrm{WD}_{K}$
& $\mathrm{JS}_{p}$
& $\mathrm{JS}_{K}$
& Valid
\\
\midrule

PAFM BASE
& 15.5038
& 0.003106
& 0.131538
& 0.000734
& 0.004220
& 1.0000
\\

PAFM (2k)
& 0.0778
& 0.002669
& 0.131133
& 0.000644
& \textbf{0.004212}
& 1.0000
\\

No-completion BASE
& 5.4987
& 0.041800
& 1.119381
& 0.044545
& 0.350639
& 1.0000
\\

No-completion + TRD (2k)
& 0.1829
& 0.123248
& 0.998642
& 0.135424
& 0.240277
& 1.0000
\\

\midrule

PAFM (10k, formal)
& \textbf{0.0399}
& \textbf{0.002474}
& \textbf{0.131098}
& \textbf{0.000555}
& 0.004213
& 1.0000
\\

\bottomrule
\end{tabular}

\begin{tablenotes}[flushleft]
\footnotesize
\item \textit{Note.}
PAFM (2k) and No-completion + TRD (2k) use the same \(2{,}000\)-epoch recovery budget for a strictly matched comparison.
The formal PAFM result uses \(10{,}000\) TRD epochs and is reported separately.
The no-completion variant is not extended to \(10{,}000\) epochs because its distributional quality degrades substantially beyond \(2{,}000\) recovery epochs.
\end{tablenotes}

\end{threeparttable}
\end{table*}

Table~\ref{tab:darcy_nodecoder} shows that the physical path is crucial for preserving the generated distribution. Before recovery, the no-completion BASE attains a somewhat lower residual than the physically completed BASE ($5.4987$ versus $15.5038$), indicating that an unconstrained
ambient path can be easier to regress locally. This apparent advantage, however, comes with a severe loss of generative fidelity:
$\mathrm{WD}_{p}$ increases from $0.003106$ to $0.041800$ and
$\mathrm{WD}_{K}$ from $0.131538$ to $1.119381$, with similarly large degradation in both JS metrics. Hence, easier finite-step regression does not imply a better generative transport. Despite the greater geometric complexity introduced by PDE-based completion, the physical teacher path provides a unified sample-wise coefficient--solution target for every finite transition, leading to substantially better distributional fidelity.

The contrast becomes stronger after TRD. On the physical PAFM path,
recovery reduces RE from $15.5038$ to $0.0778$ while simultaneously improving every reported distribution metric:
$\mathrm{WD}_{p}$ decreases to $0.002669$,
$\mathrm{WD}_{K}$ remains essentially unchanged at $0.131133$, and both JS divergences decrease slightly. TRD therefore acts almost purely as a physical correction when applied to states already organized by the physical teacher path. In the no-completion model, recovery also reduces the
residual, from $5.4987$ to $0.1829$, but cannot recover the missing distributional structure. In particular, the pressure distribution deteriorates further, with $\mathrm{WD}_{p}$ increasing to $0.123248$ and $\mathrm{JS}_{p}$ to $0.135424$. Although the permeability metrics improve modestly, they remain far worse than those of the physically completed model.

This ablation indicates that the physical path and TRD play complementary rather than interchangeable roles. Physical completion organizes finite teacher transitions around the correct sample-wise coefficient--solution relation, thereby preserving the target distribution seen by BASE. TRD then removes the residual inconsistency introduced by imperfect learned transitions without needing to reconstruct the underlying distribution. When the
physical path is removed, the recovery head can still reduce the PDE residual, but it must operate on rollout states that were never organized around the correct physical relation, and distributional fidelity is no longer preserved.

The formally selected PAFM model further supports this interpretation.
Extending TRD training from $2{,}000$ to $10{,}000$ epochs reduces RE from $0.0778$ to $0.0399$ and further improves the pressure metrics, while the permeability distribution remains essentially unchanged
($\mathrm{JS}_{K}=0.004212$ versus $0.004213$). Thus, once the transport itself is physically aligned, additional recovery optimization continues to improve sample-wise PDE consistency without degrading permeability distributional fidelity. This behavior is not observed for the no-completion construction, which begins to suffer substantial distribution degradation beyond $2{,}000$ recovery epochs.

\begin{figure*}[t]
    \centering
    \includegraphics[
        width=0.80\textwidth,
        trim=0 0 0 0,
        clip
    ]{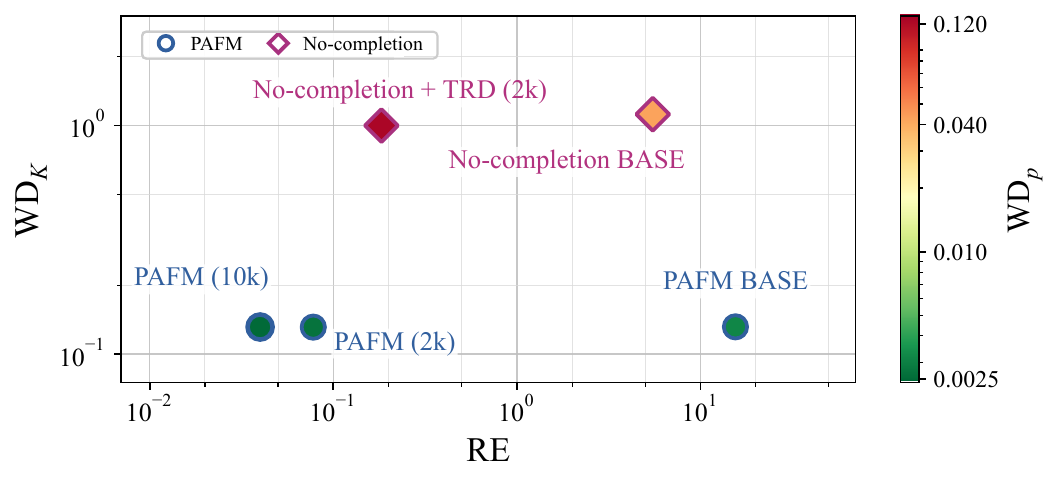}
    \caption{
    Effect of the physical teacher path in Darcy Flow at $N=20$.
    The axes report physical residual (RE) and permeability distribution error
(\(\mathrm{WD}_K\)), while color encodes pressure distribution error
(\(\mathrm{WD}_p\)). PAFM with the physical teacher path (circles) maintains
substantially better joint physical--distributional behavior than the no-completion variant (diamonds), both before and after TRD. Lower is better for
all three quantities.}
\label{fig:darcy_decoder_pareto}
\end{figure*}

Figure~\ref{fig:darcy_decoder_pareto} summarizes the same effect in the physics--distribution plane. The physical-path PAFM trajectory moves predominantly toward lower residual while remaining in essentially the same low-error permeability region. The no-completion trajectory starts from a substantially worse distributional state and remains far from the PAFM region even after recovery. The ablation therefore supports the central design choice of PAFM: physically feasible intermediate states are not only useful for reducing residuals, but also provide a better structured transport on which lightweight learned recovery can operate without trading away distributional fidelity.

\section{Initial-Prior Construction and Online Timing Boundaries}\label{app:prior_cost}
Table~\ref{tab:prior_construction_cost} separates initial-prior construction
from BASE teacher construction and TRD target construction. Kolmogorov and
Dynamic Stall measurements begin with iid Gaussian generation and end with a normalized physical prior ready for the learned rollout. They are measured on an RTX~4090 in float32, with CUDA synchronization around every batch; each entry is the median of five repetitions after warm-up. Darcy prior construction is timed on the same 12-core Intel Xeon Platinum
8352V host. The reported value is measured over the $1{,}024$ priors used in formal evaluation. The prior bank is constructed once and reused only to make the evaluation deterministic.

\begin{table*}[ht]
\centering
\caption{Initial physical-prior construction cost.
The reported cost is paid once before the learned rollout and is separate
from BASE teacher construction and TRD target construction.
}
\label{tab:prior_construction_cost}

\small
\setlength{\tabcolsep}{5.5pt}
\renewcommand{\arraystretch}{1.15}

\begin{tabular*}{\textwidth}{
@{\extracolsep{\fill}}
l
p{5.5cm}
r
c
}
\toprule
Task
& Prior construction
& Samples
& Construction cost
\\
\midrule

Kolmogorov Flow
& Gaussian two-channel field followed by Fourier--Leray projection
& 2,048
& \shortstack{0.0219 s total\\0.0107 ms/sample}
\\

Dynamic Stall
& Four-channel Gaussian field followed by analytical completion to six channels
& 2,048
& \shortstack{0.2269 s total\\0.1108 ms/sample}
\\

Darcy Flow
& Gaussian $\log K$ field followed by an elliptic solve for pressure
& 1,024
& \shortstack{11.779 s total\\11.503 ms/sample}
\\

\bottomrule
\end{tabular*}
\end{table*}

For Kolmogorov Flow and Dynamic Stall, constructing the physically completed initial state is inexpensive. Darcy Flow is the only benchmark for which this initialization requires a global PDE solve: given the sampled permeability, we solve the corresponding sparse elliptic system for pressure, with a measured cost of \(11.503\) ms per sample.

This solve is optional at deployment. As shown in
Appendix~\ref{app:prior_ablation}, the same trained BASE and TRD models can instead start from Gaussian free variables with a zero-initialized pressure channel, eliminating the initial elliptic solve. This solver-free initialization preserves low physical residuals, with some degradation in distributional fidelity. Accordingly, the \(11.503\) ms initialization cost is not included in the inference times reported in the main tables.

If a physically completed initial state is desired, it can be computed once before the learned rollout or precomputed and cached. In either case, no physical completion or numerical PDE solve is required between PAFM transitions.

\section{Full Multi-Budget Benchmark Tables}\label{app:full_main_results}
The main text reports the metrics needed to compare physics, distribution, and inference cost. The complete measured results are reproduced here, including all per-field metrics and high-budget references.

\begin{table*}[!t]
\centering
\caption{Complete Dynamic Stall results under different sampling budgets.
Ideal, Wall, and Total are multiplied by $10^{6}$; WD and JS by $10^{4}$; MMSE and SMSE by $10^{5}$. IT denotes inference time per generated sample. All metrics are lower-is-better, and bold denotes the best measured result within each group. }
\label{tab:dynamic_nfe_full}
\begingroup
\setlength{\tabcolsep}{4.2pt}
\renewcommand{\arraystretch}{1.06}
\resizebox{\textwidth}{!}{%
\begin{tabular}{clrrrrrrrr}
\toprule
Base NFE
& Method
& Ideal
& Wall
& Total
& WD
& JS
& MMSE
& SMSE
& IT (ms/sample)
\\
\midrule

1
& FM-OT
& 6.8294 & 17.5925 & 24.4218 & 11.8901 & 20.2415
& 2.7458 & 10.0544 & \textbf{0.2562} \\
& D-Flow$^{\dagger}$
& 5.3057 & 15.7050 & 21.0107 & 11.9960 & \textbf{20.0595}
& 2.7830 & 9.9521 & 456.3973 \\
& PCFM$^{\ddagger}$
&$\textbf{1.5131}\!\times\!\textbf{10}^\textbf{-8}$
& \textbf{0.0006} & \textbf{0.0006} & 11.6722 & 21.0537
& 2.6501 & 10.1701 & 3.6924 \\
& PBFM
& 17.8550 & 28.3252 & 46.1802 & 22.4446 & 33.7547 & 6.0551
& \textbf{6.6768} & 0.4332 \\
& PAFM
& 0.1193 & 0.5587 & 0.6780
& \textbf{9.4064} & 28.0477 &  \textbf{2.2364} & 7.2840 & 0.4644 \\

\midrule

5
& FM-OT
& 1.8551 & 3.9943 & 5.8495 & 7.0606 & 6.1842
& 1.7370 & 2.2669 & \textbf{1.1824} \\
& D-Flow$^{\dagger}$
& 0.9228 & 2.9782 & 3.9011 & 8.3206 & 6.7029
& 2.0032 & 2.4608 & 1639.6320 \\
& PCFM$^{\ddagger}$
& $\textbf{1.5120}\!\times\!\textbf{10}^\textbf{-8}$
& \textbf{0.0002} & \textbf{0.0002} & 7.1389 & 5.5604
& \textbf{1.6578} & \textbf{1.0686} & 16.4112 \\
& PBFM
& 0.0939 & 0.3047 & 0.3985 & 7.4753
& \textbf{5.0228} & 1.8909 & 1.3030 & 1.5144 \\
& PAFM
& 0.0035 & 0.0065 & 0.0100 & \textbf{6.2387}
& 8.9274 & 2.2538 & 7.2737 & 1.7051 \\

\midrule

10
& FM-OT
& 2.0108 & 3.4837 & 5.4945 & 6.9045 & 5.2578
& \textbf{1.6201} & 1.6070 & \textbf{2.3826} \\
& D-Flow$^{\dagger}$
& 0.6314 & 2.0336 & 2.6651 & 7.7449 & 5.3890
& 1.7559 & 1.7075 & 3296.0870 \\
& PCFM$^{\ddagger}$
& $\textbf{1.5128}\!\times\!\textbf{10}^\textbf{-8}$
& \textbf{0.0002} & \textbf{0.0002} & 7.7424 & 5.8277
& 2.0574 & 2.1048 & 31.4927 \\
& PBFM
& 0.0641 & 0.2394 & 0.3035 & 7.0796
& \textbf{4.2106} & 1.6534 & \textbf{0.9682} & 2.8436 \\
& PAFM
& 0.0062 & 0.0076 & 0.0138
& \textbf{5.9905} & 5.3922 & 1.8575 & 2.7233 & 3.3636 \\

\midrule

20
& FM-OT
& 2.2520 & 3.3463 & 5.5982 & 6.8774 & 5.1800 & 1.5574 & 1.3318
& \textbf{4.7030} \\
& D-Flow$^{\dagger}$
& 0.4897 & 1.4899 & 1.9796 & 8.0409 & 5.0270 & 1.7562 & 1.4256
& 13288.3153 \\
& PCFM$^{\ddagger}$
& $\textbf{1.5127}\!\times\!\textbf{10}^\textbf{-8}$
& \textbf{0.0002} & \textbf{0.0002} & 9.0410 & 9.0251
& 3.8658 & 7.6688 & 61.6236 \\
& PBFM
& 0.0796 & 0.2580 & 0.3376 & 7.0618 & 3.9945 & 1.5903
& \textbf{0.8781} & 5.7570 \\
& PAFM
& 0.0022 & 0.0053 & 0.0075
& \textbf{5.5943} & \textbf{3.8970} & \textbf{1.4428}
& 1.4513 & 6.2478 \\

\midrule

1000
& ECI$^{\P}$
& $5.6074\!\times\!10^{-10}$
& $8.2182\!\times\!10^{-10}$
& $1.3826\!\times\!10^{-9}$
& 51.2573 & 82.1576 & 47.6389 & 102.9190 & 278.0336 \\

\midrule

2000
& CoCoGen$^{\S}$
& 8.3154 & 1070.3255 & 1078.6409 & 229.6978 & 322.4083
& 416.6552 & 258.5966 & 13541.1196 \\

\bottomrule
\end{tabular}%
}

\vspace{2pt}
\begin{minipage}{0.99\textwidth}
\scriptsize

$^{\dagger}$D-Flow optimizes the source with Strong-Wolfe L-BFGS through an Euler-integrated flow generator. For Base NFE $1/5/10/20$, it averages $19.2/103.9/226.8/483.9$ DiT calls, $18.2/19.8/21.7/23.2$ backward passes, and $19.2/20.8/22.7/24.2$ physics evaluations per sample. IT includes the full optimization.

$^{\ddagger}$PCFM reuses the frozen FM-OT model with $20$ relaxed physics updates per outer step. For Base NFE $1/5/10/20$, it performs $22/106/211/421$ constraint evaluations and $2/6/11/21$ projections. IT includes all online corrections.

$^{\P}$ECI follows the official $n_{\mathrm{step}}=200$, $n_{\mathrm{mix}}=5$ protocol, giving $1000$ DiT calls and $1000$ constraint corrections per sample.

$^{\S}$CoCoGen uses its native PF-ODE sampler with $2000$ score evaluations and $60$ physics-gradient corrections per sample. 

\end{minipage}
\endgroup
\end{table*}

\begin{table*}[!t]
\centering
\caption{
Complete Darcy Flow results on $1{,}024$ generated samples. Error metrics are lower-is-better; Valid is the fraction of samples with finite generated fields and \(K=\exp(a)>0\) everywhere. Metrics involving $\log K$ are computed only on valid samples. A dash denotes no valid samples, and bold marks the lowest error within each matched-NFE block.
}
\label{tab:darcy_results_full}
\begingroup
\scriptsize
\setlength{\tabcolsep}{2.7pt}
\renewcommand{\arraystretch}{1.04}
\resizebox{\textwidth}{!}{%
\begin{tabular}{clrrrrrrrrr}
\toprule
NFE
& Method
& RE
& $\mathrm{WD}_{p}$
& $\mathrm{WD}_{K}$
& $\mathrm{WD}_{\log K}$
& $\mathrm{JS}_{p}$
& $\mathrm{JS}_{K}$
& $\mathrm{JS}_{\log K}$
& Valid
& IT (ms/sample)
\\
\midrule
1
& FM-OT
& 8.7008
& 0.002349
& 0.836530
& 0.672157
& \textbf{0.006409}
& 0.534615
& \textbf{0.555444}
& 1.0000
& 0.1715
\\
&
ECI
& 8.5648
& 0.002355
& 0.836661
& 0.672280
& 0.006517
& 0.534642
& 0.555666
& 1.0000
& 0.1804
\\
& D-Flow $^{\dagger}$
& 5.6145
& \textbf{0.002342}
& 0.838783
& 0.673721
&0.006648
& 0.550313
& 0.567443
& 1.0000
& 732.029
\\
& DiffusionPDE$^{\ddagger}$
& --
& --
& --
& --
& --
& --
& --
& 0.0000
& 4.2762
\\
&
PBFM
& --
& --
& --
& --
& --
& --
& --
& 0.0000
& 0.1749
\\
&
PAFM
& $\textbf{0.0301}$
& 0.006710
& $\textbf{0.797580}$
& $\textbf{0.637845}$
& 0.010235
& $\textbf{0.515427}$
& 0.639790
& 1.0000
& 0.2847
\\
\midrule
5
& FM-OT
& 3.6494
& \textbf{0.001744}
& \textbf{0.229731}
& \textbf{0.165104}
& \textbf{0.000539}
& \textbf{0.021072}
& \textbf{0.022265}
& 1.0000
& 0.8443
\\
&
ECI
& 2.7635
& 0.001971
& 0.406690
& 0.281263
& 0.001427
& 0.065074
& 0.067566
& 1.0000
& 0.8900
\\
& D-Flow$^{\dagger}$
& 1.9209
& 0.006464
& 0.438500
& 0.269320
&0.002442
& 0.048406
& 0.050486
& 1.0000
& 1487.524
\\
& DiffusionPDE$^{\ddagger}$
& --
& --
& --
& --
& --
& --
& --
& 0.0000
& 38.1527
\\
&
PBFM
& 0.5395
& 0.039701
& 1.112755
& 1.463946
& 0.041953
& 0.361478
& 0.367438
& 0.4082
& 0.8493
\\
&
PAFM
& \textbf{0.0306}
& 0.005009  
& 0.410762
& 0.278946
& 0.003376
& 0.064211
& {0.066086}
& 1.0000
& 1.4020
\\
\midrule
10
& FM-OT
& 3.5152
& \textbf{0.000903}
& \textbf{0.132235}
& 0.088866
& \textbf{0.000239}
& 0.005717
& 0.006119
& 0.9990
& 1.6867
\\
&
ECI
& 2.0090
& 0.002172
& 0.421856
& 0.268795
& 0.001377
& 0.055527
& 0.057793
& 1.0000
& 1.7664
\\
& D-Flow$^{\dagger}$
& 1.6893
& 0.002967
& 0.267195
& 0.145927
&0.000679
& 0.013408
& 0.014057
& 1.0000
& 2586.431
\\
& DiffusionPDE$^{\ddagger}$
& 157.7207
& 0.011529
& 0.133823
& \textbf{0.074045}
& 0.009222
& \textbf{0.001659}
& \textbf{0.001973}
& 0.0293
& 80.5596
\\
&
PBFM
& 0.7267
& 0.025450
& 0.778208
& 0.670397
& 0.021378
& 0.118017
& 0.119017
& 0.9980
& 1.6905
\\
&
PAFM
& \textbf{0.0320}
& 0.003218
& 0.240570
& 0.151623
& 0.001190
& {0.016323}
& {0.016933}
& {1.0000}
& 2.7983
\\
\midrule
20
& FM-OT
& 3.7771
& \textbf{0.000671}
& {0.076421}
& 0.047981
& \textbf{0.000154}
& {0.001637}
& 0.001769
& 0.9990
& 3.3712
\\
&
ECI
& 1.6436
& 0.004052
& 0.455475
& 0.279781
& 0.001835
& 0.052868
& 0.054835
& 1.0000
& 3.5401
\\
& D-Flow$^{\dagger}$
& 1.6144
& 0.002400
& 0.185848
& 0.092919
& 0.000434
& 0.004965
& 0.005127
& 0.9990
& 4752.133
\\
& DiffusionPDE$^{\ddagger}$
& 5.3063
& 0.006656
& \textbf{0.034896}
& \textbf{0.023051}
& 0.002585
& \textbf{0.000311}
& \textbf{0.000389}
& 0.9102
& 165.5825
\\
&
PBFM
& 0.8427
& 0.014997
& 0.529766
& 0.389719
& 0.008768
& 0.039020
& 0.039176
& 0.9971
& 3.3783
\\
&
PAFM
& \textbf{0.0399}
& 0.002474
& 0.131098
& {0.080243}
& 0.000555
& 0.004213
& {0.004385}
& {1.0000}
& 5.6011
\\
\midrule 100
& PIDM-ME
& 0.0219
& 0.031189
& 0.167445
& 0.097833
& 0.100009
& 0.005917
& 0.006599
& 1.0000
& 65.6041
\\
\midrule
2000
&CoCoGen$^{\S}$&31.5452&0.005203&0.061045&0.063732&0.001819&0.001097&0.001148&0.6514&2213.5475\\
\bottomrule
\end{tabular}}
\parbox{\textwidth}{%
\scriptsize
\raggedright
\noindent
\textsuperscript{\(\dagger\)}
D-Flow varies its flow integration steps; its released per-sample LBFGS loop makes the actual network calls $21\times\mathrm{NFE}$.
\par
\noindent
\textsuperscript{\(\ddagger\)}
DiffusionPDE uses the released deterministic EDM Heun recurrence. The table's 1/5/10/20 reverse steps entail 1/9/19/39 denoiser calls and 1/5/10/20 residual-gradient calls, respectively. IT includes all of them.
\par
\noindent
\textsuperscript{\(\S\)}
 CoCoGen uses \(\tau=2000\) probability-flow ODE steps, physical-consistency corrections during the final \(N=3\) reverse steps, and \(M=1\) additional post-sampling correction.
} 
\endgroup
\end{table*}


\subsection{Sample diversity across sampling budgets}\label{app:diversity}
The preceding tables report physical residuals and distributional
errors. We additionally measure sample variability using
variance ratio (VR) and pointwise interval coverage.
VR is the ratio of spatially averaged generated variance
to reference variance, with ideal value 1.
Coverage is the fraction of reference values contained in the generated pointwise 5--95\% intervals, with nominal value 90\%.
These diagnostics complement marginal WD and JS by examining the spread and coverage of the generated ensemble.

Kolmogorov Flow and Dynamic Stall use 16 unseen conditions with 128 generated samples per condition and 1,024 and 32 reference samples per condition, respectively.
Darcy Flow uses 1,024 generated samples and 1,000 reference fields under the fixed PDE setting, with coverage evaluated on a stride-8 spatial grid.
For Darcy, pressure and permeability statistics retain all samples, while full-sample $\log K$ statistics are undefined when non-positive permeability occurs.

\begin{table}[!t]
\centering
\caption{Sample diversity across sampling budgets.
Each entry reports VR / coverage.
The reference values are 1 for VR and 90\% for coverage.}
\label{tab:diversity_budgets}
\footnotesize
\setlength{\tabcolsep}{3pt}
\renewcommand{\arraystretch}{1.08}
\begin{tabular*}{\textwidth}{@{\extracolsep{\fill}}lcrrr@{}}
\toprule
Task / Field & $N$ & PAFM & PBFM & FM-OT \\
\midrule
Dynamic Stall & 1
& 0.0137 / 34.04\%
& 0.4002 / 75.12\%
& 0.2603 / 73.93\% \\
& 5
& 0.2155 / 67.26\%
& 0.7255 / 79.04\%
& 0.5557 / 82.94\% \\
& 10
& 0.5079 / 79.68\%
& 0.8515 / 82.53\%
& 0.6445 / 85.74\% \\
& 20
& 0.6716 / 83.92\%
& 0.9253 / 84.61\%
& 0.6984 / 87.41\% \\
\midrule
Kolmogorov & 20
& 0.8852 / 86.42\%
& 0.8148 / 84.38\%
& 0.8469 / 85.52\% \\
\midrule
Darcy $p$ & 1
& $6.272\times10^{-5}$ / 1.42\%
& 5.6287 / 92.24\%$^{\dagger}$
& 0.0028 / 9.55\% \\
& 5
& 0.1606 / 54.45\%
& 0.6225 / 39.36\%
& 0.5042 / 78.36\% \\
& 10
& 0.3940 / 73.38\%
& 0.8243 / 56.73\%
& 0.6950 / 84.31\% \\
& 20
& 0.5884 / 82.43\%
& 0.9565 / 74.91\%
& 0.8166 / 86.93\% \\
\midrule
Darcy $K$ & 1
& $4.150\times10^{-6}$ / 0.43\%
& 1.5515 / 0.00\%$^{\dagger}$
& 0.0004 / 3.11\% \\
& 5
& 0.1636 / 64.35\%
& 0.0105 / 19.16\%
& 0.4185 / 77.42\% \\
& 10
& 0.3852 / 78.74\%
& 0.0832 / 60.04\%
& 0.6148 / 84.00\% \\
& 20
& 0.6054 / 84.74\%
& 0.2537 / 77.88\%
& 0.7595 / 86.95\% \\
\midrule
Darcy $\log K$ & 1
& $1.104\times10^{-5}$ / 0.43\%
& --
& 0.0005 / 3.11\% \\
& 5
& 0.3199 / 64.35\%
& --
& -- \\
& 10
& 0.5798 / 78.74\%
& --
& -- \\
& 20
& 0.7630 / 84.74\%
& --
& -- \\
\bottomrule
\end{tabular*}

\par\smallskip
\begin{minipage}{\textwidth}
\footnotesize
$^{\dagger}$At $N=1$, every PBFM Darcy sample contains
non-positive permeability. Its pressure and permeability
statistics describe all outputs, not a physically valid ensemble.
A dash indicates that full-sample $\log K$ statistics
are undefined due to non-positive permeability values
in the generated samples.
\end{minipage}
\end{table}

On Dynamic Stall, PAFM's VR increases from 0.0137 to 0.6716
and coverage from 34.04\% to 83.92\% as $N$ increases
from 1 to 20. The small-budget models substantially
underestimate conditional variability.
The improvement with finer transitions is consistent with the transition-averaging analysis in
Appendices~\ref{app:probability_transport} and~\ref{app:cag}.
At $N=20$, PBFM still has VR closer to 1 and slightly higher coverage than PAFM, consistent with its lower SMSE.

On Kolmogorov Flow at $N=20$, PAFM has VR and coverage
closest to their reference values among the three methods.
On Darcy, PAFM improves permeability VR and coverage over PBFM at every multi-step budget.
At $N=20$, the values are 0.6054 and 84.74\%, compared with
0.2537 and 77.88\% for PBFM.
For pressure, PAFM has higher coverage than PBFM despite
its lower VR, showing that variance magnitude and interval
coverage capture different aspects of ensemble quality.
FM-OT retains better Darcy pressure and permeability diversity
at $N=20$, alongside the larger physical residuals reported in Table~\ref{tab:darcy_results_full}.


\section{Training and Teacher-Construction Cost}\label{sec:computational_cost}
We report the computational cost of the final $N=20$ configurations on a single NVIDIA GeForce RTX~4090 with an Intel Xeon Platinum 8352V CPU. Across all three benchmarks, PAFM follows the same computational pattern:
the physical teacher state required by each sampled transition is constructed on the fly during BASE training, while TRD uses a small target set constructed once before optimization for each recovery round. The former cost is therefore already included in the measured BASE update time, whereas the latter is reported separately in Table~\ref{tab:training_decoding_cost}. Because the same trained checkpoints admit deployment without a completed prior, the inference times reported in the main tables measure only the learned $\text{BASE}+\text{TRD}$ rollout. The cost of constructing the physically completed prior used in formal evaluation is reported separately in Appendix~\ref{app:prior_cost}.

\begin{table*}[!t]
    \centering
    \caption{
        Training and teacher-construction cost at $N=20$. Stage-I teacher construction is performed on the fly and
    is included in BASE time per update; Stage II reports the total offline cost of constructing the TRD target cache(s). Peak GPU memory is measured with batch size 64.
    }
    \label{tab:training_decoding_cost}
    \small
    \setlength{\tabcolsep}{4.0pt}
    \renewcommand{\arraystretch}{1.12}
    \resizebox{\textwidth}{!}{%
    \begin{tabular}{@{}llccccc@{}}
        \toprule
        Task
        & Physical completion $D_c$
        & Stage I: BASE construction
        & Stage II: TRD construction
        & BASE s/update
        & GPU training
        & Peak memory
        \\
        \midrule

        Kolmogorov Flow
        & Fourier--Leray projection
        & \shortstack{On the fly\\included in update}
        & \shortstack{10,240 targets\\$\approx 1.5$ min}
        & 0.201
        & 32.5 GPU-h
        & 2.65 GiB
        \\

        Dynamic Stall
        & Pointwise known relations
        & \shortstack{On the fly\\included in update}
        & \shortstack{8,192 targets\\75.10 s}
        & 0.0558
        & 9.2 GPU-h
        & 2.97 GiB
        \\

        Darcy Flow
        & Numerical PDE solver
        & \shortstack{On the fly\\included in update}
        & \shortstack{4,608 transitions\\50.26 s}
        & 0.474
        & 6.6 GPU-h
        & 2.91 GiB
        \\

        \bottomrule
    \end{tabular}%
    }
\end{table*}

Table~\ref{tab:training_decoding_cost} shows that the same training strategy remains practical across substantially different physical constraints. BASE updates take only $0.0558$--$0.474$ s and require less than $3$ GiB of peak GPU memory, while construction of the complete TRD target set takes at most about $1.5$ minutes. Even for Darcy Flow, where teacher construction requires a global sparse PDE solve, the optimized solver can be executed within the training loop without introducing a separate large-scale preprocessing stage.

The low memory footprint follows directly from finite-transition training.
Each optimization step samples only one finite teacher pair;
PAFM does not backpropagate through a complete generative rollout and does
not retain the completion map or solver in the GPU computation graph.
Consequently, increasing the computational complexity of $D_c$ mainly
affects the cost of constructing the current teacher transition rather than
the memory complexity of optimization. This allows all three final models,
including their physically structured supervision, to be trained on a
single commodity GPU with modest additional construction overhead.





%
\end{document}